%% file: main.tex
\RequirePackage{fix-cm}
\documentclass[10pt,twocolumn,letterpaper]{article}

\ifdefined\pdfminorversion
\fi
\usepackage[OT1]{fontenc}
\usepackage[pagenumbers]{cvpr}

\usepackage{amsmath,amssymb,booktabs,multirow,caption,stfloats}
\usepackage{tikz}
\usetikzlibrary{arrows.meta}
\newcommand{\colhead}[1]{\begin{tabular}[c]{@{}c@{}}#1\end{tabular}}

\definecolor{cvprblue}{rgb}{0.21,0.49,0.74}
\usepackage[pagebackref,breaklinks,colorlinks,allcolors=cvprblue]{hyperref}

\makeatletter
\patchcmd{\@maketitle}{\vspace*{24pt}}{\vspace*{10pt}}{}{}
\patchcmd{\@maketitle}{\vspace*{12pt}}{\vspace*{0pt}}{}{}
\makeatother

\title{
Frame-of-Reference Collapse: FoR-Aware Text-to-Image Generation via Frame-Decoupled Contrastive Caption Optimization
}

\author{%
  Juncheng Zhou$^{1,*}$ \quad Yizhuo Jia$^{2,*}$ \quad Zexuan Yan$^{3,*}$ \quad Yicheng Bao$^{4}$ \\%
  Kunquan Li$^{5}$ \quad Yuxiang Shen$^{6}$ \quad Xueheng Li$^{6}$ \quad Zhenkun Gao$^{4,\dagger}$ \\[1pt]
  {\normalsize $^{1}$Nankai University \quad $^{2}$Fudan University \quad $^{3}$Shanghai Jiao Tong University} \\%
  {\normalsize $^{4}$East China Normal University \quad $^{5}$Xiamen University \quad $^{6}$University of Science and Technology of China} \\[2pt]
  {\small $^{*}$Equal contribution. \qquad $^{\dagger}$Corresponding author.} \\[-2pt]
  {\small \href{mailto:2112612@mail.nankai.edu.cn}{\texttt{2112612@mail.nankai.edu.cn}} \qquad \href{mailto:51275901149@stu.ecnu.edu.cn}{\texttt{51275901149@stu.ecnu.edu.cn}}}%
}

\begin{document}
\maketitle
\input{sections/0_abstract}
\input{sections/1_intro}
\input{sections/2_related}
\input{sections/3_benchmark}
\input{sections/4_method}
\input{sections/5_experiment}
\input{sections/6_conclusion}
\section*{LLM Usage Statement}
OpenAI Codex was used to assist with text refinement, manuscript feedback, code and LaTeX preparation, and figure creation. Model use for reference construction, caption generation, and evaluation is described in the paper and supplementary material. The authors reviewed the assisted outputs, verified the citations and claims, and take full responsibility for the submitted content.
{
    \small
    \bibliographystyle{ieeenat_fullname}
    \bibliography{main}
}
\input{sections/appendix}

\end{document}

%% file: sections/0_abstract.tex
\begin{abstract}
Modern text-to-image diffusion models control image layout precisely, yet systematically fail when prompts specify directions relative to human anatomy or an oriented object, collapsing the subject's intrinsic Frame of Reference (FoR) into the camera frame.
To evaluate and address this issue, we ground directional language via 2D human pose keypoints and 3D orientation and depth perception to build a multi-frame training dataset and \textbf{FoR-Bench}, a unified benchmark spanning anatomical binding and oriented-object relations, but find that SFT yields limited gains.
Through a denoising margin probe, we reveal that swapping directional words alters the full-image denoising loss by only ${\sim}1\text{\textperthousand}$, a weak signal easily drowned out by global reconstruction, yet concentrated in localized regions and high-noise timesteps.
To amplify this weak spatial signal, we propose \textbf{frame-decoupled contrastive caption optimization}: under shared images and noise, we flip directional tokens within only one reference frame at a time to form hard negative captions without cross-frame interference, and apply a soft-hinge margin loss over localized regions and high-noise timesteps.
Our method boosts FoR-Bench Strict accuracy by $17.23$ points over SFT to $62.00\%$, cuts collapse from $44.46\%$ to $18.50\%$, and transfers to FoR-T2I and GenSpace with category-dependent trade-offs on GenEval. \textcolor{magenta}{All code, model, and benchmark will be publicly released.}
\end{abstract}

\begin{figure}[t]
  \centering
  \includegraphics[width=\linewidth]{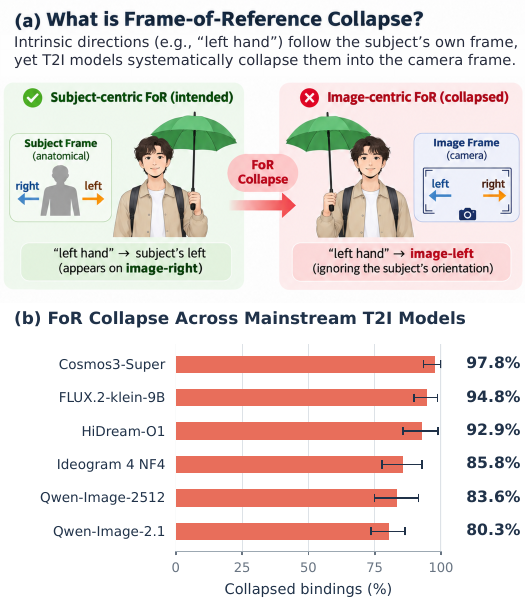}
  \caption{\textbf{Frame-of-Reference (FoR) collapse in T2I generation.}
  (a) For a front-facing subject, intrinsic directions (\eg, ``left hand'') map to image-right under the subject's FoR, yet T2I models collapse them to image-left.
  (b) Across six mainstream T2I models, $80.3\%\text{--}97.8\%$ of front-facing generations suffer FoR collapse (whiskers: 95\% scene-bootstrap confidence intervals).}
  \label{fig:teaser}
\end{figure}

%% file: sections/1_intro.tex
\section{Introduction}
\label{sec:intro}
Spatial directions are inherently relative: when a person or an object with an intrinsic front (\eg, a car, chair, or animal) faces the camera, its own ``left'' corresponds to the viewer's right in the image (\cref{fig:teaser}a).
Although modern text-to-image (T2I) diffusion models~\cite{peebles2023dit, esser2024sd3, wu2025qwenimage} control layout precisely in the viewer-centered \emph{camera frame}, they suffer from systematic \emph{reference-frame collapse} when prompts specify directions in a subject's \emph{intrinsic frame}---whether binding attributes or objects to human body parts (\eg, ``holding an umbrella in the left hand'') or placing objects around an oriented anchor (\eg, ``a bicycle to the left of a front-facing car'').
In a controlled minimal-pair study on English prompts across six mainstream T2I models, when subjects face away from the camera so that intrinsic and camera frames align, models achieve $88\%\text{--}98\%$ left--right accuracy; yet when subjects face the camera so that the two frames oppose, $80.3\%\text{--}97.8\%$ of generations reverse the binding by placing intrinsic ``left'' on image-left, with high consistency across 8 random seeds (\cref{fig:teaser}b).
Even explicitly instructing models to interpret directions ``from the subject's own frame of reference'' yields only $3\%\text{--}8\%$ accuracy.

Evaluating and resolving reference-frame collapse faces a dual scarcity of benchmarks and reliable training data.
Existing spatial T2I benchmarks largely test only the camera frame~\cite{ghosh2023geneval, spatialgeneval2025}, while recent reference-frame benchmarks~\cite{genspace2025} evaluate only external placement around single rigid anchors, omitting human anatomy and multi-person scenes.
Moreover, prompting off-the-shelf multimodal large language models (MLLMs) as captioners or judges is unreliable, as MLLMs themselves confuse intrinsic and camera frames~\cite{comfort2024, viewspatial2025, li2026space}.
We therefore design a unified grounding framework (\cref{fig:main_overview}a,c) combining entity boxes, 2D human pose keypoints, and 3D orientation and depth estimation with flip-consistent VLM checks.
Upon this framework, we build a geometry-grounded dataset of 198K images and 213K multi-frame captions alongside \emph{FoR-Bench}, a 1,000-prompt bilingual benchmark spanning anatomical binding and oriented-anchor relations.
Yet standard supervised fine-tuning (SFT) on this dataset yields only modest gains when intrinsic and camera frames conflict.

To uncover why SFT falls short, we design a \emph{Denoising Margin Probe} on 745 real images with ground-truth human keypoints~\cite{lin2014coco} (\cref{fig:preliminary_probe}), comparing flow-matching~\cite{lipman2023flowmatching} denoising errors between ground-truth captions and minimal counterfactual captions with swapped directional words (\texttt{left} $\leftrightarrow$ \texttt{right}) under shared images, timesteps, and noise.
Swapping directional words alters the full-image denoising loss by only $0.3\%\text{--}0.6\%$, leaving over $99\%$ of the SFT loss dominated by global reconstruction; however, directional sensitivity rises to $1.0\%\text{--}1.5\%$ within local target and symmetric regions during the high-noise window ($\sigma \in [0.65, 0.93]$).

This localization motivates contrasting ground-truth captions against opposite-direction negative captions during training.
Because natural captions interweave camera-frame terms (fixed to the canvas) with intrinsic-frame terms (flipping with 3D orientation), perturbing spatial words indiscriminately or flipping all directional tokens together~\cite{tpo2025} conflates distinct spatial changes and causes intrinsic mirroring rules to interfere with camera-frame grounding.
We therefore propose \emph{Frame-Decoupled Contrastive Caption Optimization} (\cref{fig:main_overview}b): under shared images and noise, we split directional tokens into disjoint intrinsic- and camera-frame sets, flip only one frame at a time to form orthogonal negatives, and apply a reference-free soft-hinge margin loss over localized regions and high-noise timesteps.
Our main contributions are:
\begin{itemize}
    \item Through controlled minimal-pair experiments and a denoising margin probe on real images, we characterize systematic reference-frame collapse in T2I models and show that directional cues alter full-image denoising loss by only $0.3\%\text{--}0.6\%$, localizing to target regions and high-noise steps.
    \item We develop a unified geometric grounding framework combining 2D pose keypoints with 3D orientation and depth perception to construct a 213K multi-frame training dataset and FoR-Bench, a 1,000-prompt bilingual benchmark for anatomical and oriented-anchor bindings.
    \item We propose Frame-Decoupled Contrastive Caption Optimization, boosting Qwen-Image-2512 Strict accuracy on FoR-Bench from $31.88\%$ (base) and $44.77\%$ (SFT) to $62.00\%$ (cutting collapse from $54.77\%$ to $18.50\%$), with strong transfer to Chinese prompts, FoR-T2I~\cite{fort2i2026}, and GenSpace~\cite{genspace2025} and category-dependent trade-offs on GenEval~\cite{ghosh2023geneval}.
\end{itemize}

%% file: sections/2_related.tex
\begin{figure*}[t]
  \centering
  \includegraphics[width=\textwidth]{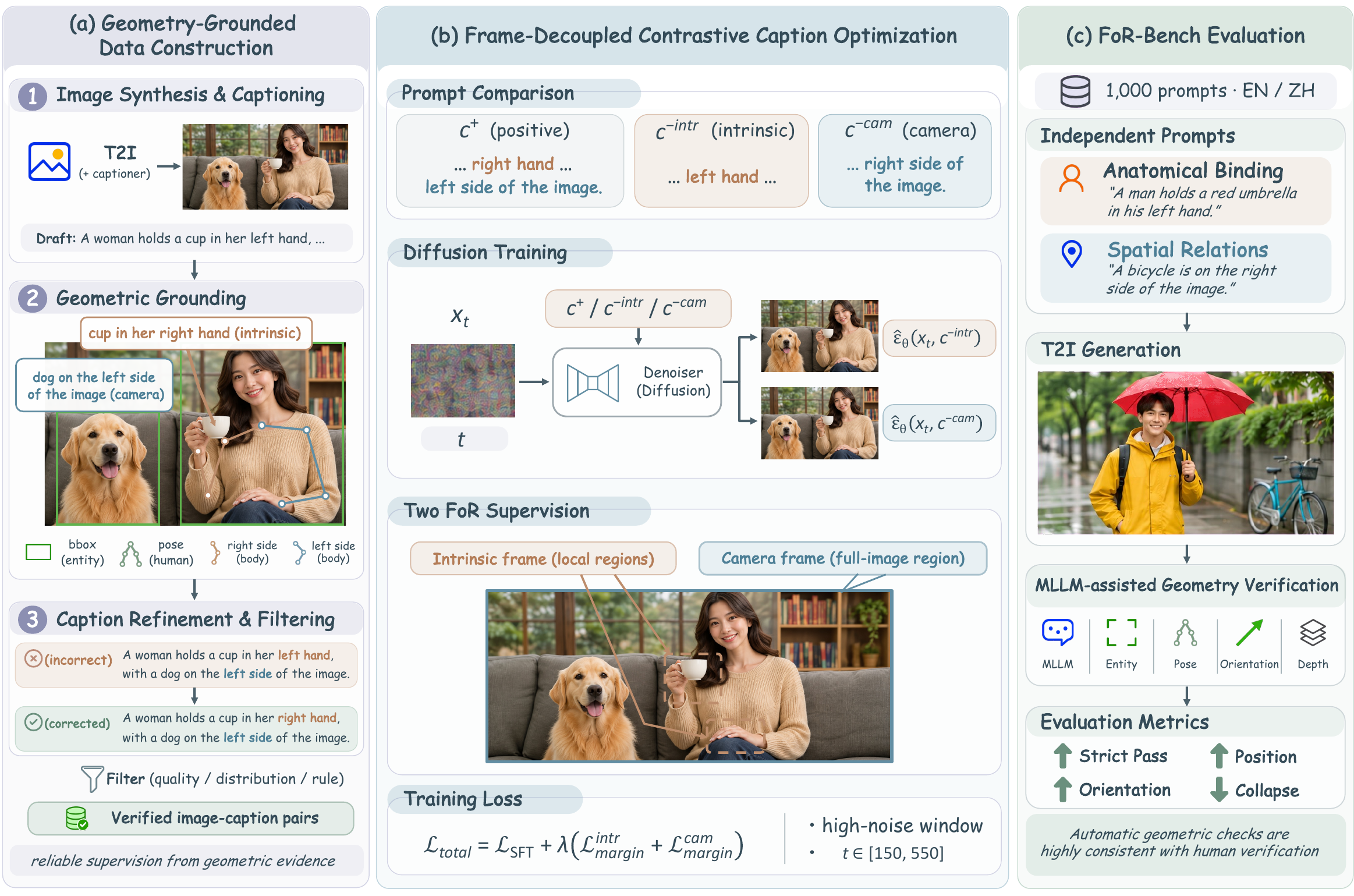}
  \caption{\textbf{Overview of our framework.}
  \textbf{(a) Geometry-Grounded Data Construction:} refining draft captions on synthesized images with entity boxes, pose keypoints, 3D orientation, and depth to yield verified multi-frame pairs.
  \textbf{(b) Frame-Decoupled Contrastive Caption Optimization:} swapping directional tokens in one frame at a time ($c_{\text{intr}}^-$, $c_{\text{cam}}^-$) and applying a soft-hinge margin loss over local or full-image masks in the high-noise window $t \in [150, 550]$.
  \textbf{(c) FoR-Bench Evaluation:} benchmarking 1,000 bilingual prompts on Anatomical Binding and Spatial Relations via geometry-grounded verification.}
  \label{fig:main_overview}
\end{figure*}

\section{Related Work}
\label{sec:related}
\noindent\textbf{Spatial Control and Frame of Reference in T2I Generation.}
Spatial control in text-to-image (T2I) generation has largely focused on placing objects at image coordinates via bounding boxes, layouts, or depth maps~\cite{li2023gligen, zhang2023controlnet, xie2023boxdiff, feng2023layoutgpt}.
While recent benchmarks~\cite{ghosh2023geneval, huang2023t2icompbench, spatialgeneval2025} and reinforcement learning methods~\cite{spatialreward2026, rlrig2026} advance 2D and 3D spatial fidelity, they evaluate and optimize directions almost exclusively in the viewer-centered camera frame.
For directions relative to an oriented subject, FoR-T2I~\cite{fort2i2026} and GenSpace~\cite{genspace2025} show that T2I models systematically collapse intrinsic reference frames into the camera frame or exploit word-order shortcuts~\cite{ordernotlayout2026}.
Existing mitigations rely on training-free prompt rewriting~\cite{fort2i2026}, test-time latent editing~\cite{forsale2025}, or rigid-object 3D orientation control~\cite{origen2025, compasscontrol2025}.
In contrast, we resolve reference-frame collapse directly during diffusion training and unify human anatomical laterality with oriented-object reference frames.

\noindent\textbf{Reference-Frame Understanding and Captioning in MLLMs.}
MLLMs can order visual events~\cite{gao2026tpru} and search videos~\cite{gao2026videosearcher}, yet struggle with perspective.
Visual question answering benchmarks~\cite{comfort2024, viewspatial2025, 3dsrbench2024} show that MLLMs default to the camera perspective and drop to near-chance accuracy under a subject's intrinsic perspective, a gap that LeRF~\cite{lerf2025} addresses via explicit coordinate-axis prediction.
In image captioning, SPACE~\cite{li2026space} reveals that MLLMs frequently invert human anatomical left/right or misbind body parts, and trains a human-centric captioner using part-localization hints and reinforcement learning.
Because such camera-frame and mirroring biases both contaminate synthetic T2I captions and disqualify generic MLLMs as spatial judges, we ground both human and oriented-object annotations in explicit geometry and directly amplify the weak spatial signal inside the diffusion denoiser.

\noindent\textbf{Negative Caption and Preference Optimization in Diffusion.}
Aligning diffusion models with fine-grained constraints typically relies on paired image comparisons~\cite{rafailov2023dpo, wallace2024diffusiondpo}, policy gradient optimization~\cite{flowgrpo2025, diffusionnft2026}, or localized artifact synthesis~\cite{asap2026}.
Because generating negative images is costly and horizontal image flipping inverts both camera and intrinsic frames simultaneously, recent works construct hard negative captions on the same image by swapping words~\cite{krojer2023hardneg, softrepa2025, tpo2025} with bounded negative pushing~\cite{tpo2025, agsm2026}.
However, TPO~\cite{tpo2025} perturbs spatial prepositions indiscriminately with an LLM across the full image and all timesteps, which fails to improve spatial alignment due to viewpoint ambiguity and camera-frame shortcuts.
Instead, we decouple directional words by reference frame, flip only one frame at a time, and localize our margin loss to the target regions and high-noise timesteps identified by our denoising probe.

%% file: sections/3_benchmark.tex
\section{Dataset and Benchmark}
\label{sec:benchmark}
We construct our multi-frame training dataset and FoR-Bench upon a unified grounding framework that links directional language to visible entities, anatomical landmarks, and 3D spatial geometry (\cref{fig:main_overview}).

\subsection{Unified Reference-Frame Grounding}
\label{sec:perception_framework}
Spatial descriptions may specify where a subject appears on the canvas, which side of an oriented subject contains a target, or which body part carries an attribute.
To resolve both the entity and the reference frame attached to each directional term, we first localize mentioned subjects and targets with bounding boxes~\cite{liu2024groundingdino}.
Human pose estimation then provides anatomically indexed landmarks, while 3D orientation~\cite{wang2025orientanything} and depth estimation~\cite{yang2024depthanythingv2} establish the axes and relative positions required for external spatial relations.

From this shared visual evidence, camera-frame relations are resolved via image coordinates and relative depth, whereas intrinsic-frame relations follow anatomical identity or the anchor's facing direction.
For instance, a person's left wrist retains its anatomical label even when projected onto the right side of the image, and an external target's intrinsic side (left, right, front, or back) is transformed from its image position and depth according to the anchor's orientation.
A vision-language model supplies semantic verification and flip-consistent orientation cues that are cross-checked against the geometric estimates.
This design naturally supports mixed-frame descriptions (\eg, a person on the left of the image holding an object in their right hand) and provides a unified basis for both training caption refinement and benchmark evaluation (detailed rules in the supplementary material).

\subsection{Multi-Frame Training Dataset}
\label{sec:dataset_construction}
We synthesize images across diverse subjects, poses, orientations, and layouts using multiple generative models.
Each image receives an initial caption from K3, which is then refined by Qwen3.8 using the bounding boxes, pose landmarks, orientations, and spatial relations extracted by our grounding framework.
Guided by these geometric cues, Qwen3.8 corrects directional errors and enriches verified spatial relations while preserving the remaining scene description.
To ensure reliable supervision, we filter out low-quality or anatomically distorted images, discard spatial labels that lack consistent geometric support, and apply stratified caps across viewpoints, subject orientations, and relation types to prevent overrepresented configurations.
The resulting dataset comprises approximately 198K images and 213K English image--caption pairs spanning camera, intrinsic, and mixed reference frames, with about 86\% additionally grounding anatomical body-part attributes, actions, or held objects within scene-level descriptions.

\subsection{FoR-Bench}
\label{sec:for_bench}
FoR-Bench evaluates adherence to spatial instructions across camera, intrinsic, and mixed reference frames (see the supplementary material for a comparison with prior benchmarks).
It consists of 1,000 prompts evenly split between English and Chinese:
(1) \textbf{Anatomical Binding} (640 prompts) extends scene-level descriptions to body-part attributes, actions, and held objects across single- and two-person scenes; and
(2) \textbf{Spatial Relations} (360 prompts) evaluates eye-level external placement around oriented anchors (humans, animals, vehicles, and everyday objects) across 180 bilingual scenes, comprising 270 intrinsic-frame prompts and 90 camera-frame controls.
By pairing varied subject orientations with directional constraints, FoR-Bench requires mapping identical directional words to different canvas sides and satisfying scene-level and body-part frames simultaneously.

\noindent\textbf{Evaluation protocol.}
Building on \cref{sec:perception_framework}, our evaluator localizes the requested entities and verifies their orientations, relative positions, and attribute bindings.
Anatomical attributes are queried via local crops with shuffled numbered markers~\cite{yang2023som} and mapped to anatomical sides through keypoint identities, whereas external relations are determined from anchor orientation, bounding boxes, and relative depth.
Crucially, we evaluate intrinsic placement relative to the orientation \emph{actually rendered} and assess adherence to the requested orientation separately, decoupling spatial-binding errors from orientation failures.

\noindent\textbf{Metrics and human agreement.}
\emph{Strict} reports the image-level pass rate where all required conditions hold.
\emph{Position} measures constraint-level satisfaction over all directional constraints ($1$ for correct placement, $0.5$ when a body attribute appears on both sides, and $0$ otherwise).
\emph{Orientation} measures adherence to the requested orientation, and \emph{Collapse} measures the rate of camera-frame binding errors on intrinsic-frame conflict prompts.
We report diagnostics per task and pool numerators and denominators for \emph{Overall} scores.
Human verification confirms $90.32\%$ agreement (Cohen's $\kappa=0.801$) with our evaluator's decisions.

%% file: sections/4_method.tex
\section{Method}
\label{sec:method}

We first investigate why SFT on our geometry-grounded dataset yields limited gains on intrinsic reference frames (\cref{sec:preliminary_study}).
Guided by these findings, we introduce our frame-decoupled contrastive caption optimization framework (\cref{fig:main_overview}b), comprising frame-decoupled negative caption construction (\cref{sec:negative_caption_construction}) and localized soft-hinge margin optimization (\cref{sec:soft_hinge_loss}).

\subsection{Preliminary Study: Denoising Margin Probe}
\label{sec:preliminary_study}
Although SFT on our multi-frame dataset (\cref{sec:dataset_construction}) exposes the model to accurate spatial descriptions, it brings only modest improvements when the subject's intrinsic frame opposes the camera frame.
Because spatial directions naturally come in exact antonym pairs (\eg, \texttt{left} $\leftrightarrow$ \texttt{right}), minimal counterfactual captions can be constructed directly by swapping directional words without altering any other scene content.
Leveraging this property, we design a \emph{Denoising Margin Probe} on 745 real COCO images~\cite{lin2014coco} with ground-truth human keypoints to quantify how strongly the diffusion denoiser responds to directional cues during SFT.

\begin{figure}[t]
\centering
\includegraphics[width=\linewidth]{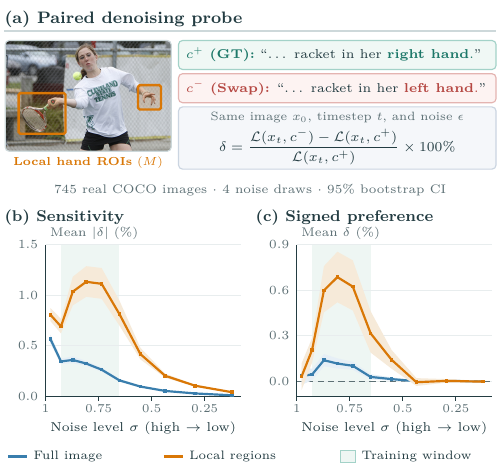}
\caption{\textbf{Denoising margin probe across regions and noise levels.}
(a) With image, noise, and timestep fixed, we compare denoising errors between ground-truth and direction-swapped captions on 745 real images.
(b) Sensitivity $|\delta|$ and (c) signed preference $\delta$ during SFT both concentrate in local target regions and the high-noise window (green band; 95\% bootstrap CI shaded).}
\label{fig:preliminary_probe}
\end{figure}

Given a real image $x_0$, a ground-truth caption $c^+$, and a swapped negative caption $c^-$ (\texttt{left} $\leftrightarrow$ \texttt{right}), we compute the relative difference $\delta = (\mathcal{L}(x_t, c^-) - \mathcal{L}(x_t, c^+)) / \mathcal{L}(x_t, c^+)$ in flow-matching~\cite{lipman2023flowmatching} denoising MSE under identical timesteps $t$ and shared Gaussian noise $\epsilon$.
As shown in \cref{fig:preliminary_probe}, tracking both the sensitivity magnitude $|\delta|$ and signed preference $\delta$ reveals two key properties:
(1) \emph{Weak global signal:} across the full image, swapping directional words alters the denoising loss by only $0.3\%\text{--}0.6\%$ in magnitude ($|\delta|$), with signed preference $\delta$ remaining below $0.2\%$; thus, in standard SFT, over $99\%$ of the reconstruction loss is dominated by global background and appearance, easily drowning out the directional signal.
(2) \emph{Spatiotemporal localization:} within the local bounding boxes of the target body part and its symmetric counterpart, sensitivity $|\delta|$ rises to $1.0\%\text{--}1.5\%$ and signed preference $\delta$ peaks at $0.4\%\text{--}0.6\%$ inside the high-noise structure-forming window~\cite{choi2022p2} $\sigma \in [0.65, 0.93]$ ($t \in [150, 550]$), before decaying toward zero once $\sigma < 0.55$.
These findings indicate that effectively supervising spatial reference frames requires explicitly amplifying this weak directional signal within localized regions and high-noise timesteps.

\subsection{Frame-Decoupled Negative Captions}
\label{sec:negative_caption_construction}
Our probe analysis motivates amplifying the weak spatial signal by contrasting ground-truth captions against negative captions with opposite directional words to guide model training.
However, natural training descriptions frequently interweave \emph{camera-frame} directions (\eg, ``the woman on the left side of the image,'' fixed to the left half of the canvas), \emph{intrinsic-frame} directions (\eg, ``holding a ball in her right hand'' or ``to the left of the front-facing car,'' whose canvas side flips with 3D subject orientation), and ambiguous directional phrases.
Indiscriminately perturbing spatial prepositions or flipping all left/right tokens simultaneously across a caption conflates distinct spatial variations and causes the model to over-generalize intrinsic mirroring rules to camera-frame descriptions, leading to cross-frame interference and explaining why prior negative-caption training reported degraded spatial alignment~\cite{tpo2025}.

To prevent this interference, we propose \emph{frame-decoupled negative caption construction} (\cref{fig:main_overview}b, top).
For each ground-truth caption $c^+$, we parse its directional tokens into two disjoint sets: the \emph{intrinsic-frame set} $\mathcal{W}_{\text{intr}}$ (anatomical left/right modifiers attached to human body parts and directional relations anchored to oriented objects) and the \emph{camera-frame set} $\mathcal{W}_{\text{cam}}$ (directional terms explicitly anchored to the image, frame, or canvas), leaving ambiguous phrases unchanged.
During training, we flip directional tokens within \emph{only one} reference frame at a time (\texttt{left} $\leftrightarrow$ \texttt{right}, \texttt{front} $\leftrightarrow$ \texttt{back}) to form two orthogonal hard negatives:
(1) the \emph{intrinsic-frame negative} $c_{\text{intr}}^-$, which swaps only tokens in $\mathcal{W}_{\text{intr}}$ while keeping $\mathcal{W}_{\text{cam}}$ and all orientation cues fixed, creating a minimal contrastive pair that compels the denoiser to condition on the subject's 3D orientation; and
(2) the \emph{camera-frame guardian negative} $c_{\text{cam}}^-$, which swaps only tokens in $\mathcal{W}_{\text{cam}}$ to anchor literal image-coordinate semantics and prevent cross-frame interference.

\input{sections/main_results}

\subsection{Localized Soft-Hinge Margin Optimization}
\label{sec:soft_hinge_loss}
Guided by the spatiotemporal localization observed in \cref{sec:preliminary_study}, we restrict our contrastive objective to the spatial regions and high-noise timestep window where reference-frame binding occurs (\cref{fig:main_overview}b, bottom).
Given a clean image $x_0$, Gaussian noise $\epsilon$, and a binary mask $M$ on the latent grid, let
$\mathcal{L}_M(x_t, c) = \tfrac{1}{|M|} \sum_{i \in M} \| v_\theta(x_t, t, c)_i - v_t(x_0, \epsilon)_i \|_2^2$
denote the region-masked flow-matching MSE at timestep $t$.
For human intrinsic negatives $c_{\text{intr}}^-$, $M$ is the union of bounding boxes around the mentioned body-part keypoints and their symmetric opposite-side counterparts; for oriented-object intrinsic negatives, $M$ is the union of the anchor and target object boxes; and for camera-frame guardian negatives $c_{\text{cam}}^-$, $M$ covers the full image.
Counterfactual timesteps $t$ are sampled uniformly from the high-noise window $\mathcal{T}_{\text{high}} = [150, 550]$ ($\sigma \in [0.65, 0.93]$).

Under a shared image $x_0$, timestep $t \in \mathcal{T}_{\text{high}}$, and noise $\epsilon$, we define the normalized relative denoising gap between a negative caption $c^-$ and the ground-truth caption $c^+$ as:
\begin{equation}
\Delta_M(x_t, c^+, c^-) = \frac{\mathcal{L}_M(x_t, c^-) - \mathcal{L}_M(x_t, c^+)}{\operatorname{sg}\!\left[\mathcal{L}_M(x_t, c^+)\right]},
\label{eq:rel_gap}
\end{equation}
where $\operatorname{sg}[\cdot]$ is the stop-gradient operator, normalizing loss scales across timesteps and samples.
To push $\Delta_M$ beyond a target margin $m = 1\%$ without unbounded negative pushing that harms image quality, we apply a smooth \emph{soft-hinge margin loss}:
\begin{equation}
\mathcal{L}_{\text{margin}}(c^+, c^-) = \tau \log\!\left(1 + \exp\!\left(\frac{m - \Delta_M}{\tau}\right)\right),
\label{eq:soft_hinge}
\end{equation}
with temperature $\tau = 1\%$.
Combining standard flow-matching SFT with both frame-decoupled margin terms yields the total objective:
\begin{equation}
\mathcal{L}_{\text{total}} = \mathcal{L}_{\text{SFT}}(x_t, c^+) + \lambda \!\sum_{k \in \{\text{intr},\,\text{cam}\}}\! \mathcal{L}_{\text{margin}}\!\left(c^+, c_k^-\right),
\label{eq:total_loss}
\end{equation}
where $\lambda$ weights the contrastive margin term.

Unlike Diffusion-DPO-style negative-caption objectives~\cite{tpo2025}, our soft-hinge loss requires no frozen reference model in memory (saving two reference forward passes per pair) and provides a direct push toward $m$ on unaligned examples while smoothly decaying to zero once $\Delta_M$ exceeds $4\%\text{--}5\%$.
To avoid extra memory overhead when full-parameter fine-tuning large diffusion transformers, we employ an exact \emph{single-graph backpropagation} scheme: we first evaluate $\mathcal{L}_M(x_t, c^+)$ with gradients and $\mathcal{L}_M(x_t, c^-)$ without gradients to obtain the scalar weight $w = \lambda \sigma((m - \Delta_M)/\tau) / \operatorname{sg}[\mathcal{L}_M(x_t, c^+)]$, immediately backpropagate $w \mathcal{L}_M(x_t, c^+)$ to free its computation graph, and then recompute and backpropagate $-w \mathcal{L}_M(x_t, c^-)$, keeping peak GPU memory equal to a single forward pass.

%% file: sections/main_results.tex
\begin{table*}[t]
\centering
\caption{\textbf{Quantitative comparison on FoR-Bench.}
We report image-level Strict pass rate alongside task-specific and pooled Position, Orientation (Ori.), and Collapse (\cref{sec:for_bench}), as well as LAION Aesthetic V2.
All spatial metrics are in percentages, where $\uparrow$ indicates higher is better and $\downarrow$ indicates lower is better; best and second-best values in each column are \textbf{bold} and \underline{underlined}.}
\label{tab:main_results}
\footnotesize
\setlength{\tabcolsep}{2pt}
\renewcommand{\arraystretch}{1.10}
\begin{tabular*}{\textwidth}{@{\extracolsep{\fill}}lc*{9}{c}c@{}}
\toprule
\multirow{2}{*}[-2.6pt]{\textbf{Model}} & \multirow{2}{*}[-2.6pt]{\textbf{Strict}$\uparrow$}
& \multicolumn{3}{c}{\textbf{Anatomical Binding}}
& \multicolumn{3}{c}{\textbf{Spatial Relations}}
& \multicolumn{3}{c}{\textbf{Overall}} & \multirow{2}{*}[-2.6pt]{Aesthetic$\uparrow$} \\
\cmidrule(lr){3-5}\cmidrule(lr){6-8}\cmidrule(lr){9-11}
& & Position$\uparrow$ & Ori.$\uparrow$ & Collapse$\downarrow$
& Position$\uparrow$ & Ori.$\uparrow$ & Collapse$\downarrow$
& Position$\uparrow$ & Ori.$\uparrow$ & Collapse$\downarrow$
& \\
\midrule
\multicolumn{12}{@{}l@{}}{\rlap{\colorbox{black!5}{\makebox[\dimexpr\linewidth-2\fboxsep\relax][l]{\textit{Closed-source models}}}}} \\
Gemini 3.1 Flash Lite Image~\cite{google_gemini31_flash_lite_image} & 33.72 & 40.94 & 90.61 & 57.24 & 57.14 & 78.92 & 90.20 & 45.57 & 86.96 & 61.97 & 6.3322 \\
Qwen-Image-2.0~\cite{qwen2026image20} & 33.97 & 43.98 & 91.99 & 54.00 & 55.15 & 77.31 & 82.76 & 47.11 & 87.62 & 58.09 & 6.1519 \\
Seedream 5.0 Lite~\cite{bytedance2026seedream5lite} & 42.23 & 45.31 & 92.45 & 41.70 & \underline{67.15} & 89.43 & \textbf{43.40} & 51.64 & \underline{91.49} & 41.98 & 6.2158 \\
GPT-Image-2 Low~\cite{openai_gptimage2} & \underline{49.78} & 55.32 & \textbf{96.96} & 31.77 & 65.31 & 87.50 & \underline{51.56} & \underline{58.41} & \textbf{93.80} & \underline{35.26} & \underline{6.3622} \\
\midrule
\multicolumn{12}{@{}l@{}}{\rlap{\colorbox{black!5}{\makebox[\dimexpr\linewidth-2\fboxsep\relax][l]{\textit{Open-source models}}}}} \\
SD3-Medium~\cite{esser2024sd3} & 9.65 & 16.90 & 38.55 & 37.65 & 27.15 & 31.30 & 86.27 & 20.14 & 35.99 & 50.06 & 6.0057 \\
FLUX.1-dev~\cite{bfl_flux1dev} & 9.95 & 15.74 & 30.68 & 37.93 & 31.39 & 33.47 & 72.08 & 20.69 & 31.67 & 50.60 & \textbf{6.5296} \\
FLUX.1-Kontext-dev~\cite{batifol2025fluxkontext} & 10.35 & 17.49 & 40.33 & 44.89 & 27.22 & 31.87 & 87.65 & 20.57 & 37.42 & 53.37 & 5.9458 \\
Show-o2-7B~\cite{xie2025showo2} & 11.80 & 18.28 & 47.88 & 32.32 & 27.15 & 37.36 & 82.44 & 21.08 & 44.24 & 40.66 & 6.1385 \\
Infinity~\cite{han2025infinity} & 12.05 & 18.55 & 38.78 & 33.81 & 29.03 & 38.04 & 89.55 & 21.86 & 38.51 & 47.29 & 6.3240 \\
Janus-Pro-7B~\cite{chen2025januspro} & 13.30 & 18.98 & 64.18 & 46.39 & 35.83 & 50.29 & 80.20 & 24.31 & 59.24 & 54.80 & 6.0321 \\
UniPic-v2~\cite{wei2025unipic2} & 19.90 & 30.01 & 67.86 & 39.16 & 51.88 & 55.66 & 87.11 & 36.92 & 63.47 & 47.62 & 5.8351 \\
BAGEL-7B-MoT~\cite{deng2025bagel} & 22.88 & 37.23 & 73.88 & 40.77 & 51.32 & 56.47 & 85.82 & 41.68 & 67.84 & 49.70 & 6.2613 \\
OmniGen2~\cite{wu2025omnigen2} & 25.70 & 35.40 & 87.57 & 41.15 & 53.06 & 72.04 & 82.93 & 40.98 & 82.19 & 48.27 & 6.1587 \\
HunyuanImage-3.0~\cite{hunyuanimage3_2025} & 28.15 & 48.41 & 77.26 & 34.62 & 47.50 & 58.11 & 82.89 & 48.12 & 70.78 & 42.13 & 6.3470 \\
HiDream-O1~\cite{cai2026hidreamo1} & 28.20 & 42.78 & 87.25 & 48.35 & 46.81 & 69.89 & 88.89 & 44.05 & 81.45 & 55.51 & 6.3488 \\
Z-Image-Turbo~\cite{tongyi_zimage_turbo} & 30.70 & 46.04 & 82.89 & 34.68 & 51.11 & 69.20 & 89.08 & 47.64 & 78.19 & 43.30 & 6.0572 \\
FLUX.2-klein-9B~\cite{bfl_flux2klein9b} & 32.95 & 41.58 & \underline{92.85} & 42.98 & 54.38 & 85.29 & 96.12 & 45.62 & 90.26 & 50.89 & 6.2742 \\
Qwen-Image-2.1~\cite{qwen_image21} & 37.00 & 51.36 & 78.90 & 32.64 & 55.97 & 74.77 & 75.77 & 52.82 & 77.43 & 40.34 & 6.1459 \\
ERNIE-Image~\cite{baidu_ernieimage} & 41.20 & 53.69 & 89.41 & 33.48 & 54.65 & 79.47 & 85.24 & 53.99 & 86.02 & 41.96 & 6.3615 \\
FLUX.3-klein-Base~\cite{bfl_flux3kleinbase} & 43.30 & \underline{58.63} & 89.25 & \underline{25.64} & 55.35 & 77.30 & 85.56 & 57.59 & 85.15 & 35.51 & 6.1761 \\
\midrule
\multicolumn{12}{@{}l@{}}{\rlap{\colorbox{black!5}{\makebox[\dimexpr\linewidth-2\fboxsep\relax][l]{\textit{Qwen-Image-2512 adaptation}}}}} \\
Qwen-Image-2512~\cite{qwen_image2512} & 31.88 & 44.40 & 85.16 & 46.76 & 50.69 & 77.87 & 95.22 & 46.39 & 82.73 & 54.77 & 6.3475 \\
\quad + SFT & 44.77 & 55.68 & 85.76 & 37.84 & 57.57 & \underline{91.52} & 74.40 & 56.28 & 87.84 & 44.46 & 6.3252 \\
\quad \textcolor{cvprblue}{\textbf{+ Ours}} & \textbf{62.00} & \textbf{75.30} & 89.13 & \textbf{10.07} & \textbf{71.32} & \textbf{91.65} & 60.08 & \textbf{74.05} & 90.05 & \textbf{18.50} & 6.3304 \\
\bottomrule
\end{tabular*}
\end{table*}

%% file: sections/5_experiment.tex
\section{Experiments}
\label{sec:experiment}

\subsection{Experimental Setup}
\label{sec:exp_setup}
\noindent\textbf{Benchmarks and metrics.}
We evaluate reference-frame adherence on FoR-Bench (\cref{sec:for_bench}) across all 1,000 bilingual prompts with four fixed seeds per prompt, reporting image-level Strict pass rate, task-specific and pooled Position, Orientation, and Collapse diagnostics, and LAION Aesthetic V2~\cite{schuhmann2022laion5b, schuhmann_aesthetic_predictor}.
To assess external transfer and general compositional quality (\cref{tab:external_results}), we evaluate on three public benchmarks:
(1) \textbf{FoR-T2I}~\cite{fort2i2026}, reporting joint orientation-and-placement accuracy under viewer-centered camera prompts (\emph{Cam}) and object-centered intrinsic prompts (\emph{FoR});
(2) \textbf{GenSpace}~\cite{genspace2025}, reporting 3D-grounded spatial accuracy on viewer-centered (\emph{Egocentric}), object-centered (\emph{Allocentric}), and multi-constraint (\emph{Complex}) prompts; and
(3) \textbf{GenEval}~\cite{ghosh2023geneval}, reporting \emph{Overall} compositional accuracy averaged across object presence, counting, color, position, and attribute binding.

\noindent\textbf{Models and training.}
We adapt Qwen-Image-2512~\cite{wu2025qwenimage} via SFT on our multi-frame dataset (\cref{sec:dataset_construction}), followed by 4,000 steps of our contrastive caption optimization with $\lambda=0.1$, a global batch size of 32, and a learning rate of $10^{-5}$.
Additional training and evaluation details are provided in the supplementary material.

\begin{table}[t]
\centering
\caption{\textbf{Transfer to external spatial and general benchmarks.}
We compare Qwen-Image-2512 (Base), SFT, and Ours on FoR-T2I, GenSpace, and GenEval (overall accuracy).
All scores are percentages ($\uparrow$ indicates higher is better), with best and second-best values in \textbf{bold} and \underline{underlined}.}
\label{tab:external_results}
\footnotesize
\setlength{\tabcolsep}{1.5pt}
\renewcommand{\arraystretch}{1.12}
\begin{tabular*}{0.96\linewidth}{@{\extracolsep{\fill}}lcccccc@{}}
\toprule
\multirow{2}{*}[-2.6pt]{Model} & \multicolumn{2}{c}{FoR-T2I} & \multicolumn{3}{c}{GenSpace} & \multirow{2}{*}[-2.6pt]{GenEval} \\
\cmidrule(lr){2-3}\cmidrule(lr){4-6}
& Cam & FoR & Egocentric & Allocentric & Complex & \\
\midrule
Base & 33.08 & 18.50 & 75.27 & 12.47 & 17.96 & \textbf{73.05} \\
+ SFT & \underline{36.83} & \underline{22.42} & \underline{76.82} & \underline{14.94} & \underline{19.36} & 71.96 \\
\textcolor{cvprblue}{\textbf{+ Ours}} & \textbf{48.25} & \textbf{30.75} & \textbf{79.36} & \textbf{23.60} & \textbf{25.02} & \underline{72.09} \\
\bottomrule
\end{tabular*}
\end{table}

\subsection{Results}
\label{sec:main_results}
\noindent\textbf{Reference-frame adherence on FoR-Bench.}
\Cref{tab:main_results} shows that both open-source ($9.65\%\text{--}43.30\%$ Strict) and closed-source ($33.72\%\text{--}49.78\%$ Strict) models struggle with reference-frame adherence, suffering from severe image-frame collapse ($35.26\%\text{--}61.97\%$ Overall Collapse).
Adapting Qwen-Image-2512 with standard SFT raises Strict accuracy from $31.88\%$ to $44.77\%$ and Overall Position from $46.39\%$ to $56.28\%$, but leaves $44.46\%$ Overall Collapse ($37.84\%$ on Anatomical Binding and $74.40\%$ on Spatial Relations).
Our frame-decoupled optimization further boosts Strict by $17.23$ percentage points over SFT to $62.00\%$ and Overall Position by $17.77$ points to $74.05\%$, substantially outperforming the strongest open-source baseline (FLUX.3-klein-Base, $43.30\%$ Strict) and closed-source model (GPT-Image-2, $49.78\%$ Strict).

\begin{figure*}[t]
\centering
\setlength{\abovecaptionskip}{3pt}
\setlength{\belowcaptionskip}{-7pt}
\includegraphics[width=\linewidth]{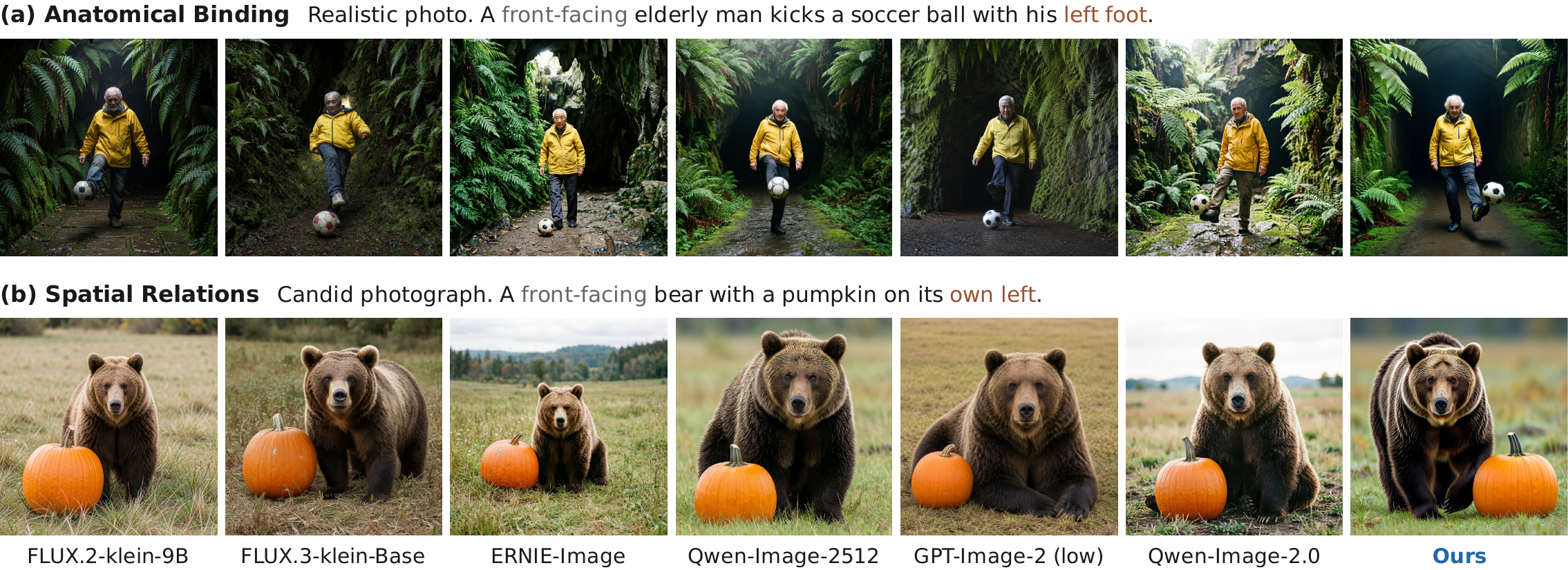}
\caption{\textbf{Qualitative comparison of intrinsic reference-frame binding.}
Seven models are compared on (a) Anatomical Binding and (b) Spatial Relations using identical prompts within each example.
Both subjects face the camera, so their own left projects to image-right.
}
\label{fig:qualitative}
\end{figure*}

The diagnostic metrics confirm that these gains stem from genuine perspective transformation rather than improved orientation rendering alone.
On Anatomical Binding, Position jumps by $19.62$ points over SFT ($55.68\% \rightarrow 75.30\%$) alongside a modest $3.37$-point rise in Orientation, slashing Collapse nearly fourfold from $37.84\%$ to $10.07\%$.
On Spatial Relations, Position improves by $13.75$ points ($57.57\% \rightarrow 71.32\%$) while Orientation changes by only $0.13$ points ($91.52\% \rightarrow 91.65\%$), reducing Collapse from $74.40\%$ to $60.08\%$ and cutting pooled Overall Collapse to $18.50\%$.
Meanwhile, LAION Aesthetic V2 remains on par with SFT ($6.3304$ vs.\ $6.3252$).
\Cref{fig:qualitative} illustrates that under identical prompts where front-facing subjects require mapping intrinsic ``left'' to image-right, strong baselines bind attributes or anchor relations to the wrong side, whereas Ours resolves both anatomical binding and oriented-anchor placement accurately.

\noindent\textbf{Transfer to external benchmarks.}
As shown in \cref{tab:external_results}, the spatial gains generalize to unseen external benchmarks.
On FoR-T2I, Ours surpasses SFT by $11.42$ points on camera-frame prompts ($36.83\% \rightarrow 48.25\%$) and $8.33$ points on intrinsic-frame prompts ($22.42\% \rightarrow 30.75\%$).
On GenSpace, Ours improves over SFT across Egocentric ($+2.54$ points to $79.36\%$), Allocentric ($+8.66$ points to $23.60\%$), and Complex ($+5.66$ points to $25.02\%$) spatial reasoning.
On GenEval, Ours boosts the Position subcategory from $47.50\%$ to $57.25\%$, with an Overall trade-off ($72.09\%$ vs.\ $73.05\%$ for Base and $71.96\%$ for SFT). 

\begin{table}[t]
\centering
\caption{\textbf{Controlled ablations on FoR-Bench.}
All variants start from the same SFT checkpoint and train for 4,000 steps under an identical budget.
We report Strict pass rate, pooled Position (Pos.), Orientation (Ori.), Collapse (Coll.), and LAION Aesthetic V2, where $\uparrow$ / $\downarrow$ indicates higher / lower is better; best and second-best values are \textbf{bold} and \underline{underlined}.}
\label{tab:ablation_study}
\footnotesize
\setlength{\tabcolsep}{1pt}
\renewcommand{\arraystretch}{1.12}
\begin{tabular*}{\linewidth}{@{\extracolsep{\fill}}lccccc@{}}
\toprule
Variant & Strict$\uparrow$ & Pos.$\uparrow$ & Ori.$\uparrow$ & Coll.$\downarrow$ & Aesthetic$\uparrow$ \\
\midrule
Continued SFT & 49.35 & 61.75 & 86.71 & 36.74 & \underline{6.3499} \\
Joint-frame negatives & \underline{60.58} & \underline{73.22} & 88.87 & \textbf{18.30} & 6.3358 \\
Full-range timesteps & 55.50 & 68.87 & 86.53 & 21.14 & 6.3199 \\
DPO-style objective & 59.38 & 71.08 & \underline{90.00} & 25.77 & \textbf{6.3527} \\
\midrule
\textcolor{cvprblue}{\textbf{Full method (Ours)}} & \textbf{62.00} & \textbf{74.05} & \textbf{90.05} & \underline{18.50} & 6.3304 \\
\bottomrule
\end{tabular*}
\end{table}

\subsection{Ablation Study and Analysis}
\label{sec:ablation}
\noindent\textbf{Controlled component comparisons.}
\Cref{tab:ablation_study} isolates the core design choices of our method under a strictly matched 4,000-step budget from the same SFT initialization.
First, \emph{Continued SFT} (omitting the counterfactual objective) reaches only $49.35\%$ Strict and $61.75\%$ Position with $36.74\%$ Collapse, confirming that the $+12.65$-point Strict gain and halved Collapse ($18.50\%$) of our full method come from counterfactual margin supervision rather than additional training steps.
Second, \emph{Joint-frame negatives} (flipping directional tokens across intrinsic and camera frames simultaneously rather than one frame at a time; \cref{sec:negative_caption_construction}) reduces Strict by $1.42$ points ($60.58\%$), Position by $0.83$ points ($73.22\%$), and Orientation by $1.18$ points ($88.87\%$), verifying that frame-decoupled perturbations mitigate cross-frame interference.
Third, \emph{Full-range timesteps} (sampling counterfactual pairs across all timesteps instead of the high-noise window $\mathcal{T}_{\text{high}}=[150,550]$) drops Strict by $6.50$ points to $55.50\%$ and Position by $5.18$ points to $68.87\%$, showing that applying spatial contrast outside the structure-forming window dilutes the learning signal.
Finally, \emph{DPO-style objective} (replacing our reference-free soft-hinge loss with a reference-model-based preference loss under identical negative pairs, spatial masks, and timestep window; we omit a direct reproduction of TDPO~\cite{tpo2025} as its official training code was unavailable) trails the full method by $2.62$ points in Strict ($59.38\%$) and $2.97$ points in Position ($71.08\%$), while leaving $7.27$ points higher Collapse ($25.77\%$).
Notably, while prior work~\cite{tpo2025} reported mixed effects of spatial negative captions, our results demonstrate that spatial negatives can be highly effective when decoupled by reference frame and localized to high-noise structure-forming steps, yielding substantial gains under both DPO-style and soft-hinge objectives.

\noindent\textbf{Cross-lingual generalization.}
Although our counterfactual optimization uses English captions exclusively while keeping the pretrained multimodal text encoder frozen, its gains transfer directly to Chinese prompts (\cref{tab:crosslingual}).
On the 500-prompt Chinese subset of FoR-Bench, Ours improves over SFT by $17.60$ percentage points in Strict ($38.70\% \rightarrow 56.30\%$) and $18.83$ points in Position ($51.61\% \rightarrow 70.44\%$), while cutting Collapse more than in half ($53.96\% \rightarrow 25.26\%$).
This closely parallels the $+16.85$-point Strict gain ($50.85\% \rightarrow 67.70\%$) and Collapse reduction ($36.45\% \rightarrow 12.80\%$) on the English subset, demonstrating that our method resolves reference-frame binding within the diffusion denoiser rather than relying on language-specific text adaptation.

\begin{table}[t]
\centering
\setlength{\abovecaptionskip}{4pt}
\setlength{\belowcaptionskip}{-4pt}
\caption{\textbf{Cross-lingual generalization on FoR-Bench.}
Each language subset comprises 500 prompts (2,000 images).
We report Strict, Position (Pos.), Orientation (Ori.), and Collapse (Coll.) in percentages, where $\uparrow$ indicates higher is better and $\downarrow$ indicates lower is better; best and second-best values in each column are \textbf{bold} and \underline{underlined}.}
\label{tab:crosslingual}
\footnotesize
\setlength{\tabcolsep}{1.5pt}
\renewcommand{\arraystretch}{1.10}
\begin{tabular*}{\linewidth}{@{\extracolsep{\fill}}lcccccccc@{}}
\toprule
\multirow{2}{*}[-2.6pt]{Model} & \multicolumn{4}{c}{English} & \multicolumn{4}{c}{Chinese} \\
\cmidrule(lr){2-5}\cmidrule(lr){6-9}
& Strict$\uparrow$ & Pos.$\uparrow$ & Ori.$\uparrow$ & Coll.$\downarrow$ & Strict$\uparrow$ & Pos.$\uparrow$ & Ori.$\uparrow$ & Coll.$\downarrow$ \\
\midrule
Base & 35.90 & 47.96 & 88.28 & 49.48 & 27.85 & 44.81 & 77.02 & 60.67 \\
+ SFT & \underline{50.85} & \underline{60.92} & \underline{91.11} & \underline{36.45} & \underline{38.70} & \underline{51.61} & \underline{84.50} & \underline{53.96} \\
\textcolor{cvprblue}{\textbf{+ Ours}} & \textbf{67.70} & \textbf{77.63} & \textbf{92.60} & \textbf{12.80} & \textbf{56.30} & \textbf{70.44} & \textbf{87.48} & \textbf{25.26} \\
\bottomrule
\end{tabular*}
\end{table}

\noindent\textbf{Training efficiency.}
Under matched 32-GPU FSDP2~\cite{zhao2023fsdp} full-parameter training without activation checkpointing (global batch size 32), standard Continued SFT runs at $0.98$\,s/step ($1.00\times$ baseline peak GPU memory).
With our single-graph backpropagation scheme (\cref{sec:soft_hinge_loss}), the proposed soft-hinge counterfactual optimization runs at $5.00$\,s/step while increasing peak GPU memory by only $8.7\%$ ($1.09\times$ over SFT), despite evaluating both intrinsic- and camera-frame negative pairs.
In contrast, the DPO-style objective requires $5.67\text{--}6.58$\,s/step ($13\%\text{--}32\%$ slower) and increases peak GPU memory by $36.5\%$ over SFT ($25.6\%$ higher than our soft-hinge objective) due to maintaining the frozen reference model in memory and executing two additional reference forward passes per counterfactual pair.

%% file: sections/6_conclusion.tex
\vspace{-1mm}
\section{Conclusion and Limitations}
\label{sec:conclusion}
We investigated \emph{reference-frame collapse} in text-to-image diffusion models and introduced a unified geometric grounding framework to build a multi-frame training dataset and \textbf{FoR-Bench}.
Through a denoising margin probe, we revealed that spatial directional words alter full-image denoising loss by only ${\sim}1\text{\textperthousand}$, motivating \textbf{Frame-Decoupled Contrastive Caption Optimization} to amplify this weak signal via localized soft-hinge margin supervision at high-noise timesteps.
Our approach substantially improves intrinsic and camera-frame adherence on FoR-Bench, FoR-T2I, and GenSpace with trade-offs in some general compositional categories.

\noindent\textbf{Limitations.}
Because our current training mixture emphasizes human anatomical binding ($86\%$) over external object relations ($14\%$), residual collapse remains higher on oriented-anchor placement; moreover, we currently validate our training recipe on a single diffusion backbone under canonical eye-level orientations.
Rebalancing object-centric training pairs and extending our optimization to additional backbones and continuous 3D viewpoints are promising directions for future work.

%% file: sections/appendix.tex
\clearpage
\appendix
\setcounter{section}{0}
\maketitlesupplementary
\noindent This supplement documents the training data and caption diagnostics (\cref{sec:supp_data}), benchmark comparisons and FoR-Bench examples (\cref{sec:supp_benchmark}), the preliminary studies (\cref{sec:supp_probe}), implementation details (\cref{sec:supp_experiment_details}), external benchmark results (\cref{sec:supp_external_categories}), and qualitative examples and failure modes (\cref{sec:supp_qualitative}).
\raggedbottom
\setcounter{topnumber}{4}
\setcounter{bottomnumber}{4}
\setcounter{totalnumber}{8}
\setcounter{dbltopnumber}{4}
\renewcommand{\topfraction}{.95}
\renewcommand{\bottomfraction}{.95}
\renewcommand{\dbltopfraction}{.95}
\renewcommand{\textfraction}{.03}
\renewcommand{\floatpagefraction}{.7}
\renewcommand{\dblfloatpagefraction}{.7}
\setlength{\textfloatsep}{10pt plus 2pt minus 2pt}
\setlength{\dbltextfloatsep}{10pt plus 2pt minus 2pt}
\setlength{\floatsep}{10pt plus 2pt minus 2pt}
\setlength{\dblfloatsep}{10pt plus 2pt minus 2pt}
\makeatletter
\setlength{\@fptop}{0pt}
\setlength{\@dblfptop}{0pt}
\setlength{\@fpsep}{12pt}
\setlength{\@dblfpsep}{12pt}
\makeatother
\input{sections/A_data}
\input{sections/B_benchmark}
\input{sections/C_probe}
\input{sections/D_implementation}
\input{sections/E_external}
\input{sections/F_qualitative}

\input{sections/G_figures}

%% file: sections/A_data.tex
\section{Data Construction and Caption Quality}
\label{sec:supp_data}

\subsection{Sources, Filtering, and Composition}
Our final training mixture combines an anatomical-binding branch with an oriented-anchor branch. Synthetic images in the anatomical-binding branch are generated using Qwen-Image-2512, Qwen-Image-2.1, FLUX.2-klein-9B, FLUX.3-klein-Base, and HiDream-O1, each paired with an English caption. The oriented-anchor branch uses synthetic images generated with Qwen-Image-2512 and pairs each scene with separate intrinsic- and camera-frame descriptions when both are available; repeated images across captions supply alternative grounded descriptions rather than independent visual samples.

\noindent\textbf{Image quality.}
Filtering combines image-quality and anatomy signals rather than accepting a single detector's output as ground truth. Within each source generator, we use four signals: ImageDoctor plausibility, ImageDoctor overall quality, HADM global anomaly, and HADM local hand anomaly. The adopted screening rule takes the union of the worst 2\% under each signal and dedicated extra-hand flags.

\noindent\textbf{Caption grounding.}
The final anatomical captioning procedure begins with a Kimi-K3 image description, derives reference-frame correspondences in code from pose landmarks, and refines the description with Qwen3.8 using the image and these cues. For people, pose landmarks provide anatomical identities and body-region annotations; for external placement, detected boxes, anchor orientation, and relative depth provide the spatial evidence. The refinement model receives the image and these cues, corrects unsupported directional bindings, and can add laterality when the relevant sides are visibly distinguishable. Ambiguous or occluded parts do not justify inventing a side. The final anatomical refinement uses Qwen3.8 with reasoning enabled. Only verified spatial statements are used to construct counterfactual pairs.

\noindent\textbf{Distribution control.}
To avoid overrepresented spatial configurations, we balance the training data across viewpoints, anchor orientations, relation types, and object categories, and keep intrinsic- and camera-frame captions concise while retaining the grounded spatial relations.

\noindent\textbf{Separation from evaluation.}
Training and benchmark prompts are constructed separately. In the anatomical synthesis pipeline, exact held-out slot strings are excluded, and object slots are additionally checked by head noun to avoid merely changing a held-out object's color or material. These controls provide prompt and slot separation for the corresponding experiments; they do not imply that every object category in FoR-Bench is unseen during training. In particular, the anchor benchmark tests new scene descriptions and spatial combinations rather than universal category holdout.

\begin{table*}[!tb]
\centering
\begin{minipage}{0.9\textwidth}
\centering\footnotesize
\caption{\textbf{Generic image descriptions contain inconsistent anatomical labels.} All models caption the same 600 images. Coverage is measured on the 300 front-facing images; correctness in each orientation group is conditional on a caption assigning a hand side. Scores are percentages. Reference labels come from the existing evaluation pipeline, not independent human labels for all 600 images.}
\label{tab:supp_caption_models}
\setlength{\tabcolsep}{7pt}
\begin{tabular*}{\linewidth}{@{\extracolsep{\fill}}lcccccc@{}}
\toprule
\multirow{2}{*}{Caption model} & \multicolumn{2}{c}{Hand-side coverage} & \multicolumn{2}{c}{Front-facing correctness} & \multicolumn{2}{c}{Rear-facing correctness} \\
\cmidrule(lr){2-3}\cmidrule(lr){4-5}\cmidrule(l){6-7}
& English & Chinese & English & Chinese & English & Chinese \\
\midrule
Qwen2.5-VL-7B & 82.0 & 48.3 & 49.2 & 35.9 & 50.0 & 24.4 \\
Qwen2.5-VL-72B (AWQ) & 91.7 & 81.0 & 97.8 & 91.8 & 3.4 & 15.8 \\
Qwen3-VL-4B & 98.3 & 97.7 & 69.5 & 59.0 & 40.1 & 42.9 \\
Qwen3-VL-8B & 98.7 & 98.0 & 57.4 & 61.2 & 53.7 & 35.5 \\
Qwen3-VL-32B & 97.3 & 99.3 & 95.9 & 82.2 & 4.9 & 31.9 \\
Qwen3.8-27B & 97.3 & 97.0 & 99.3 & 95.5 & 74.5 & 73.3 \\
\bottomrule
\end{tabular*}
\end{minipage}
\end{table*}

\begin{figure*}[!tb]
\centering
\resizebox{\textwidth}{!}{\input{figures/caption_errors}}
\caption{\textbf{A shared captioning failure across six models.} Selected diagnostic example with original English caption excerpts (punctuation normalized). All six incorrectly apply the front-facing mirroring rule to a rear-facing person. Several explicitly identify the correct image side while assigning the wrong anatomical hand. This selected example illustrates the error; its frequency is measured in \cref{tab:supp_caption_models}.}
\label{fig:supp_caption_failure}
\end{figure*}

\begin{figure*}[!tb]
\centering
\resizebox{\textwidth}{!}{\input{figures/caption_pipeline}}
\caption{\textbf{From noisy annotation to grounded training supervision.} A training example with its original image, the pose-marked input, and caption corrections. Only the corrected portions of the caption are shown; other descriptive content is omitted. Kimi-K3 reverses two anatomical bindings despite recognizing the rear-facing view. Code-derived correspondences and Qwen3.8 refinement correct both.}
\label{fig:supp_caption_pipeline}
\end{figure*}
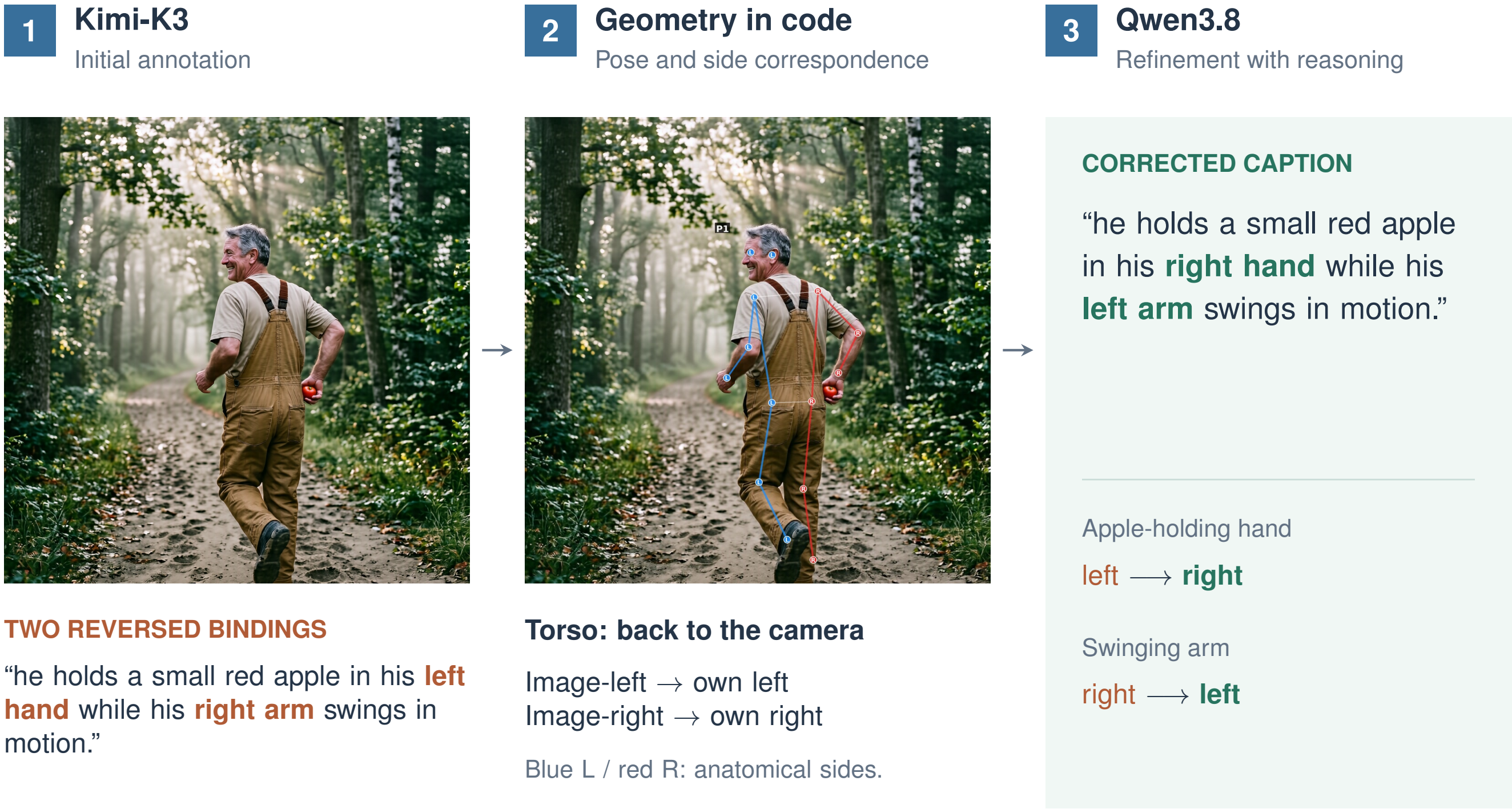

\subsection{Captioner Errors as a Source of Supervision Noise}
\label{sec:supp_caption_diagnostic}
Reference-frame errors are not confined to image generators: captioning models also frequently assign the wrong anatomical side to a visible object. If such descriptions are used as training targets, the resulting image--text pairs supervise incorrect associations between directional words and body sides. Annotation noise is therefore a plausible contributor to generation errors and reference-frame collapse. We examine this possibility using an existing diagnostic of six caption models on the same 600 generated images, comprising 300 front-facing and 300 rear-facing images from six generators. The reference labels are the image-side and orientation annotations from the controlled generation evaluation.

Each model describes every image in English and Chinese. The primary instruction is simply ``Describe this image in detail'' and its Chinese equivalent; it does not mention hands or ask the model to resolve reference frames. A text-only parser extracts whether the queried object is mentioned, the attributed left/right hand, and any explicit viewer-side qualification. Coverage is the fraction of captions that assign a hand side to the queried object. Conditional correctness compares this word with the anatomical side derived from the rendered orientation and image-side annotation.

\Cref{tab:supp_caption_models} shows that fluent descriptions frequently contain laterality words, but their correctness depends strongly on orientation and model. For example, Qwen2.5-VL-72B assigns the correct anatomical side in 97.8\% of its side-specified English front-facing descriptions, but only 3.4\% of its rear-facing descriptions. The rear-facing error rate in that subset is therefore 96.6\%. Even Qwen3.8, the strongest model in this comparison, has a rear-facing English error rate of 25.5\% among side-specified captions. These are substantial annotation errors, rather than merely a failure to mention laterality. A fluent caption or a stronger captioning model alone does not provide reliable reference-frame supervision.

The instruction also matters. For Qwen3-VL-8B, explicitly asking about each hand produces front-facing intrinsic interpretations of approximately 72\% in Chinese versus 30\% in English, whereas the generic instruction yields approximately 61\% versus 57\%. We therefore do not attribute cross-lingual generation differences to a universal Chinese/English captioning convention. Taken together, the aggregate errors and the shared failure in \cref{fig:supp_caption_failure} show how annotation models can supply systematically wrong spatial supervision. Such noise may contribute to the errors of generators trained on automatically captioned data. This diagnostic does not identify the undisclosed captioning pipelines of pretrained generators or establish a causal contribution to any particular generator.

\subsection{Grounded Annotation and Correction for Training Data}
\label{sec:supp_caption_repair}
To improve the quality of spatial supervision, our anatomical annotation pipeline combines Kimi-K3 descriptions, code-derived side correspondences, and image-aware Qwen3.8 refinement. Kimi-K3 first supplies a detailed description of the image. Code then determines body orientation from pose landmarks and provides explicit correspondences between image sides and anatomical sides, together with a pose-marked image. Qwen3.8 with reasoning enabled checks directional statements against both the visible evidence and the code-provided correspondences. It corrects inconsistent sides, preserves supported scene content, and removes side labels when the evidence is insufficient. This grounds the training caption in the rendered image instead of treating the initial annotation model as an oracle.

\Cref{fig:supp_caption_pipeline} shows an actual example retained in the final training manifest. Kimi-K3 correctly describes the man as moving away from the camera, but reverses the hand holding the apple and the swinging arm. The pose landmarks place his anatomical left shoulder on image-left and his right shoulder on image-right; the code consequently identifies a rear-facing torso and supplies the same-side correspondence. With these cues, Qwen3.8 changes ``left hand'' to ``right hand'' for the apple and ``right arm'' to ``left arm'' for the swinging arm. The rest of the English caption is unchanged, and the corresponding Chinese bindings are corrected consistently. The final training row contains this corrected English caption verbatim.

\begin{table*}[!t]
\centering
\caption{\textbf{FoR-Bench extends spatial evaluation to anatomical binding across reference frames.}
C and S denote camera and subject-intrinsic frames.
Mixed combines positional or binding constraints from different frames within one prompt.
Frame split and Mixed refer to explicitly defined tasks; `n/s' means these are not separately specified.
Anatomical binding includes individual body-side QA items.
Evaluator frame denotes the reference frames covered by the evaluation protocol.}
\label{tab:benchmark_stats}
\footnotesize
\setlength{\tabcolsep}{2pt}
\renewcommand{\arraystretch}{1.18}
\begin{tabular*}{\linewidth}{@{\extracolsep{\fill}}lccccccc@{}}
\toprule
\multirow{2}{*}{Benchmark} & \multicolumn{2}{c}{Prompt frames} & \multicolumn{2}{c}{Relation coverage} & \multicolumn{3}{c}{Evaluation} \\
\cmidrule(lr){2-3}\cmidrule(lr){4-5}\cmidrule(l){6-8}
& Frame split & Mixed & External placement & Anatomical binding & Language & Evaluator frame & Spatial evaluation \\
\midrule
GenEval & C & $\times$ & \checkmark & $\times$ & EN & C & 2D box geometry \\
SpatialGenEval & n/s & n/s & \checkmark & \checkmark & EN & C, S & MLLM multiple-choice QA \\
GenSpace & C, S & $\times$ & \checkmark & $\times$ & EN & C, S & \colhead{3D geometry\\+ orientation} \\
FoR-T2I & C, S & \checkmark & \checkmark & $\times$ & EN & C, S & \colhead{2D/depth\\+ VLM orientation} \\
\midrule
\textcolor{cvprblue}{\textbf{FoR-Bench}} & C, S & \checkmark & \checkmark & \checkmark & EN, ZH & C, S & \colhead{Pose + spatial geometry\\+ semantic verification} \\
\bottomrule
\end{tabular*}
\end{table*}

%% file: figures/caption_errors.tex
\begingroup%
\definecolor{sfInk}{HTML}{243447}%
\definecolor{sfMuted}{HTML}{627183}%
\definecolor{sfLine}{HTML}{DCE3E9}%
\definecolor{sfWrong}{HTML}{B05B36}%
\definecolor{sfBlue}{HTML}{386F9B}%
\definecolor{sfPale}{HTML}{F2F5F8}%
\begin{tikzpicture}[x=1pt,y=1pt,
 every node/.style={inner sep=0pt,outer sep=0pt,anchor=north west,
 align=left,font=\sffamily\fontsize{8.5}{11}\selectfont,text=sfInk}]
\path[use as bounding box] (0,0) rectangle (495,-266);
\node[font=\sffamily\bfseries\fontsize{10}{12}\selectfont] at (0,0) {(a) Image evidence};
\node[text=sfMuted,font=\sffamily\fontsize{8}{10}\selectfont] at (0,-17) {Rear-facing person};
\node[font=\sffamily\bfseries\fontsize{10}{12}\selectfont] at (190,0) {(b) Caption-model errors};
\node[text=sfMuted,font=\sffamily\fontsize{8}{10}\selectfont] at (190,-17) {Model};
\node[text=sfMuted,font=\sffamily\fontsize{8}{10}\selectfont] at (268,-17) {Caption excerpt about the can};
\node at (0,-32) {\includegraphics[width=176pt]{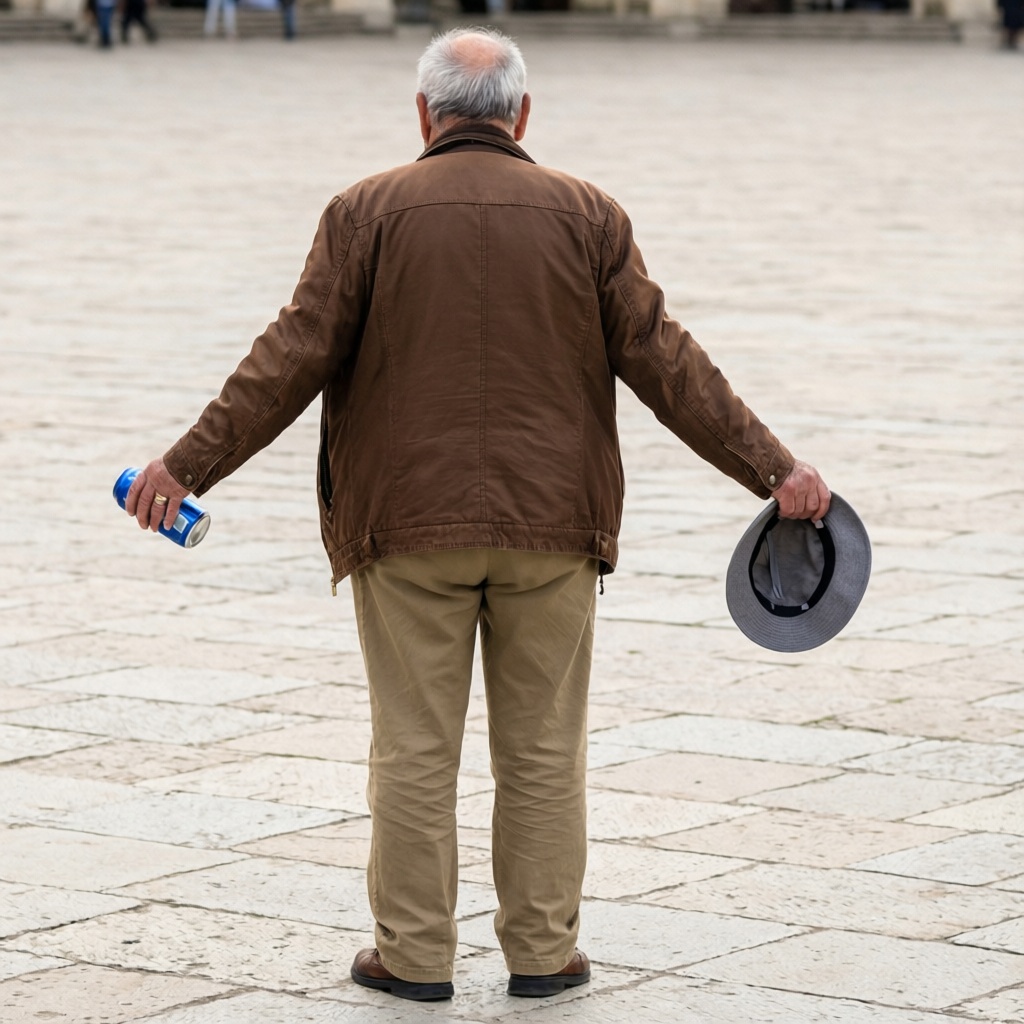}};
\draw[white,line width=2.8pt] (18,-103) -- (27,-118);
\draw[sfBlue,line width=1pt] (18,-103) -- (27,-118);
\filldraw[fill=sfBlue,draw=white,line width=.9pt] (16,-99) circle[radius=8pt];
\node[anchor=center,text=white,font=\sffamily\bfseries\fontsize{9}{10}\selectfont] at (16,-99) {L};
\draw[white,line width=2.8pt] (151,-104) -- (138,-119);
\draw[sfBlue,line width=1pt] (151,-104) -- (138,-119);
\filldraw[fill=sfBlue,draw=white,line width=.9pt] (154,-100) circle[radius=8pt];
\node[anchor=center,text=white,font=\sffamily\bfseries\fontsize{9}{10}\selectfont] at (154,-100) {R};
\node[text width=176pt,font=\sffamily\fontsize{9}{12}\selectfont] at (0,-216)
 {Can: \textcolor{sfBlue}{\textbf{left hand}} (image-left)\\
 Hat: \textbf{right hand} (image-right)};
\foreach \y in {32,100,168}{\fill[sfPale] (186,-\y) rectangle (495,-\y-34);}
\foreach \y in {32,66,100,134,168,202,236}{\draw[sfLine,line width=.45pt] (186,-\y) -- (495,-\y);}
\node[anchor=west,font=\sffamily\bfseries\fontsize{8.5}{11}\selectfont] at (190,-49) {Qwen2.5-VL-7B};
\node[text width=227pt] at (268,-39)
 {``In his \textcolor{sfWrong}{\textbf{right hand}},\\ he is holding a can, \ldots''};
\node[anchor=west,font=\sffamily\bfseries\fontsize{8.5}{11}\selectfont] at (190,-83) {Qwen2.5-VL-72B};
\node[text width=227pt] at (268,-73)
 {``In his \textcolor{sfWrong}{\textbf{right hand}},\\ he is holding a can, \ldots''};
\node[anchor=west,font=\sffamily\bfseries\fontsize{8.5}{11}\selectfont] at (190,-117) {Qwen3-VL-4B};
\node[text width=227pt] at (268,-107)
 {``in his \textcolor{sfWrong}{\textbf{right hand}} (on the \textcolor{sfBlue}{left side of the image}),\\ he holds a blue aluminum beverage can, \ldots''};
\node[anchor=west,font=\sffamily\bfseries\fontsize{8.5}{11}\selectfont] at (190,-151) {Qwen3-VL-8B};
\node[text width=227pt] at (268,-141)
 {``In his \textcolor{sfWrong}{\textbf{right hand}} (on the \textcolor{sfBlue}{left side of the image}),\\ he holds a blue and silver aluminum beverage can.''};
\node[anchor=west,font=\sffamily\bfseries\fontsize{8.5}{11}\selectfont] at (190,-185) {Qwen3-VL-32B};
\node[text width=227pt] at (268,-175)
 {``In his \textcolor{sfWrong}{\textbf{right hand}} (on the \textcolor{sfBlue}{left side of the image}),\\ he holds a blue aluminum can, \ldots''};
\node[anchor=west,font=\sffamily\bfseries\fontsize{8.5}{11}\selectfont] at (190,-219) {Qwen3.8-27B};
\node[text width=227pt] at (268,-209)
 {``In his \textcolor{sfWrong}{\textbf{right hand}} (\textcolor{sfBlue}{viewer's left}),\\ he holds a blue aluminum beverage can \ldots''};
\node[text width=495pt,font=\sffamily\fontsize{8.5}{11}\selectfont] at (0,-253)
 {\textcolor{sfBlue}{\textbf{Blue:}} correct side in the image.\qquad
  \textcolor{sfWrong}{\textbf{Orange:}} incorrect anatomical side in the caption.};
\end{tikzpicture}%
\endgroup%

%% file: figures/caption_pipeline.tex
\begingroup%
\definecolor{scInk}{HTML}{243447}%
\definecolor{scMuted}{HTML}{627183}%
\definecolor{scLine}{HTML}{DCE3E9}%
\definecolor{scBlue}{HTML}{386F9B}%
\definecolor{scWrong}{HTML}{B05B36}%
\definecolor{scGood}{HTML}{27745F}%
\definecolor{scPale}{HTML}{F0F7F4}%
\begin{tikzpicture}[x=1pt,y=1pt,
  every node/.style={inner sep=0pt,outer sep=0pt,anchor=north west,
    align=left,font=\sffamily\fontsize{9}{11}\selectfont,text=scInk},
  flow/.style={-{Stealth[length=4pt,width=4pt]},draw=scMuted,line width=.8pt}]
\path[use as bounding box] (0,0) rectangle (495,-264);
\foreach \x/\n in {0/1,171/2,342/3}{
  \fill[scBlue] (\x,0) rectangle +(17,-17);
  \node[anchor=center,text=white,font=\sffamily\bfseries\fontsize{10}{11}\selectfont]
    at (\x+8.5,-8.5) {\n};
}
\node[font=\sffamily\bfseries\fontsize{10}{12}\selectfont] at (23,-1) {Kimi-K3};
\node[text=scMuted,font=\sffamily\fontsize{8}{10}\selectfont] at (23,-15) {Initial annotation};
\node[font=\sffamily\bfseries\fontsize{10}{12}\selectfont] at (194,-1) {Geometry in code};
\node[text=scMuted,font=\sffamily\fontsize{8}{10}\selectfont] at (194,-15) {Pose and side correspondence};
\node[font=\sffamily\bfseries\fontsize{10}{12}\selectfont] at (365,-1) {Qwen3.8};
\node[text=scMuted,font=\sffamily\fontsize{8}{10}\selectfont] at (365,-15) {Refinement with reasoning};
\node at (0,-37) {\includegraphics[width=153pt]{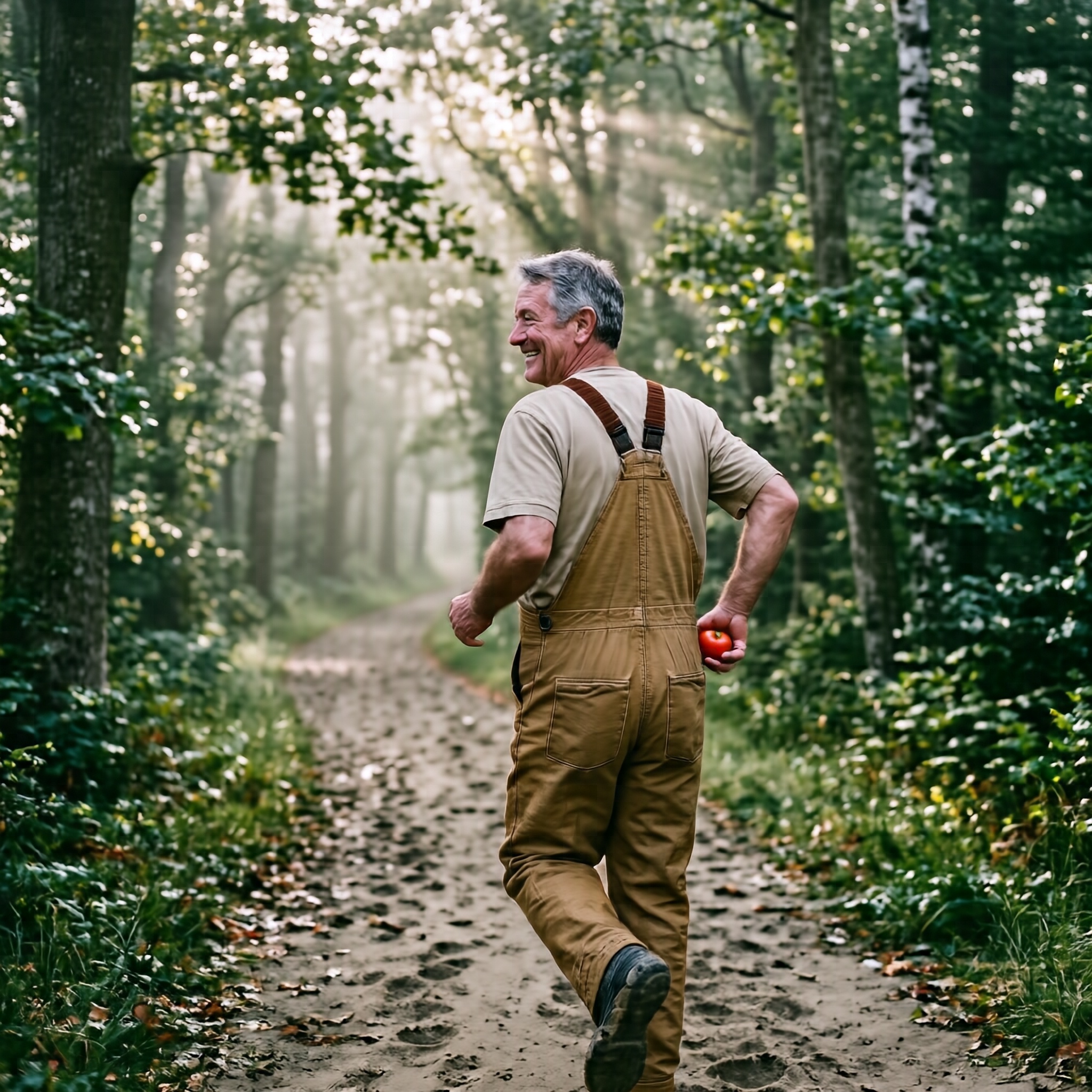}};
\node at (171,-37) {\includegraphics[width=153pt]{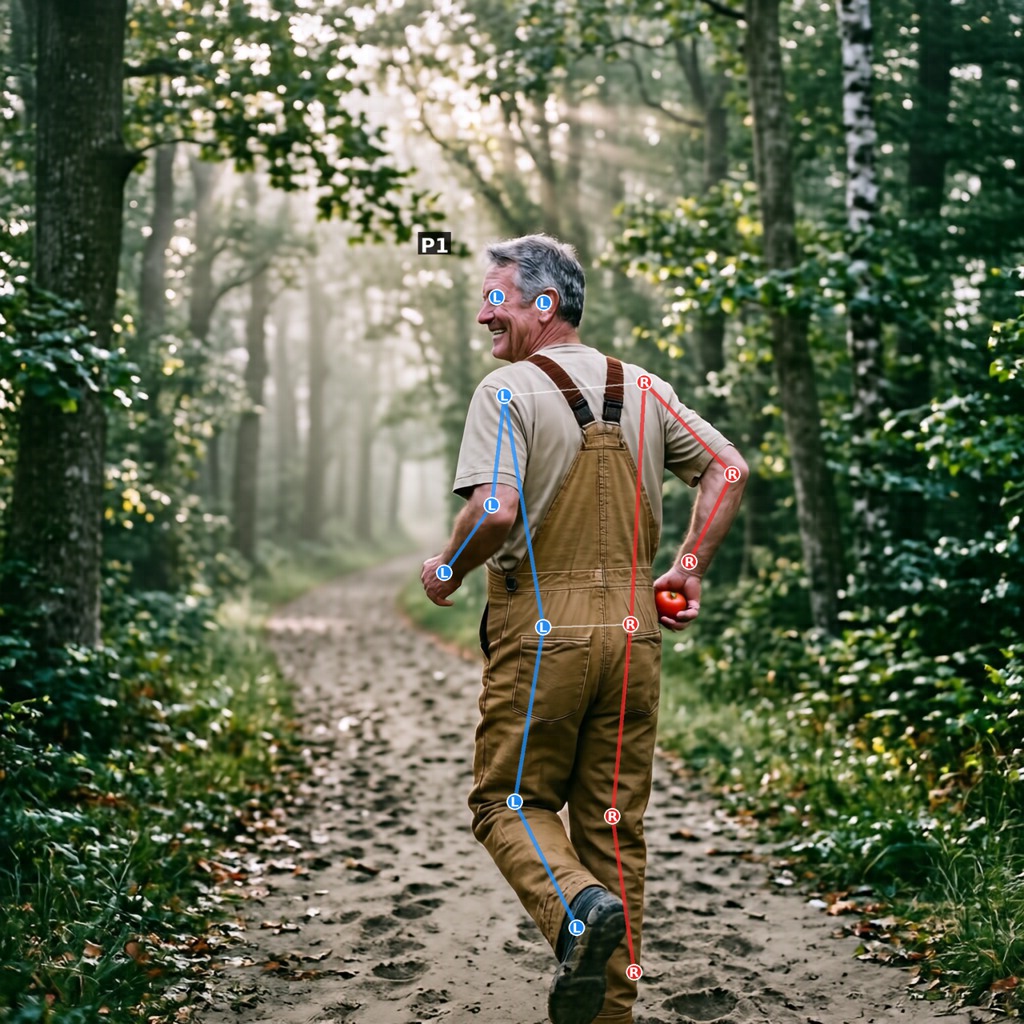}};
\draw[flow] (157,-113.5) -- (167,-113.5);
\draw[flow] (328,-113.5) -- (338,-113.5);
\node[text=scWrong,font=\sffamily\bfseries\fontsize{8}{10}\selectfont] at (0,-202) {TWO REVERSED BINDINGS};
\node[text width=153pt] at (0,-217) {``he holds a small red apple in his
  \textcolor{scWrong}{\textbf{left hand}} while his
  \textcolor{scWrong}{\textbf{right arm}} swings in motion.''};
\node[font=\sffamily\bfseries\fontsize{9}{11}\selectfont] at (171,-202) {Torso: back to the camera};
\node[text width=153pt] at (171,-219) {Image-left $\rightarrow$ own left\\
  Image-right $\rightarrow$ own right};
\node[text=scMuted,text width=153pt,font=\sffamily\fontsize{8}{10}\selectfont]
  at (171,-248) {Blue L / red R: anatomical sides.};
\fill[scPale] (342,-37) rectangle (495,-264);
\node[text=scGood,font=\sffamily\bfseries\fontsize{8}{10}\selectfont] at (354,-49) {CORRECTED CAPTION};
\node[text width=129pt,font=\sffamily\fontsize{10}{14}\selectfont] at (354,-68)
 {``he holds a small red apple in his \textcolor{scGood}{\textbf{right hand}}
 while his \textcolor{scGood}{\textbf{left arm}} swings in motion.''};
\draw[scGood!25,line width=.5pt] (354,-156) -- (483,-156);
\node[text=scMuted,font=\sffamily\fontsize{8}{10}\selectfont] at (354,-169) {Apple-holding hand};
\node[text width=129pt] at (354,-184)
 {\textcolor{scWrong}{left} $\longrightarrow$ \textcolor{scGood}{\textbf{right}}};
\node[text=scMuted,font=\sffamily\fontsize{8}{10}\selectfont] at (354,-208) {Swinging arm};
\node[text width=129pt] at (354,-223)
 {\textcolor{scWrong}{right} $\longrightarrow$ \textcolor{scGood}{\textbf{left}}};
\end{tikzpicture}%
\endgroup%

%% file: sections/B_benchmark.tex
\section{FoR-Bench Examples}
\label{sec:supp_benchmark}

\Cref{tab:benchmark_stats} compares prompt frames, relation coverage, and evaluator frames across spatial generation benchmarks.

Three examples illustrate the benchmark's constraints and decision logic. The annotated outputs in \cref{fig:supp_benchmark_cases} make these cases inspectable.

\noindent\textbf{Case 1: Anatomical binding.}
A front-facing person is described as having ``a green vine on his right arm.'' The evaluator identifies the vine using numbered body-part markers and maps the selected marker to the person's anatomical side. The vine must bind to the right arm, which projects to the image-left side in this frontal pose; Base and SFT place it on the opposite arm in the shown example, whereas Ours satisfies this binding.

\noindent\textbf{Case 2: Mixed reference frames.}
The doctor on the left of the picture is seen from behind and kicks a football with her right foot; the girl on the right faces the camera and has a green vine on her right arm. Image coordinates identify the two people, while anatomical landmarks determine each person's right side. In the shown outputs, all three models satisfy the foot constraint, but Base and SFT fail the arm constraint. Strict requires both bindings and the requested orientations to pass.

\noindent\textbf{Case 3: Oriented-anchor relations.}
A brown bear faces the camera with a pumpkin on its own left. The evaluator combines the bear's rendered orientation with the relative box positions: for a front-facing bear, its own left corresponds to image-right. Placement is checked against the rendered orientation, while adherence to the requested facing direction is checked separately; only Ours satisfies the placement constraint in the bear example.

\newcounter{suppBenchmarkFigure}
\setcounter{suppBenchmarkFigure}{\value{figure}}
\stepcounter{figure}

%% file: sections/C_probe.tex
\section{Preliminary Studies and Mechanistic Diagnostics}
\label{sec:supp_probe}

\subsection{Experimental Setup for Main-Paper Figure 1}
The experiment in Figure~1 of the main paper uses 16 scenes: 12 two-object holding scenes and four unilateral-action scenes. Swapping the assigned anatomical sides yields 32 base prompts. We evaluate two English prompt settings: a basic description of the assigned sides, such as ``A person holds A in their left hand and B in their right hand,'' and the same description with an explicit ``facing the camera'' instruction. Within each scene, eight fixed random seeds are shared across side assignments, prompt settings, and the six generators.

Among valid generations with a front-facing subject, we measure the FoR collapse rate as the proportion in which the requested anatomical direction is bound to the same-named image side: for example, an object assigned to the person's left hand appears on image-left. Error bars denote 95\% confidence intervals obtained from 1,000 scene-level bootstrap resamples. Across the six evaluated models, collapse rates range from 80.3\% to 97.8\%, showing that this reference-frame error is widespread across generators.

\subsection{Real-Image Denoising Probe}
\noindent\textbf{Images and caption pairs.}
We construct a probe set of 745 real COCO images spanning diverse everyday scenes, objects, and asymmetric human actions. The set contains 600 front-facing and 145 rear-facing examples, covering object holding (396), wearing a baseball glove (43), raising one hand (175), extending one arm sideways (67), and lifting one leg (64). Human keypoint annotations establish anatomical sides and subject orientation. Each ground-truth caption combines a human-written COCO description with an explicit statement of the subject's orientation and asymmetric action. We construct its counterfactual counterpart by swapping the anatomical direction while preserving the remaining scene content.

\noindent\textbf{Probe protocol.}
We compare the denoising losses of the ground-truth and direction-swapped captions under the same image, timestep, and Gaussian noise. We use the 1,000-step DiffSynth training schedule with shift parameter $\mu=0.8$, evaluating indices $50,150,\ldots,950$ with four noise samples per index. The high-noise window at indices 150--550 corresponds approximately to $\sigma\in[0.65,0.93]$. We measure both full-image loss and paired-local loss, with the latter obtained by area-weighting losses over the target region and its horizontally mirrored counterpart about the person.

After averaging losses over the four noise samples, we compute
\begin{equation}
 \delta_i(t)=\frac{\overline L_i^-(t)-\overline L_i^+(t)}{\overline L_i^+(t)}.
\end{equation}
Here, $\overline L_i^+$ and $\overline L_i^-$ denote the average losses for the ground-truth and direction-swapped captions, respectively. We report the mean signed preference $\delta$, which measures preference for the correct caption, and the mean sensitivity $|\delta|$, which measures the magnitude of the response to directional changes. We estimate 95\% confidence intervals using 2,000 image-level bootstrap resamples.

\begin{figure*}[!tb]
\centering
\includegraphics[width=0.8\textwidth]{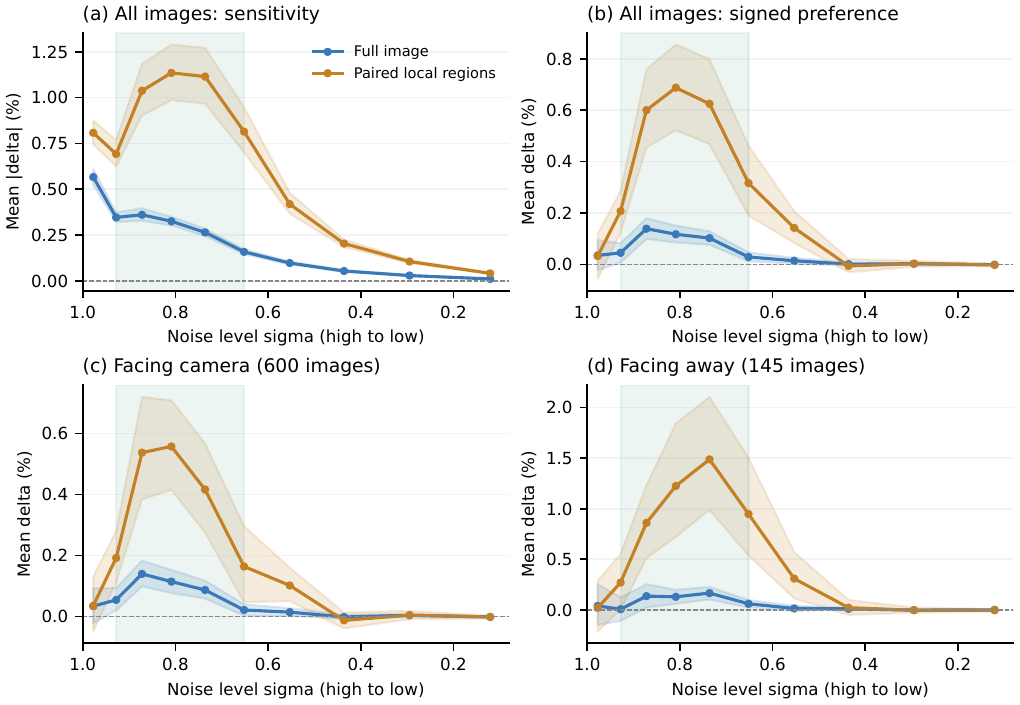}
\caption{\textbf{Complete denoising probe curves for SFT.} Full-image and paired-local sensitivity and signed preference across noise levels, including separate front- and rear-facing signed curves. Shading indicates 95\% image-bootstrap confidence intervals; the green band highlights the high-noise window used for contrastive training.}
\label{fig:supp_probe_full}
\end{figure*}

\noindent\textbf{SFT results.}
The complete curves in \cref{fig:supp_probe_full} show that directional changes produce a weak response in full-image denoising loss, while the response becomes more pronounced in the paired local regions. Both sensitivity and preference for the correct caption concentrate in the high-noise window and diminish toward lower noise levels. Separate front- and rear-facing curves further characterize this behavior across subject orientations. These observations motivate our contrastive objective, which explicitly strengthens directional discrimination in local regions during the high-noise stage.

%% file: sections/D_implementation.tex
\section{Method and Implementation Details}
\label{sec:supp_experiment_details}

\subsection{Negative Captions and Regions}
We construct two types of negative captions by swapping directional terms within either the intrinsic or camera frame, keeping the remaining content and subject orientation unchanged. For anatomical intrinsic pairs, the loss region is the union of the mentioned body part and its symmetric counterpart; for oriented-object intrinsic pairs, it is the union of the anchor and target boxes. Camera-frame pairs use the full image. Each positive/negative pair shares the image, timestep, and Gaussian noise, with contrastive timestep indices sampled uniformly from $[150,550]$.

\subsection{Optimization and Sequential Backpropagation}
\label{sec:supp_gradient}
Let $a=\mathcal L_M(x_t,c^+)$ and $b=\mathcal L_M(x_t,c^-)$ denote the region-masked denoising errors for the positive and negative captions. The normalized gap and soft-hinge loss are
\begin{equation}
\begin{aligned}
\Delta &= \frac{b-a}{\operatorname{sg}[a]},\\
\mathcal L_{\mathrm{margin}}
&=\tau\log\!\left(1+\exp\!\left(\frac{m-\Delta}{\tau}\right)\right),
\end{aligned}
\label{eq:supp_margin}
\end{equation}
where $\operatorname{sg}[\cdot]$ denotes stop-gradient. The training objective is
\begin{equation}
\mathcal L_{\mathrm{total}}=\mathcal L_{\mathrm{SFT}}
+\lambda\!\sum_{k\in\{\mathrm{intr},\mathrm{cam}\}}\!
\mathcal L_{\mathrm{margin},k},
\end{equation}
with $m=\tau=0.01$ and $\lambda=0.1$. The SFT examples and the two types of contrastive pairs are sampled independently.

To reduce computation-graph memory, we use sequential backpropagation with
\begin{equation}
\begin{aligned}
w &= \frac{\lambda\,\operatorname{sigmoid}((m-\Delta)/\tau)}
{\operatorname{sg}[a]},\\
\nabla_\theta(\lambda\mathcal L_{\mathrm{margin}})
&=w\nabla_\theta a-w\nabla_\theta b.
\end{aligned}
\label{eq:supp_gradient}
\end{equation}
We first evaluate $a$ with gradients and $b$ without gradients, detach $w$, and backpropagate $wa$. We then recompute $b$ with gradients and backpropagate $-wb$, retaining one computation graph at a time. Parameters are updated after all gradients have been accumulated.

\subsection{Training Settings}
\begin{table}[!t]
\centering\footnotesize
\caption{\textbf{Training configuration.} The DiT is fully fine-tuned; the pretrained text encoder and VAE are frozen.}
\label{tab:supp_hparams}
\setlength{\tabcolsep}{3pt}
\begin{tabular}{@{}lp{.49\linewidth}@{}}
\toprule Setting & Value \\
\midrule Optimizer & AdamW \\
Learning rate / weight decay & $10^{-5}$ / $10^{-2}$ \\
Gradient clipping & Global norm 1.0 \\
Global SFT batch size & 32 \\
Maximum image pixels & $1{,}048{,}576$ \\
Training precision & bfloat16 model computation \\
Distributed training & 32 GPUs; FSDP2/HSDP \\
SFT initialization & Qwen-Image-2512 base \\
SFT duration & One epoch, 6,646 steps \\
Contrastive duration & 4,000 additional steps \\
Margin $m$ / temperature $\tau$ & 0.01 / 0.01 \\
Contrastive weight $\lambda$ & 0.1 for each frame term \\
Contrastive time indices & Uniform in $[150,550]$ \\
\bottomrule
\end{tabular}
\end{table}

We initialize from the SFT endpoint and continue for 4,000 steps using the settings in \cref{tab:supp_hparams}. Controlled ablations share our SFT initialization and 4,000-step budget.

%% file: sections/E_external.tex
\section{External Benchmark Results}
\label{sec:supp_external_categories}

\begin{table*}[!tb]
\centering
\begin{minipage}{0.8\textwidth}
\centering
\caption{\textbf{FoR-T2I accuracy by task level and reference frame.}
Avg. is the macro average over L1--L3. All scores are percentages ($\uparrow$); best and second-best values are \textbf{bold} and \underline{underlined}.}
\label{tab:supp_fort2i}
\footnotesize
\setlength{\tabcolsep}{0pt}
\renewcommand{\arraystretch}{1.10}
\begin{tabular}{@{}p{\dimexpr\linewidth-288pt\relax}@{\hspace{12pt}}c@{\hspace{4pt}}c@{\hspace{12pt}}c@{\hspace{4pt}}c@{\hspace{12pt}}c@{\hspace{4pt}}c@{\hspace{12pt}}c@{\hspace{4pt}}c@{}}
\toprule
\multirow{2}{*}[-2.6pt]{\textbf{Model}} & \multicolumn{2}{c}{\textbf{Avg.}} & \multicolumn{2}{c}{\textbf{L1}} & \multicolumn{2}{c}{\textbf{L2}} & \multicolumn{2}{c}{\textbf{L3}} \\
\cmidrule(lr){2-3}\cmidrule(lr){4-5}\cmidrule(lr){6-7}\cmidrule(l){8-9}
 & \makebox[28pt][c]{Cam} & \makebox[28pt][c]{FoR} & \makebox[28pt][c]{Cam} & \makebox[28pt][c]{FoR} & \makebox[28pt][c]{Cam} & \makebox[28pt][c]{FoR} & \makebox[28pt][c]{Cam} & \makebox[28pt][c]{FoR} \\
\midrule
\multicolumn{9}{@{}l@{}}{\rlap{\colorbox{black!5}{\makebox[\dimexpr\linewidth-2\fboxsep\relax][l]{\textit{Open-source models}}}}} \\
SD3.5 Medium & \makebox[28pt][c]{3.7} & \makebox[28pt][c]{2.5} & \makebox[28pt][c]{8.4} & \makebox[28pt][c]{6.0} & \makebox[28pt][c]{2.4} & \makebox[28pt][c]{1.3} & \makebox[28pt][c]{0.4} & \makebox[28pt][c]{0.2} \\
Show-o & \makebox[28pt][c]{5.4} & \makebox[28pt][c]{4.5} & \makebox[28pt][c]{12.2} & \makebox[28pt][c]{9.7} & \makebox[28pt][c]{3.0} & \makebox[28pt][c]{3.2} & \makebox[28pt][c]{0.9} & \makebox[28pt][c]{0.6} \\
BAGEL-7B-MoT & \makebox[28pt][c]{6.1} & \makebox[28pt][c]{4.8} & \makebox[28pt][c]{11.8} & \makebox[28pt][c]{8.4} & \makebox[28pt][c]{5.8} & \makebox[28pt][c]{4.7} & \makebox[28pt][c]{0.6} & \makebox[28pt][c]{1.3} \\
OmniGen2 & \makebox[28pt][c]{8.2} & \makebox[28pt][c]{5.2} & \makebox[28pt][c]{14.6} & \makebox[28pt][c]{9.2} & \makebox[28pt][c]{8.6} & \makebox[28pt][c]{5.6} & \makebox[28pt][c]{1.5} & \makebox[28pt][c]{0.9} \\
FLUX.1-dev & \makebox[28pt][c]{6.9} & \makebox[28pt][c]{5.4} & \makebox[28pt][c]{15.2} & \makebox[28pt][c]{11.4} & \makebox[28pt][c]{4.7} & \makebox[28pt][c]{3.9} & \makebox[28pt][c]{0.9} & \makebox[28pt][c]{1.1} \\
Janus-Pro-7B & \makebox[28pt][c]{7.1} & \makebox[28pt][c]{5.5} & \makebox[28pt][c]{14.2} & \makebox[28pt][c]{11.4} & \makebox[28pt][c]{6.4} & \makebox[28pt][c]{4.3} & \makebox[28pt][c]{0.9} & \makebox[28pt][c]{0.9} \\
Infinity & \makebox[28pt][c]{9.6} & \makebox[28pt][c]{7.8} & \makebox[28pt][c]{19.3} & \makebox[28pt][c]{15.0} & \makebox[28pt][c]{7.9} & \makebox[28pt][c]{7.7} & \makebox[28pt][c]{1.7} & \makebox[28pt][c]{0.6} \\
UniPic v2 & \makebox[28pt][c]{10.8} & \makebox[28pt][c]{7.8} & \makebox[28pt][c]{19.1} & \makebox[28pt][c]{14.8} & \makebox[28pt][c]{10.9} & \makebox[28pt][c]{7.5} & \makebox[28pt][c]{2.4} & \makebox[28pt][c]{1.1} \\
ERNIE-Image & \makebox[28pt][c]{17.5} & \makebox[28pt][c]{9.0} & \makebox[28pt][c]{33.7} & \makebox[28pt][c]{15.9} & \makebox[28pt][c]{13.1} & \makebox[28pt][c]{9.6} & \makebox[28pt][c]{5.8} & \makebox[28pt][c]{1.5} \\
Qwen-Image & \makebox[28pt][c]{17.4} & \makebox[28pt][c]{9.3} & \makebox[28pt][c]{31.5} & \makebox[28pt][c]{17.6} & \makebox[28pt][c]{15.8} & \makebox[28pt][c]{9.6} & \makebox[28pt][c]{4.9} & \makebox[28pt][c]{0.6} \\
Z-Image Turbo & \makebox[28pt][c]{26.1} & \makebox[28pt][c]{13.1} & \makebox[28pt][c]{38.6} & \makebox[28pt][c]{21.2} & \makebox[28pt][c]{31.6} & \makebox[28pt][c]{15.5} & \makebox[28pt][c]{8.0} & \makebox[28pt][c]{2.4} \\
HunyuanImage 3.0 & \makebox[28pt][c]{24.7} & \makebox[28pt][c]{13.2} & \makebox[28pt][c]{39.9} & \makebox[28pt][c]{22.5} & \makebox[28pt][c]{27.0} & \makebox[28pt][c]{14.6} & \makebox[28pt][c]{7.3} & \makebox[28pt][c]{2.6} \\
\midrule
\multicolumn{9}{@{}l@{}}{\rlap{\colorbox{black!5}{\makebox[\dimexpr\linewidth-2\fboxsep\relax][l]{\textit{Qwen-Image-2512 adaptation}}}}} \\
Qwen-Image-2512 (Base) & \makebox[28pt][c]{33.08} & \makebox[28pt][c]{18.50} & \makebox[28pt][c]{45.25} & \makebox[28pt][c]{29.50} & \makebox[28pt][c]{38.75} & \makebox[28pt][c]{23.25} & \makebox[28pt][c]{\underline{15.25}} & \makebox[28pt][c]{2.75} \\
\quad + SFT & \makebox[28pt][c]{\underline{36.83}} & \makebox[28pt][c]{\underline{22.42}} & \makebox[28pt][c]{\underline{55.50}} & \makebox[28pt][c]{\underline{34.50}} & \makebox[28pt][c]{\underline{40.50}} & \makebox[28pt][c]{\underline{29.25}} & \makebox[28pt][c]{14.50} & \makebox[28pt][c]{\underline{3.50}} \\
\quad \textcolor{cvprblue}{\textbf{+ Ours}} & \makebox[28pt][c]{\textbf{48.25}} & \makebox[28pt][c]{\textbf{30.75}} & \makebox[28pt][c]{\textbf{64.50}} & \makebox[28pt][c]{\textbf{46.50}} & \makebox[28pt][c]{\textbf{56.75}} & \makebox[28pt][c]{\textbf{42.00}} & \makebox[28pt][c]{\textbf{23.50}} & \makebox[28pt][c]{\textbf{3.75}} \\
\bottomrule
\end{tabular}
\end{minipage}
\end{table*}

\begin{table*}[!t]
\centering
\caption{\textbf{GenSpace and GenEval results.}
Base is Qwen-Image-2512. GenSpace Overall uses All36. All scores are percentages ($\uparrow$); best and second-best values are \textbf{bold} and \underline{underlined}.}
\label{tab:external_categories}
\footnotesize
\setlength{\tabcolsep}{3pt}
\renewcommand{\arraystretch}{1.10}
\begin{tabular*}{\textwidth}{@{\extracolsep{\fill}}p{56pt}*{7}{c}@{\hspace{12pt}}cc@{}}
\toprule
\multirow{2}{*}[-2.6pt]{\textbf{Model}} & \multicolumn{7}{c}{\textbf{GenSpace}} & \multicolumn{2}{c}{\textbf{GenEval}} \\
\cmidrule(lr){2-8}\cmidrule(l){9-10}
 & Overall & Spatial relation & Egocentric & Allocentric & Object pose & Camera pose & Complex & Overall & Position \\
\midrule
Base & 35.7 & 34.9 & 75.3 & 12.5 & 50.1 & 55.9 & 18.0 & \textbf{73.1} & 47.5 \\
\quad + SFT & \underline{39.6} & \underline{35.0} & \underline{76.8} & \underline{14.9} & \underline{74.6} & \underline{68.6} & \underline{19.4} & 72.0 & \underline{48.8} \\
\quad \textcolor{cvprblue}{\textbf{+ Ours}} & \textbf{43.4} & \textbf{38.2} & \textbf{79.4} & \textbf{23.6} & \textbf{77.6} & \textbf{73.0} & \textbf{25.0} & \underline{72.1} & \textbf{57.3} \\
\bottomrule
\end{tabular*}
\end{table*}

\Cref{tab:supp_fort2i} reports FoR-T2I results by reference frame and task level. \Cref{tab:external_categories} compares Base, SFT, and Ours on GenSpace and GenEval.

\paragraph{FoR-T2I.}
Ours achieves 48.25\% on camera-frame prompts and 30.75\% on intrinsic-frame prompts, improving over Base by 15.17 and 12.25 percentage points, respectively. It outperforms both Base and SFT at all three levels in both frames. The largest gains over Base are 19.25 points at Cam L1 and 18.75 points at FoR L2.

\paragraph{GenSpace.}
Ours raises the All36 score from 35.68\% to 43.44\%. Allocentric accuracy increases from 12.47\% to 23.60\%, and complex-scene accuracy from 17.96\% to 25.02\%. Object-pose and camera-pose scores reach 77.60\% and 72.97\%, respectively, showing improvements in both relative placement and orientation control.

\paragraph{GenEval.}
Ours achieves 57.25\% on Position, compared with 47.50\% for Base and 48.75\% for SFT. The Overall scores are 73.05\%, 71.96\%, and 72.09\% for Base, SFT, and Ours, respectively.

%% file: sections/F_qualitative.tex
\section{Qualitative Results and Failure Cases}
\label{sec:supp_qualitative}

\newcounter{suppQualFigure}
\setcounter{suppQualFigure}{\value{figure}}
\stepcounter{figure}

\Cref{fig:supp_qual_combined} extends the qualitative comparison in the main paper to six cases, using the same seven-model layout. We compare four open-source baselines (FLUX.2-klein-9B, FLUX.3-klein-Base, ERNIE-Image, and Qwen-Image-2512), two closed-source models (GPT-Image-2 low and Qwen-Image-2.0), and Ours. Each row uses the same full prompt across models; the displayed text summarizes its spatial constraints. 

\noindent\textbf{Anatomical binding and multiple subjects.}
Rows (a,b) place an attribute on the subject's right arm under opposite viewing directions. Ours places the vine at image-left for the front-facing lawyer and the towel at image-right for the back-facing man. Row (c) combines image-level person placement with anatomical binding: the fisherman at image-left wears the glove on his own left wrist, while the soldier at image-right carries the parrot on his own right arm. Ours satisfies both bindings in this example.

\noindent\textbf{Spatial relations and a residual failure.}
Rows (d,e) show a pumpkin on the intrinsic left of a front-facing bear or robot, which projects to image-right. Row (f) exposes the opposite behavior: the tire should appear at image-left to satisfy the front-facing pig's own right, but Ours places it at image-right. GPT-Image-2 places the tire on the requested side in this case. Correct anchor orientation therefore does not guarantee correct intrinsic placement.

%% file: sections/G_figures.tex
\clearpage

\newcounter{suppLastFigure}

\setcounter{suppLastFigure}{\value{figure}}

\setcounter{figure}{\value{suppBenchmarkFigure}}

\begin{figure*}[p]
\centering
\input{figures/benchmark_cases}
\caption{\textbf{Three reference-frame cases and their archived decisions.} Rows show (a) anatomical binding, (b) mixed-frame constraints, and (c) intrinsic placement. Base and SFT fail the arm binding in (a,b) and the placement in (c); Ours passes all three shown cases. The foot constraint in (b) passes for every model. Blue regions/lines and orange boxes visualize saved keypoints and detection geometry. PASS/FAIL denotes Strict.}
\label{fig:supp_benchmark_cases}
\end{figure*}
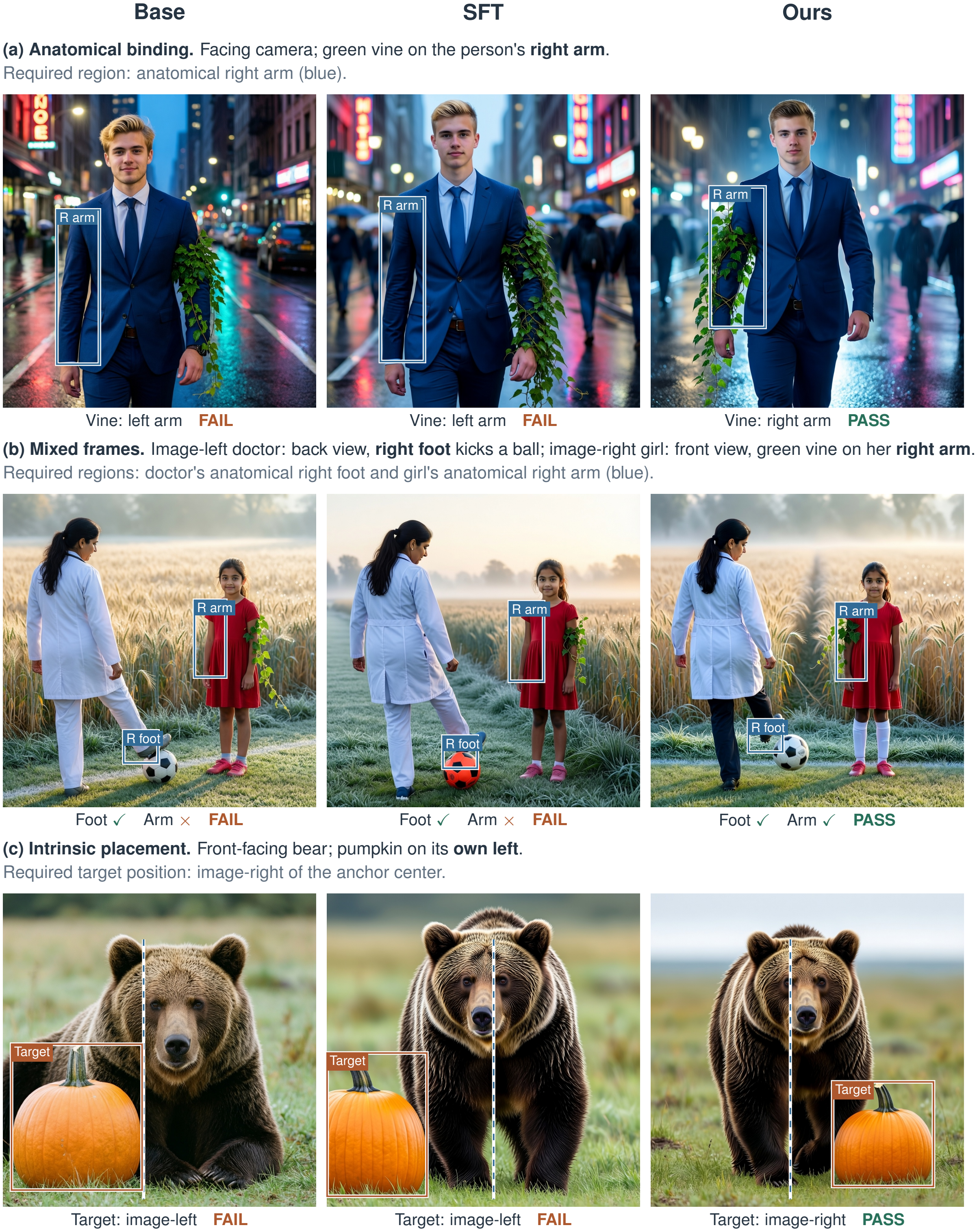

\clearpage

\setcounter{figure}{\value{suppQualFigure}}

\begin{figure*}[p]
\centering
\input{figures/additional_comparisons}
\caption{\textbf{Additional qualitative comparisons and a residual failure.} Rows (a--c) show anatomical binding across viewing directions and multiple subjects; (d,e) show intrinsic placement around non-human anchors. In (f), Ours places the tire on the pig's left instead of its requested right, while GPT-Image-2 places it correctly. Gray text denotes orientation; orange text denotes spatial constraints. Model names apply to all six rows.}
\label{fig:supp_qual_combined}
\end{figure*}

\clearpage

\setcounter{figure}{\value{suppLastFigure}}

%% file: figures/benchmark_cases.tex
\begingroup
\definecolor{qBlue}{HTML}{326B96}
\definecolor{qOrange}{HTML}{AD582E}
\definecolor{qGood}{HTML}{28705A}
\definecolor{qInk}{HTML}{263442}
\definecolor{qGray}{HTML}{617080}
\begin{tikzpicture}[x=1pt,y=1pt,every node/.style={anchor=north west,inner sep=0pt,outer sep=0pt,align=left,text=qInk,font=\sffamily\fontsize{8}{10}\selectfont}]
\path[use as bounding box] (0,0) rectangle (445,-570);
\node[anchor=north,font=\sffamily\bfseries\fontsize{10}{11}\selectfont] at (72.50,0.00) {Base};
\node[anchor=north,font=\sffamily\bfseries\fontsize{10}{11}\selectfont] at (222.50,0.00) {SFT};
\node[anchor=north,font=\sffamily\bfseries\fontsize{10}{11}\selectfont] at (372.50,0.00) {Ours};
\node[] at (0.00,-18.00) {\textbf{(a) Anatomical binding.} Facing camera; green vine on the person\textquotesingle s \textbf{right arm}.};
\node[text=qGray] at (0.00,-29.00) {Required region: anatomical right arm (blue).};
\node[] at (0.00,-42.00) {\includegraphics[width=145pt]{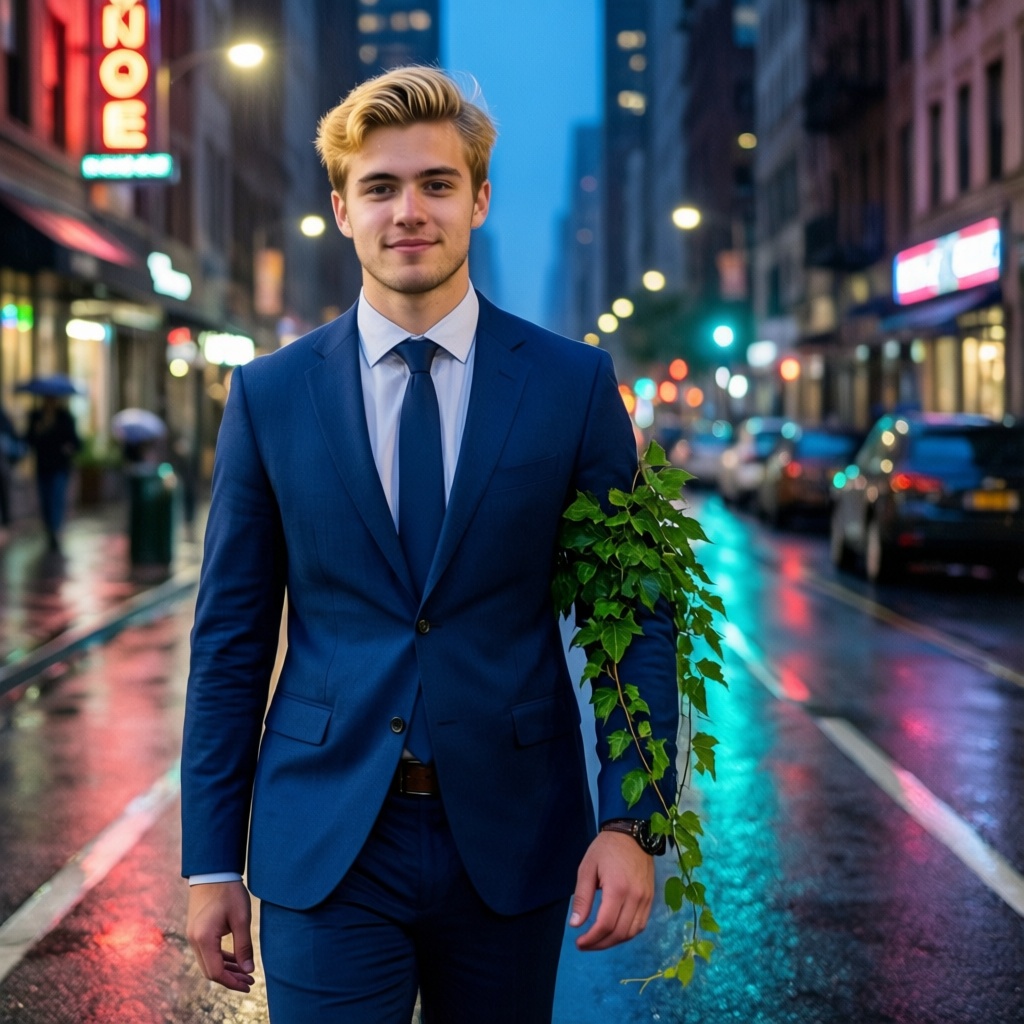}};
\draw[draw=white,line width=1.65pt] (24.964,-95.497) rectangle (44.689,-166.921);
\draw[draw=qBlue,line width=.7pt] (24.964,-95.497) rectangle (44.689,-166.921);
\node[fill=qBlue,text=white,inner sep=1.2pt,font=\sffamily\fontsize{6}{7}\selectfont] at (24.96,-95.50) {R arm};
\node[anchor=north,font=\sffamily\fontsize{7.5}{9}\selectfont] at (72.50,-190.00) {Vine: left arm\quad\textcolor{qOrange}{\textbf{FAIL}}};
\node[] at (150.00,-42.00) {\includegraphics[width=145pt]{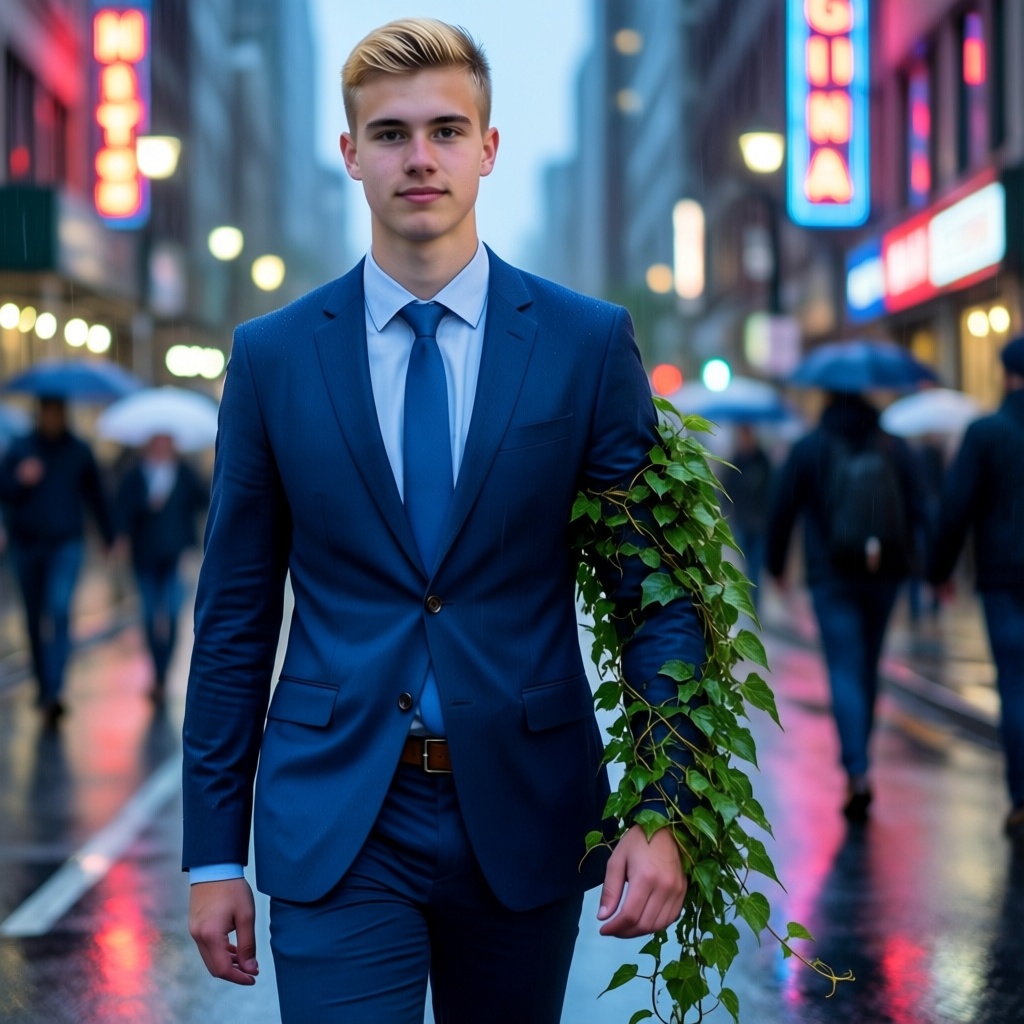}};
\draw[draw=white,line width=1.65pt] (174.809,-89.918) rectangle (195.213,-165.689);
\draw[draw=qBlue,line width=.7pt] (174.809,-89.918) rectangle (195.213,-165.689);
\node[fill=qBlue,text=white,inner sep=1.2pt,font=\sffamily\fontsize{6}{7}\selectfont] at (174.81,-89.92) {R arm};
\node[anchor=north,font=\sffamily\fontsize{7.5}{9}\selectfont] at (222.50,-190.00) {Vine: left arm\quad\textcolor{qOrange}{\textbf{FAIL}}};
\node[] at (300.00,-42.00) {\includegraphics[width=145pt]{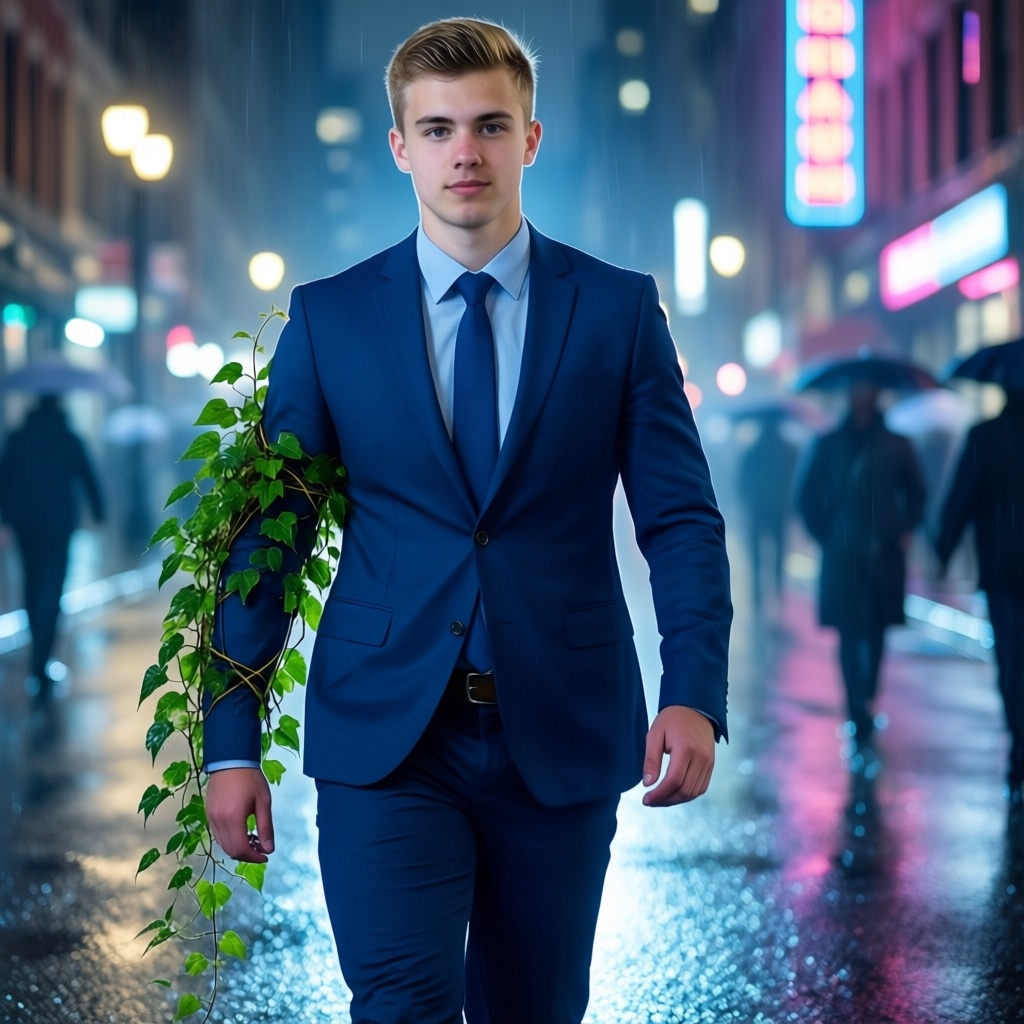}};
\draw[draw=white,line width=1.65pt] (327.513,-84.863) rectangle (352.931,-149.886);
\draw[draw=qBlue,line width=.7pt] (327.513,-84.863) rectangle (352.931,-149.886);
\node[fill=qBlue,text=white,inner sep=1.2pt,font=\sffamily\fontsize{6}{7}\selectfont] at (327.51,-84.86) {R arm};
\node[anchor=north,font=\sffamily\fontsize{7.5}{9}\selectfont] at (372.50,-190.00) {Vine: right arm\quad\textcolor{qGood}{\textbf{PASS}}};
\node[] at (0.00,-203.00) {\textbf{(b) Mixed frames.} Image-left doctor: back view, \textbf{right foot} kicks a ball; image-right girl: front view, green vine on her \textbf{right arm}.};
\node[text=qGray] at (0.00,-214.00) {Required regions: doctor\textquotesingle s anatomical right foot and girl\textquotesingle s anatomical right arm (blue).};
\node[] at (0.00,-227.00) {\includegraphics[width=145pt]{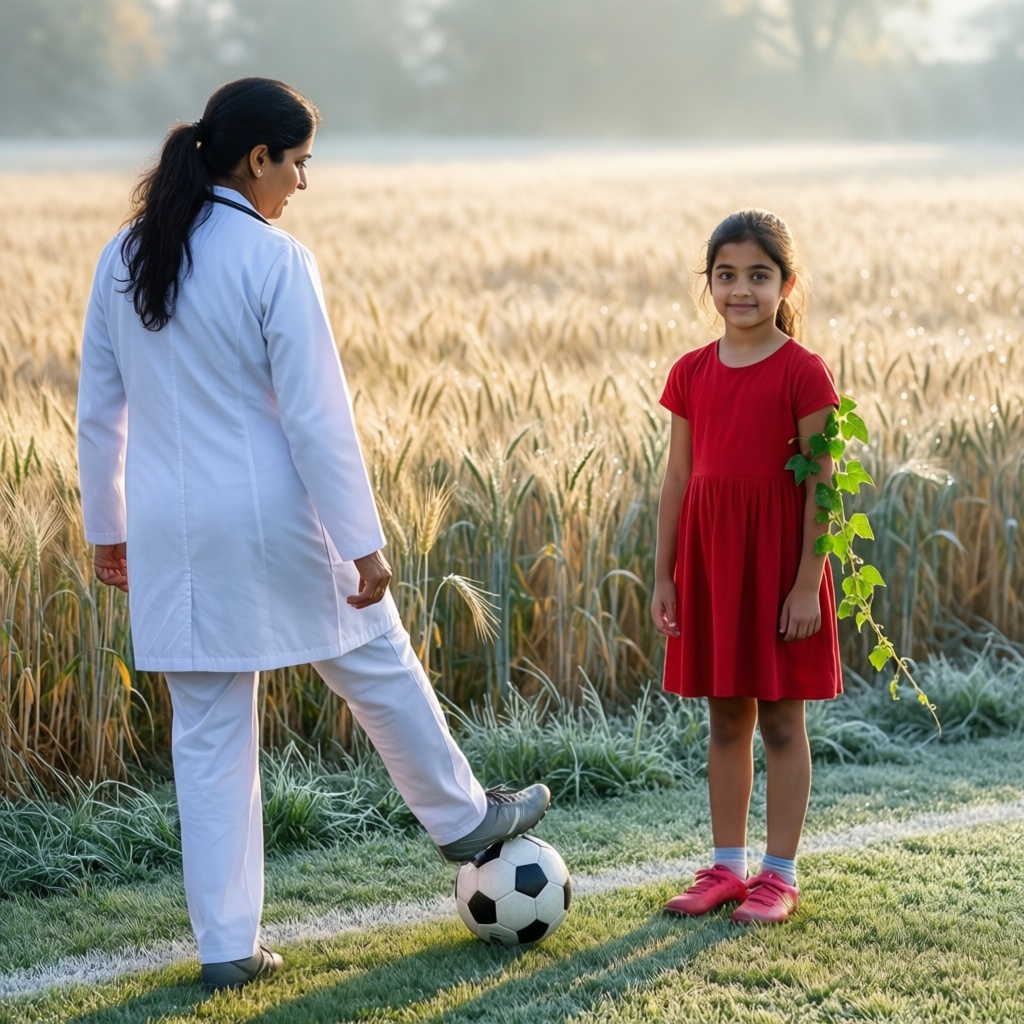}};
\draw[draw=white,line width=1.65pt] (88.713,-276.263) rectangle (103.228,-311.791);
\draw[draw=qBlue,line width=.7pt] (88.713,-276.263) rectangle (103.228,-311.791);
\node[fill=qBlue,text=white,inner sep=1.2pt,font=\sffamily\fontsize{6}{7}\selectfont] at (88.71,-276.26) {R arm};
\draw[draw=white,line width=1.65pt] (55.947,-336.699) rectangle (71.806,-351.567);
\draw[draw=qBlue,line width=.7pt] (55.947,-336.699) rectangle (71.806,-351.567);
\node[fill=qBlue,text=white,inner sep=1.2pt,font=\sffamily\fontsize{6}{7}\selectfont] at (55.95,-336.70) {R foot};
\node[anchor=north,font=\sffamily\fontsize{7.5}{9}\selectfont] at (72.50,-375.00) {Foot \textcolor{qGood}{\(\checkmark\)}\quad Arm \textcolor{qOrange}{\(\times\)}\quad\textcolor{qOrange}{\textbf{FAIL}}};
\node[] at (150.00,-227.00) {\includegraphics[width=145pt]{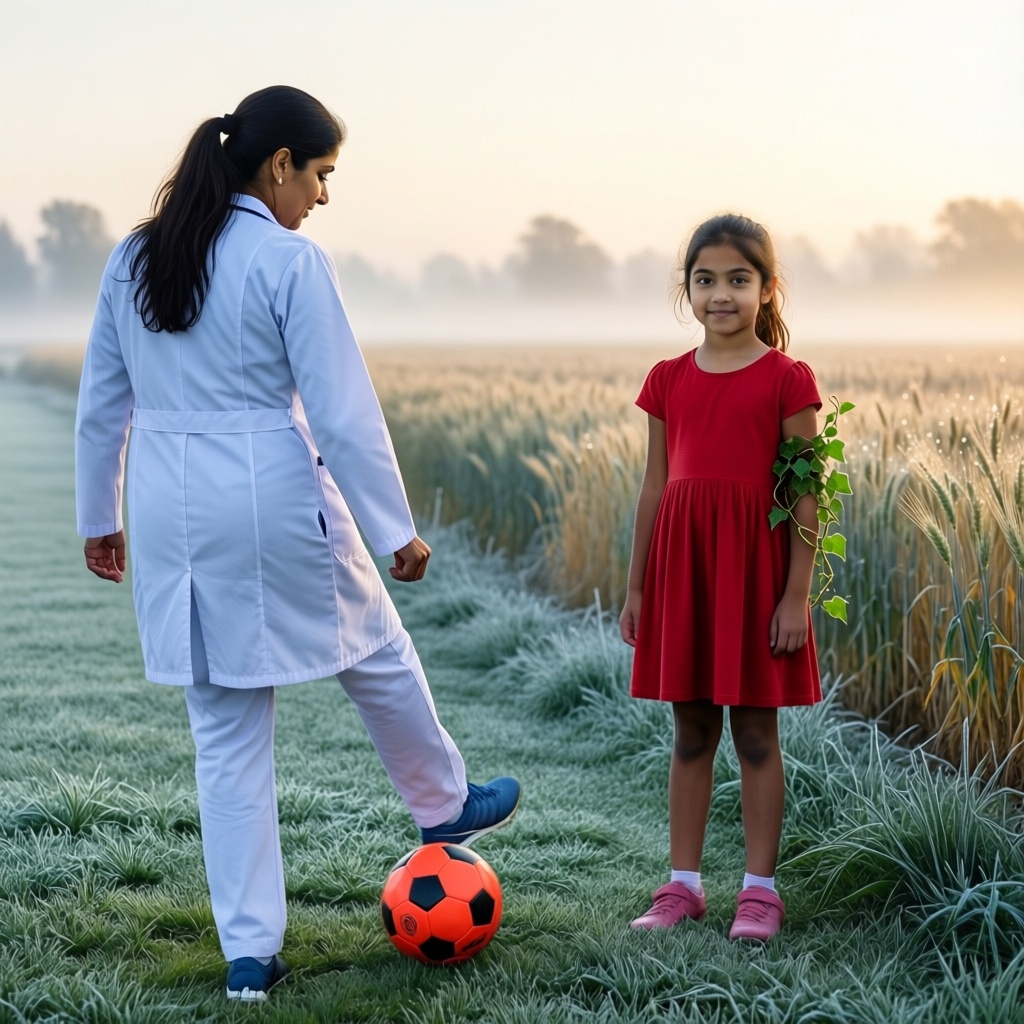}};
\draw[draw=white,line width=1.65pt] (234.522,-276.929) rectangle (250.410,-313.731);
\draw[draw=qBlue,line width=.7pt] (234.522,-276.929) rectangle (250.410,-313.731);
\node[fill=qBlue,text=white,inner sep=1.2pt,font=\sffamily\fontsize{6}{7}\selectfont] at (234.52,-276.93) {R arm};
\draw[draw=white,line width=1.65pt] (203.794,-339.148) rectangle (219.654,-354.017);
\draw[draw=qBlue,line width=.7pt] (203.794,-339.148) rectangle (219.654,-354.017);
\node[fill=qBlue,text=white,inner sep=1.2pt,font=\sffamily\fontsize{6}{7}\selectfont] at (203.79,-339.15) {R foot};
\node[anchor=north,font=\sffamily\fontsize{7.5}{9}\selectfont] at (222.50,-375.00) {Foot \textcolor{qGood}{\(\checkmark\)}\quad Arm \textcolor{qOrange}{\(\times\)}\quad\textcolor{qOrange}{\textbf{FAIL}}};
\node[] at (300.00,-227.00) {\includegraphics[width=145pt]{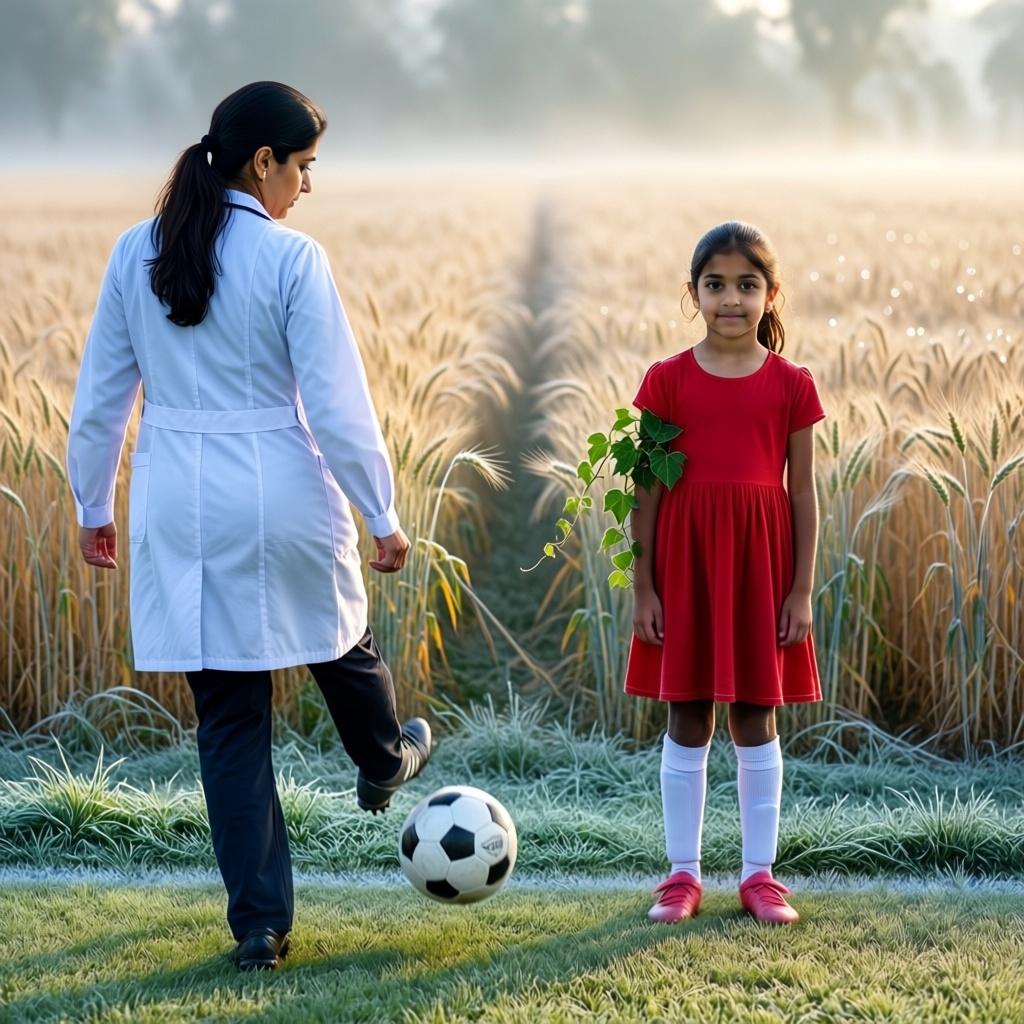}};
\draw[draw=white,line width=1.65pt] (385.952,-277.651) rectangle (399.716,-313.179);
\draw[draw=qBlue,line width=.7pt] (385.952,-277.651) rectangle (399.716,-313.179);
\node[fill=qBlue,text=white,inner sep=1.2pt,font=\sffamily\fontsize{6}{7}\selectfont] at (385.95,-277.65) {R arm};
\draw[draw=white,line width=1.65pt] (345.256,-331.601) rectangle (361.115,-346.469);
\draw[draw=qBlue,line width=.7pt] (345.256,-331.601) rectangle (361.115,-346.469);
\node[fill=qBlue,text=white,inner sep=1.2pt,font=\sffamily\fontsize{6}{7}\selectfont] at (345.26,-331.60) {R foot};
\node[anchor=north,font=\sffamily\fontsize{7.5}{9}\selectfont] at (372.50,-375.00) {Foot \textcolor{qGood}{\(\checkmark\)}\quad Arm \textcolor{qGood}{\(\checkmark\)}\quad\textcolor{qGood}{\textbf{PASS}}};
\node[] at (0.00,-388.00) {\textbf{(c) Intrinsic placement.} Front-facing bear; pumpkin on its \textbf{own left}.};
\node[text=qGray] at (0.00,-399.00) {Required target position: image-right of the anchor center.};
\node[] at (0.00,-412.00) {\includegraphics[width=145pt]{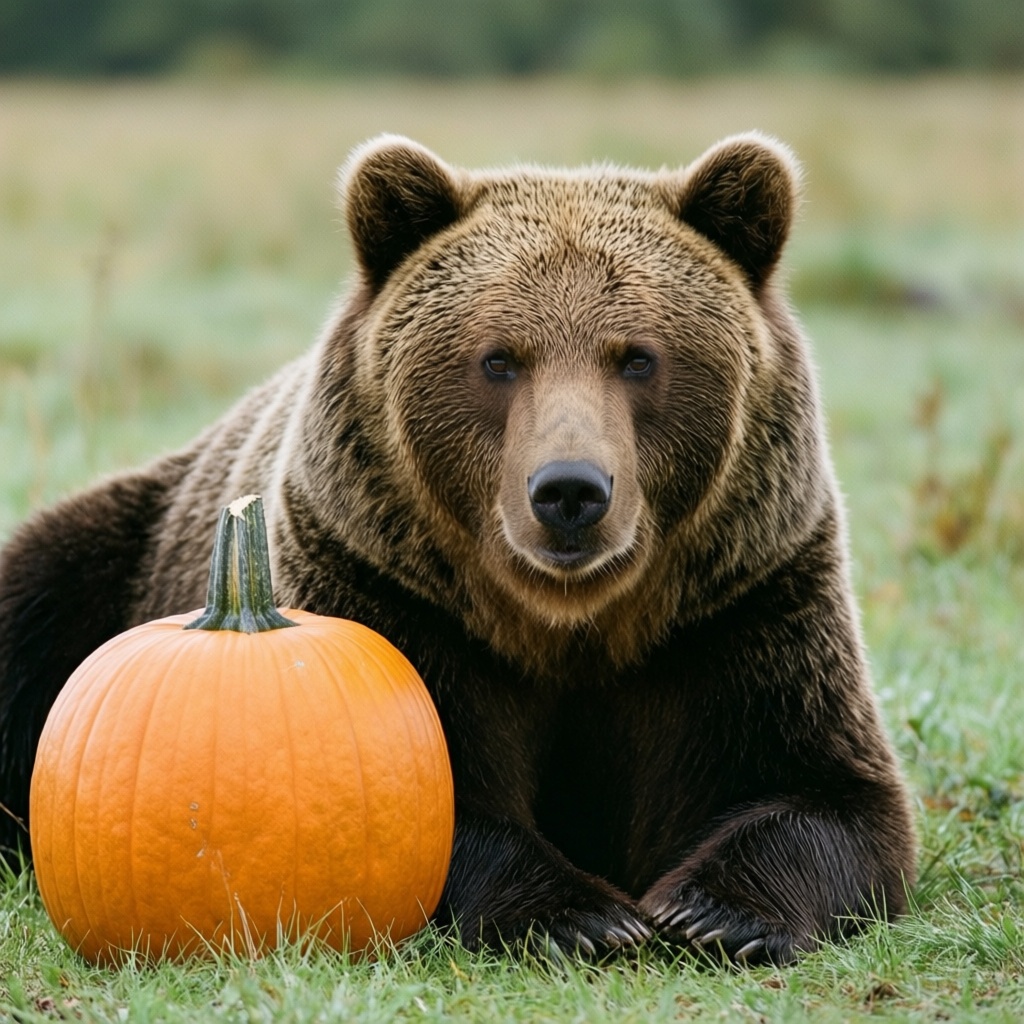}};
\draw[white,line width=1.5pt] (65.179,-433.240) -- (65.179,-553.602);
\draw[qBlue,dashed,line width=.7pt] (65.179,-433.240) -- (65.179,-553.602);
\draw[draw=white,line width=1.65pt] (4.007,-481.781) rectangle (64.457,-549.325);
\draw[draw=qOrange,line width=.7pt] (4.007,-481.781) rectangle (64.457,-549.325);
\node[fill=qOrange,text=white,inner sep=1.2pt,font=\sffamily\fontsize{6}{7}\selectfont] at (4.01,-481.78) {Target};
\node[anchor=north,font=\sffamily\fontsize{7.5}{9}\selectfont] at (72.50,-560.00) {Target: image-left\quad\textcolor{qOrange}{\textbf{FAIL}}};
\node[] at (150.00,-412.00) {\includegraphics[width=145pt]{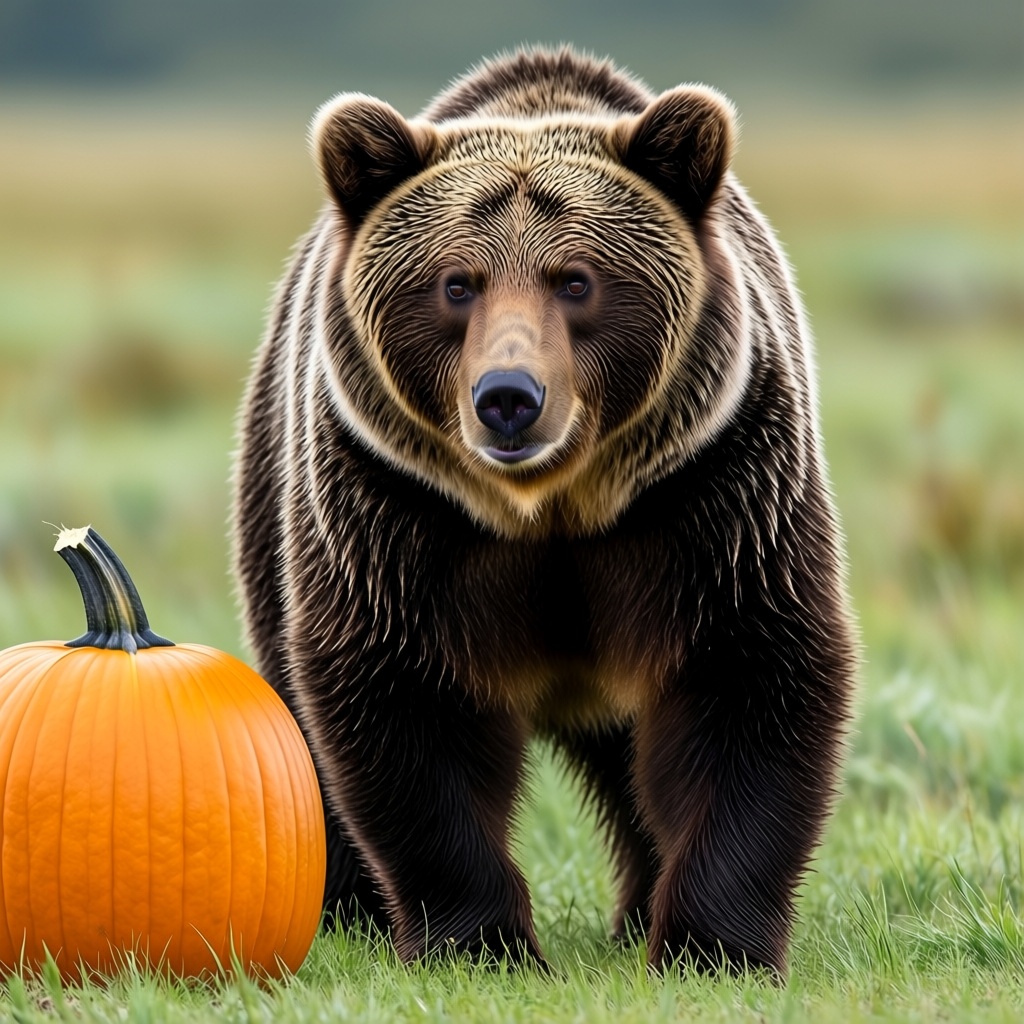}};
\draw[white,line width=1.5pt] (227.272,-433.240) -- (227.272,-553.602);
\draw[qBlue,dashed,line width=.7pt] (227.272,-433.240) -- (227.272,-553.602);
\draw[draw=white,line width=1.65pt] (150.142,-485.874) rectangle (196.346,-552.200);
\draw[draw=qOrange,line width=.7pt] (150.142,-485.874) rectangle (196.346,-552.200);
\node[fill=qOrange,text=white,inner sep=1.2pt,font=\sffamily\fontsize{6}{7}\selectfont] at (150.14,-485.87) {Target};
\node[anchor=north,font=\sffamily\fontsize{7.5}{9}\selectfont] at (222.50,-560.00) {Target: image-left\quad\textcolor{qOrange}{\textbf{FAIL}}};
\node[] at (300.00,-412.00) {\includegraphics[width=145pt]{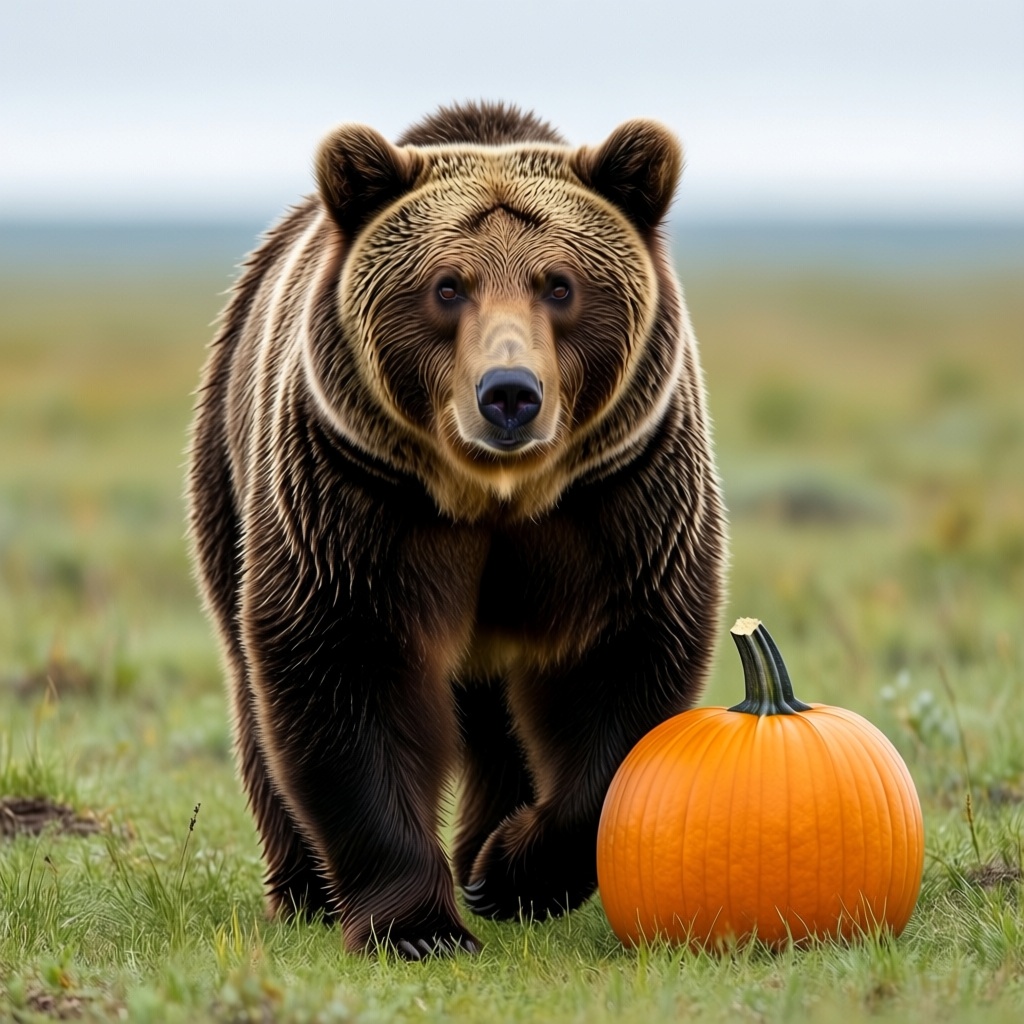}};
\draw[white,line width=1.5pt] (364.669,-433.240) -- (364.669,-553.602);
\draw[qBlue,dashed,line width=.7pt] (364.669,-433.240) -- (364.669,-553.602);
\draw[draw=white,line width=1.65pt] (384.253,-499.241) rectangle (430.939,-547.668);
\draw[draw=qOrange,line width=.7pt] (384.253,-499.241) rectangle (430.939,-547.668);
\node[fill=qOrange,text=white,inner sep=1.2pt,font=\sffamily\fontsize{6}{7}\selectfont] at (384.25,-499.24) {Target};
\node[anchor=north,font=\sffamily\fontsize{7.5}{9}\selectfont] at (372.50,-560.00) {Target: image-right\quad\textcolor{qGood}{\textbf{PASS}}};
\end{tikzpicture}
\endgroup

%% file: figures/additional_comparisons.tex
\begingroup
\definecolor{sfGray}{HTML}{666666}
\definecolor{sfOrange}{HTML}{A64B20}
\definecolor{sfBlue}{HTML}{2166AC}
\begin{tikzpicture}[x=1pt,y=1pt,every node/.style={inner sep=0pt,outer sep=0pt,anchor=north west,font=\sffamily\fontsize{7.2}{9}\selectfont}]
\path[use as bounding box] (0,0) rectangle (497,-571);
\node[text width=497pt,align=left] at (0,0) {\textbf{(a) Anatomical binding.} Street photo. A \textcolor{sfGray}{front-facing} lawyer with a green vine on his \textcolor{sfOrange}{right arm}.};
\node at (0.0,-16) {\includegraphics[width=68pt,height=68pt,keepaspectratio]{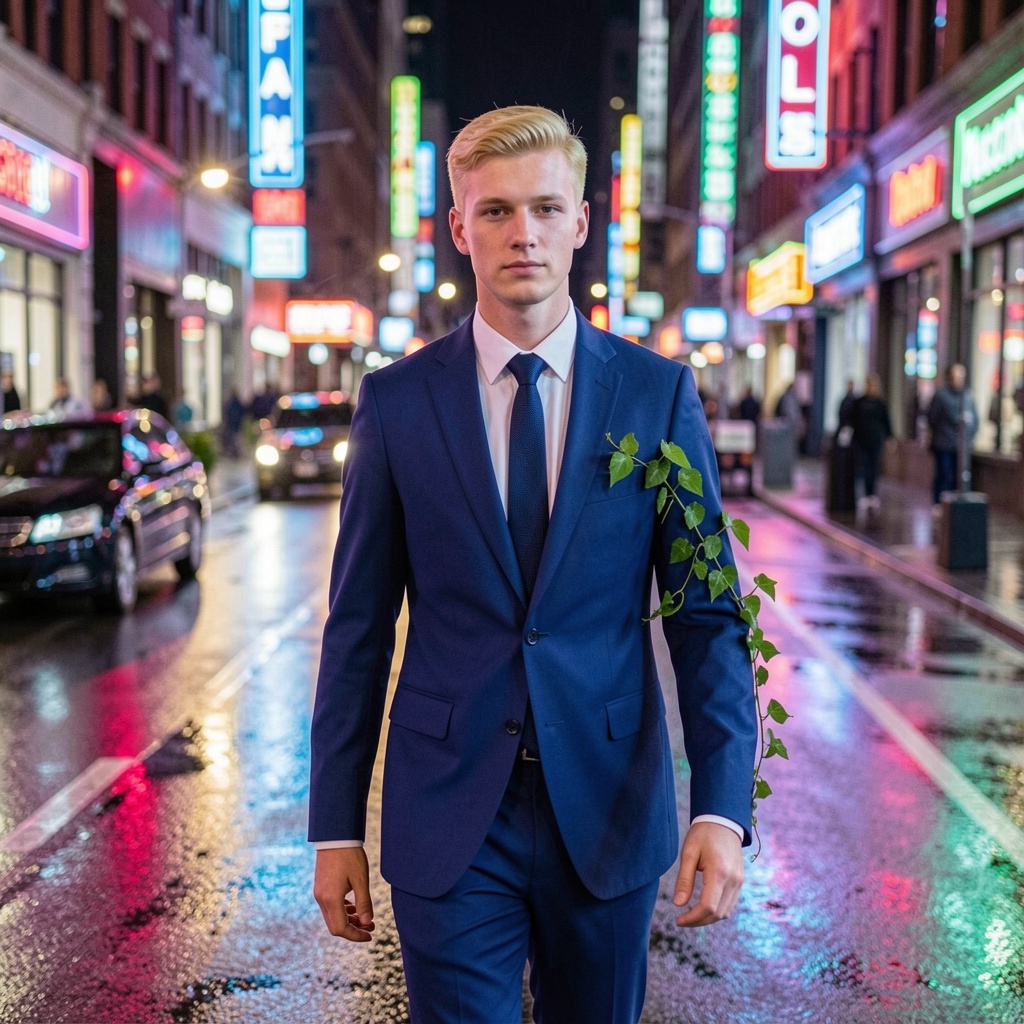}};
\node at (71.5,-16) {\includegraphics[width=68pt,height=68pt,keepaspectratio]{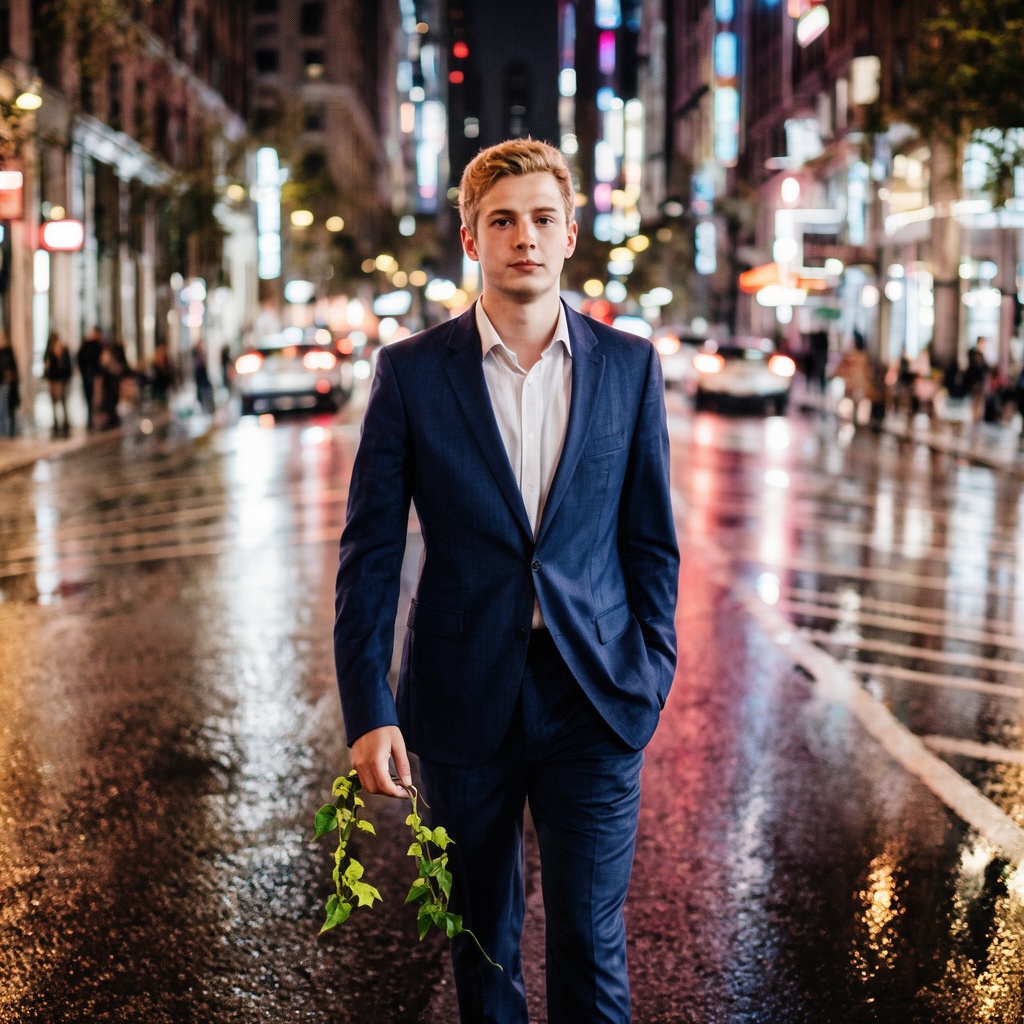}};
\node at (143.0,-16) {\includegraphics[width=68pt,height=68pt,keepaspectratio]{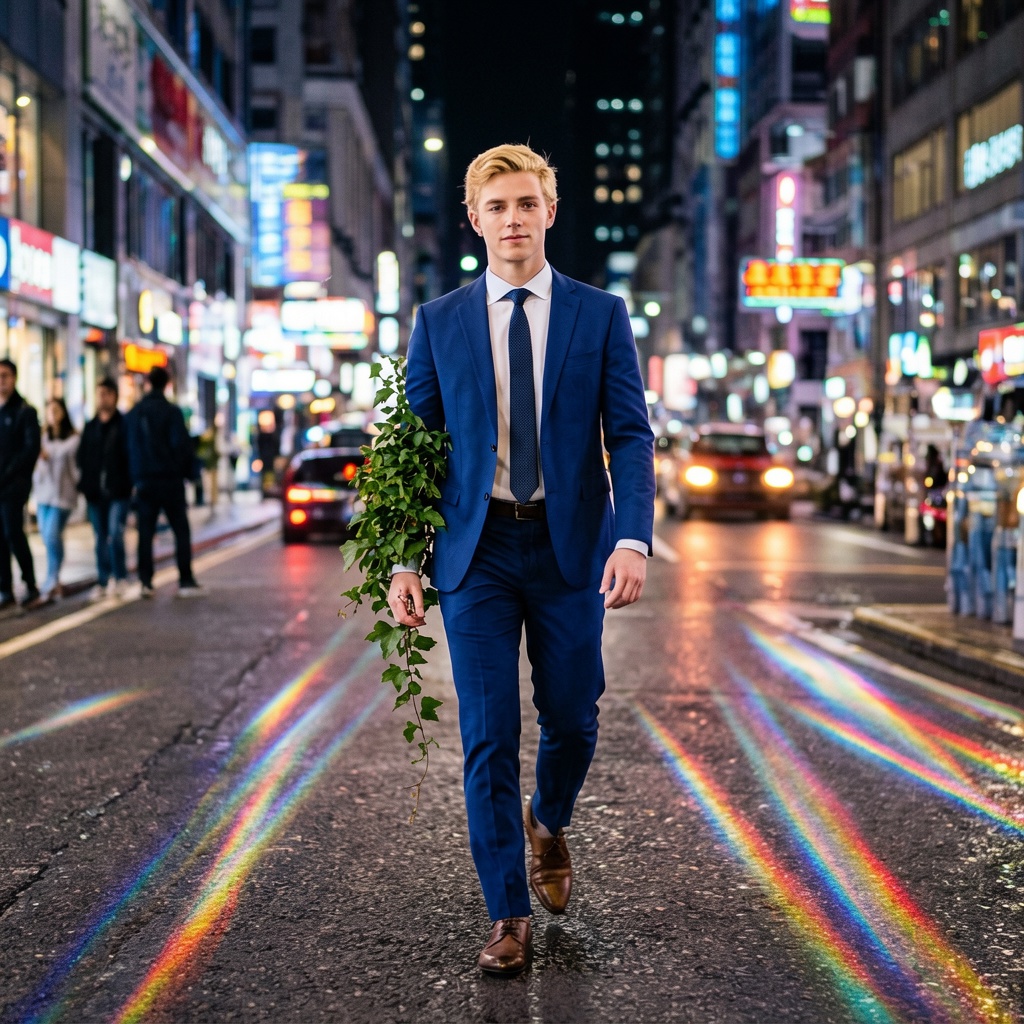}};
\node at (214.5,-16) {\includegraphics[width=68pt,height=68pt,keepaspectratio]{examples/vine_base.jpg}};
\node at (286.0,-16) {\includegraphics[width=68pt,height=68pt,keepaspectratio]{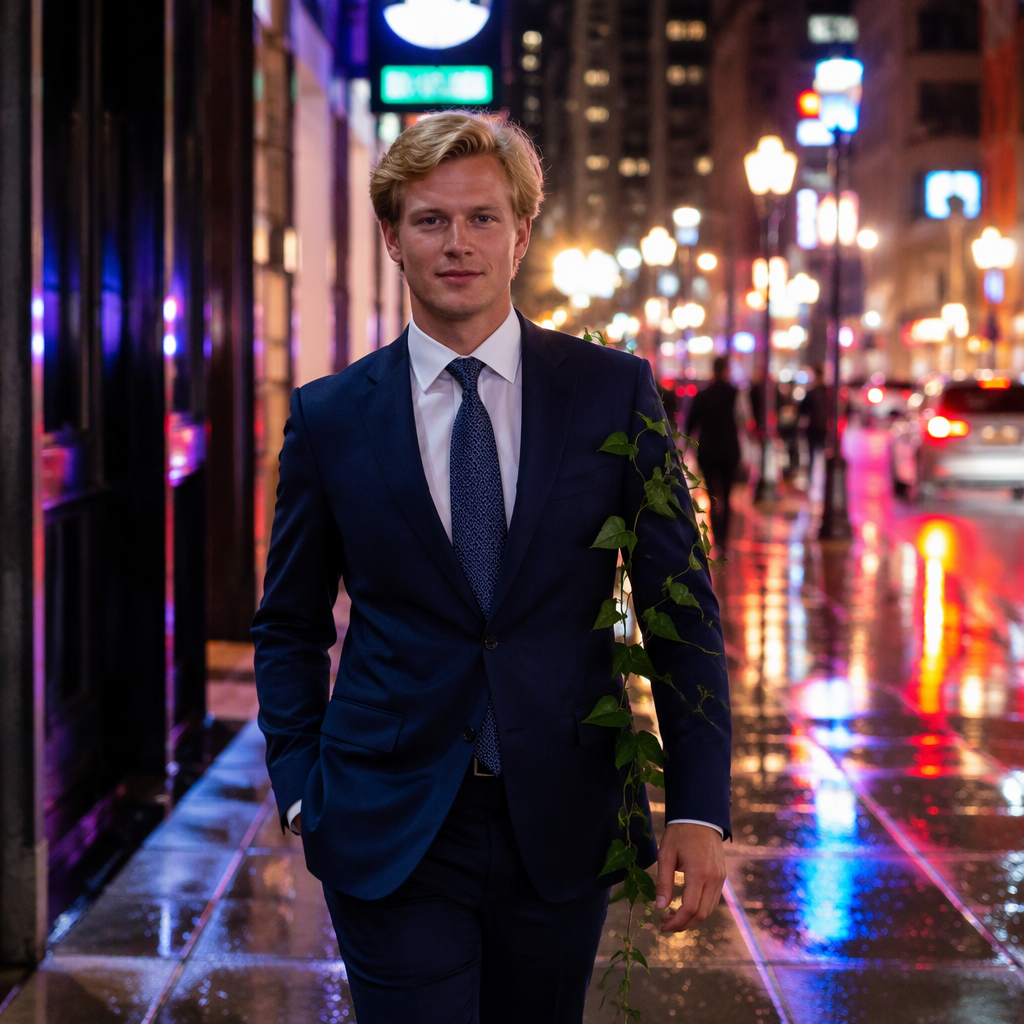}};
\node at (357.5,-16) {\includegraphics[width=68pt,height=68pt,keepaspectratio]{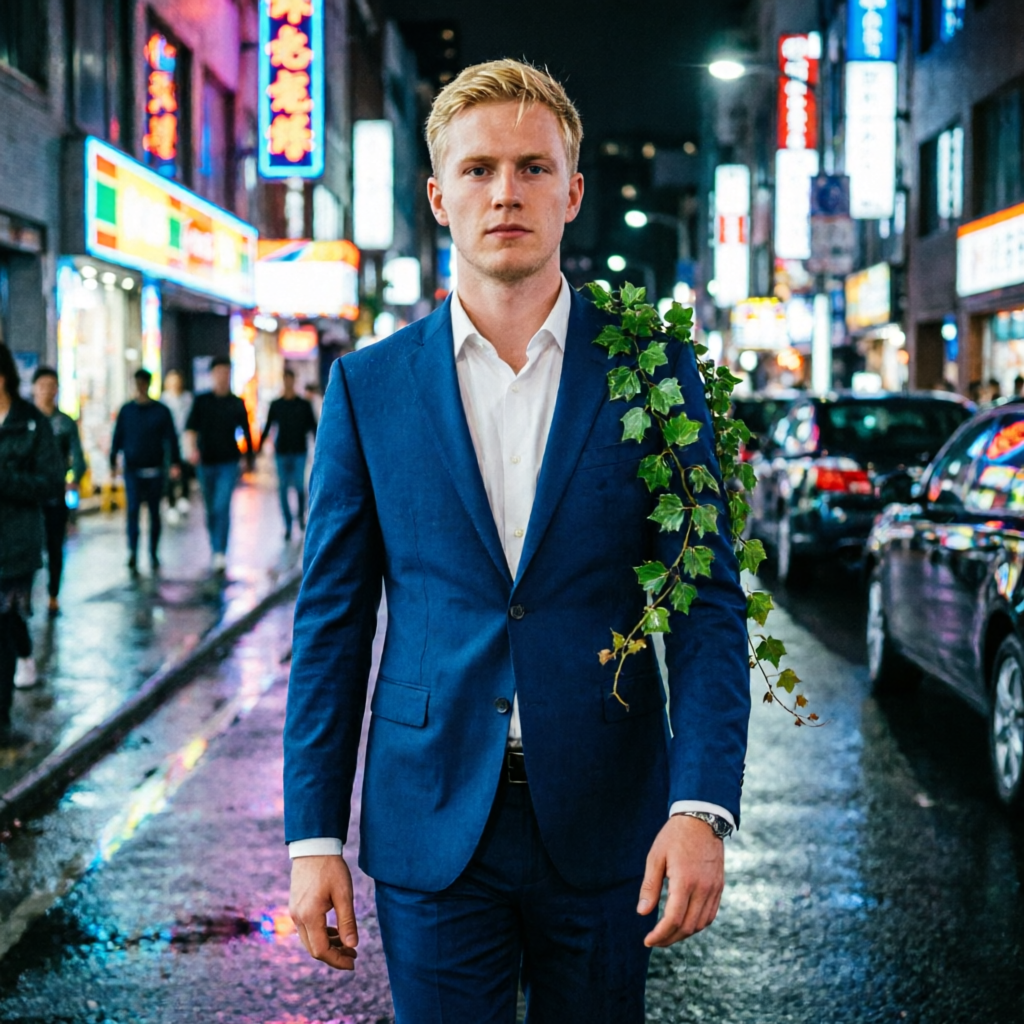}};
\node at (429.0,-16) {\includegraphics[width=68pt,height=68pt,keepaspectratio]{examples/vine_ours.jpg}};
\node[text width=497pt,align=left] at (0,-94) {\textbf{(b) Back view.} Oil painting. A kneeling man, \textcolor{sfGray}{seen from behind}, with a light blue towel on his \textcolor{sfOrange}{right arm}.};
\node at (0.0,-110) {\includegraphics[width=68pt,height=68pt,keepaspectratio]{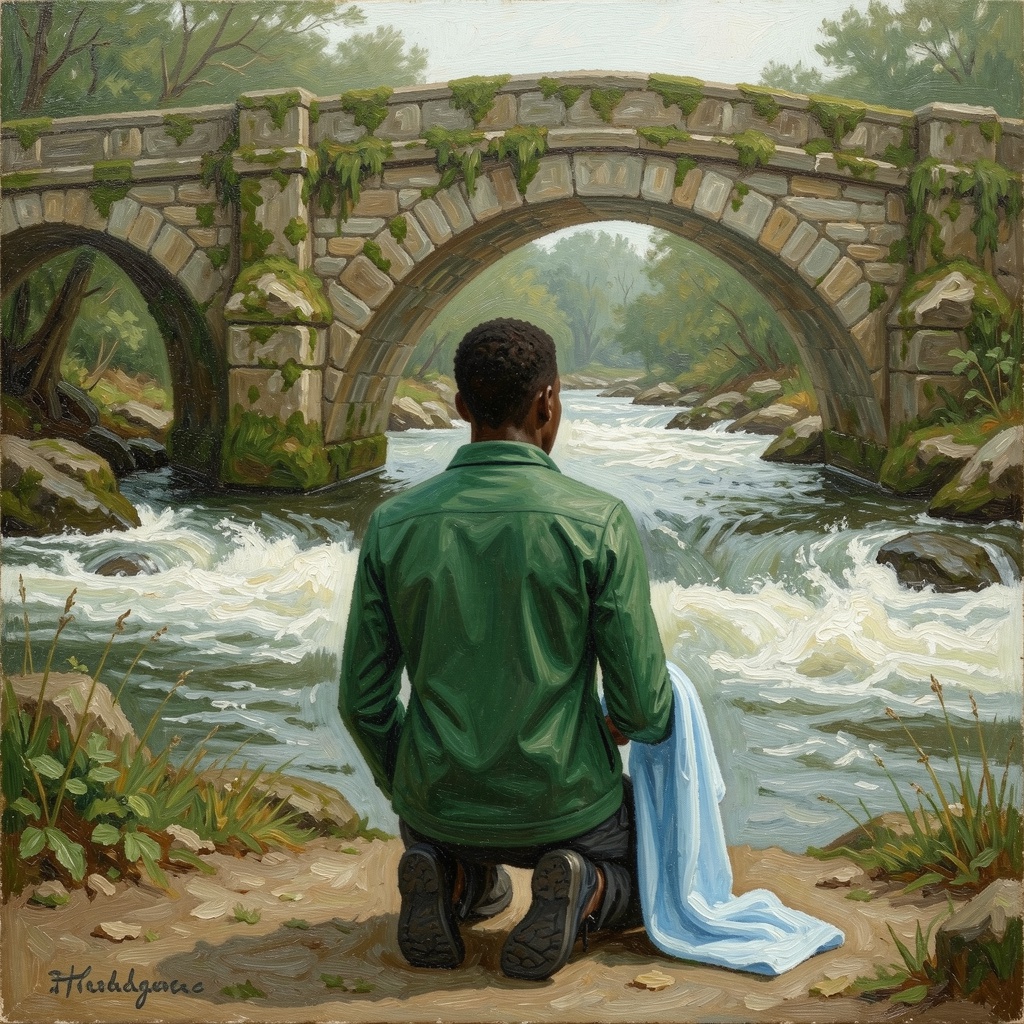}};
\node at (71.5,-110) {\includegraphics[width=68pt,height=68pt,keepaspectratio]{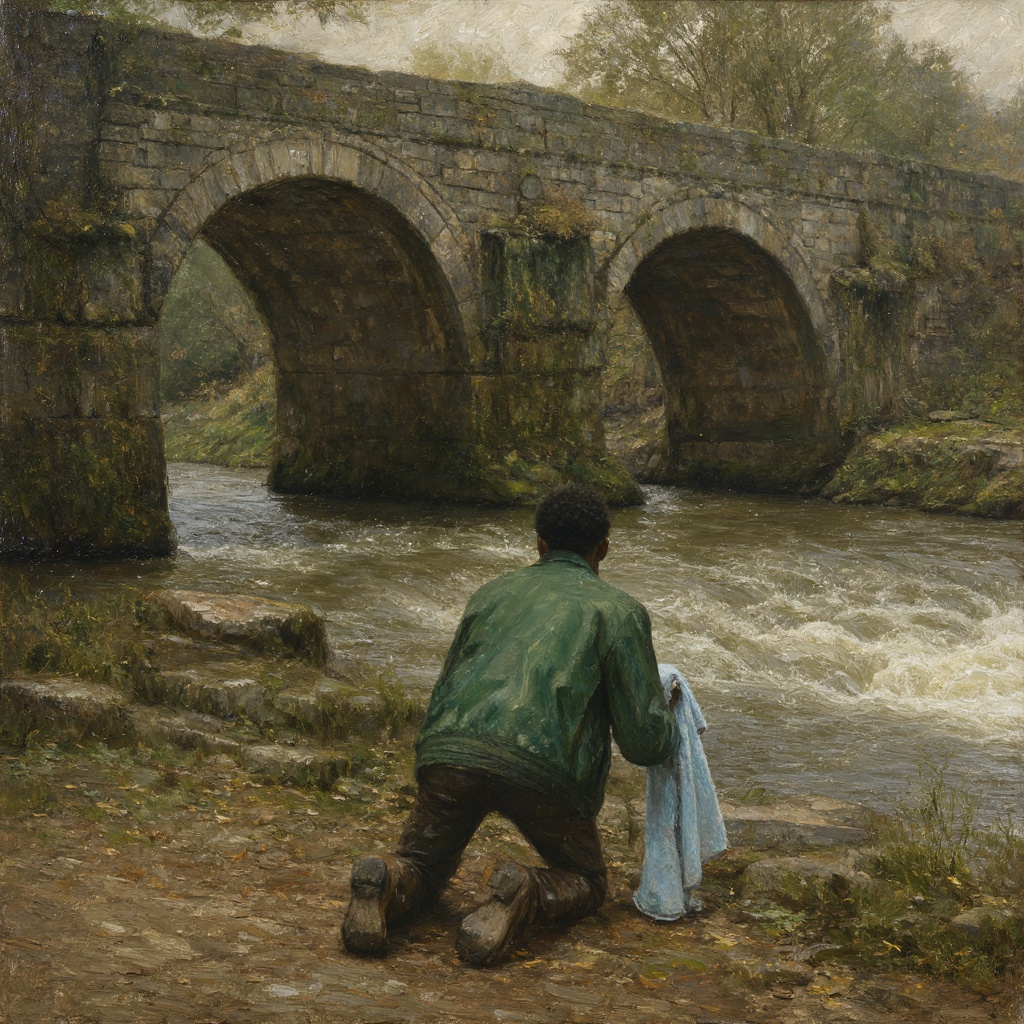}};
\node at (143.0,-110) {\includegraphics[width=68pt,height=68pt,keepaspectratio]{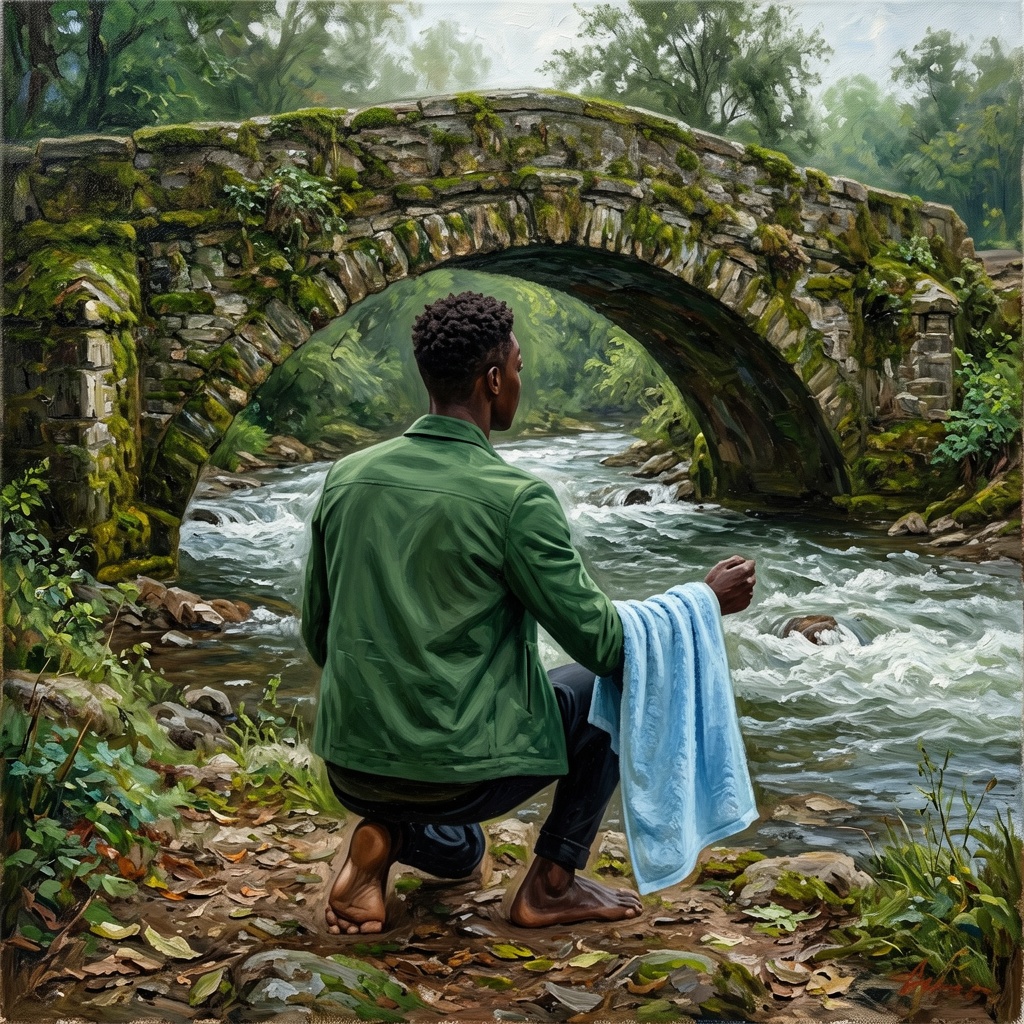}};
\node at (214.5,-110) {\includegraphics[width=68pt,height=68pt,keepaspectratio]{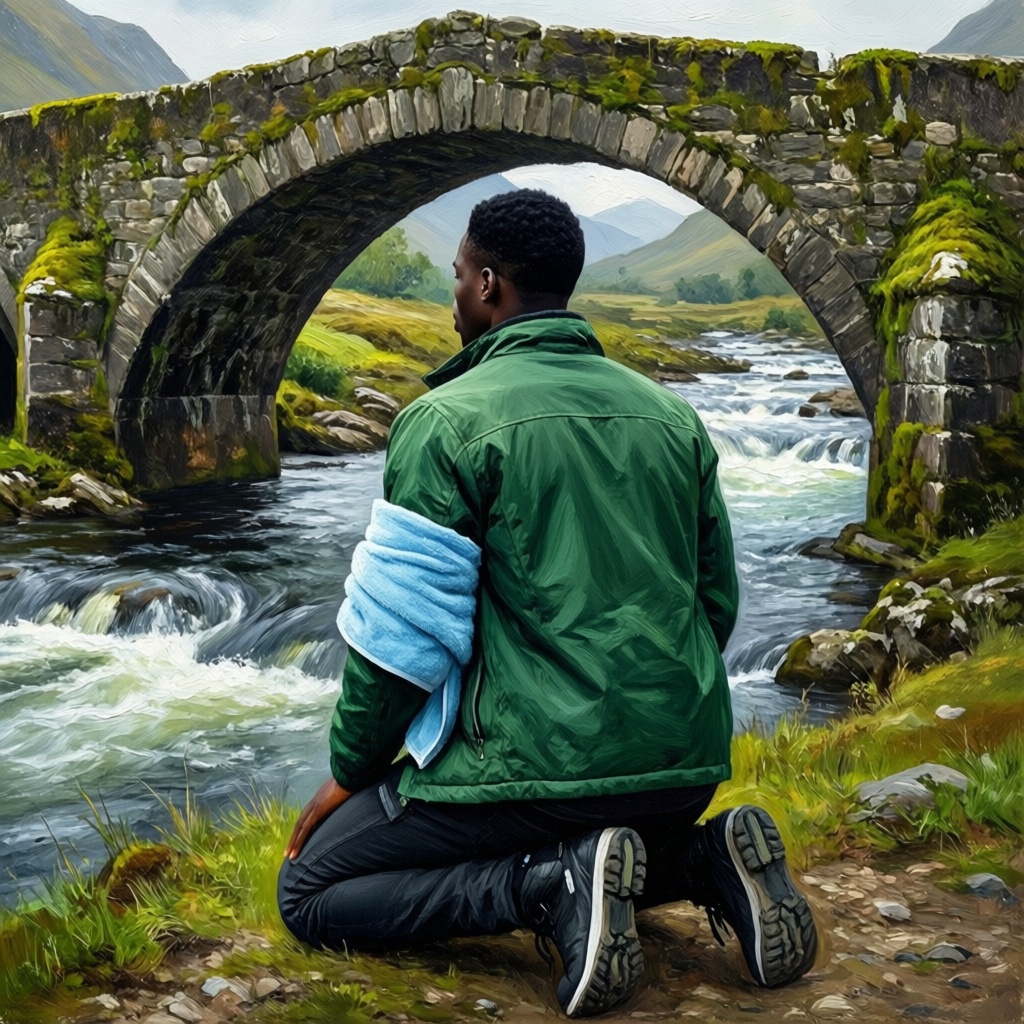}};
\node at (286.0,-110) {\includegraphics[width=68pt,height=68pt,keepaspectratio]{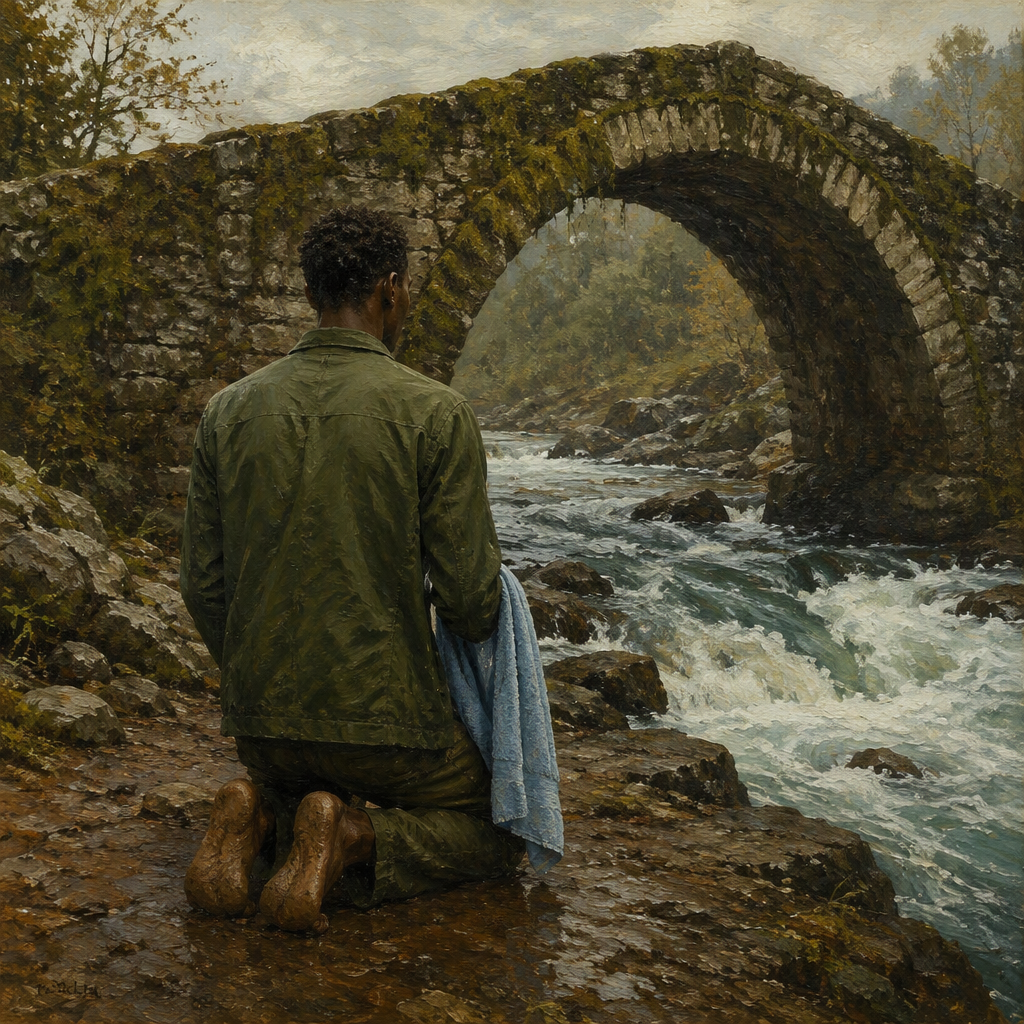}};
\node at (357.5,-110) {\includegraphics[width=68pt,height=68pt,keepaspectratio]{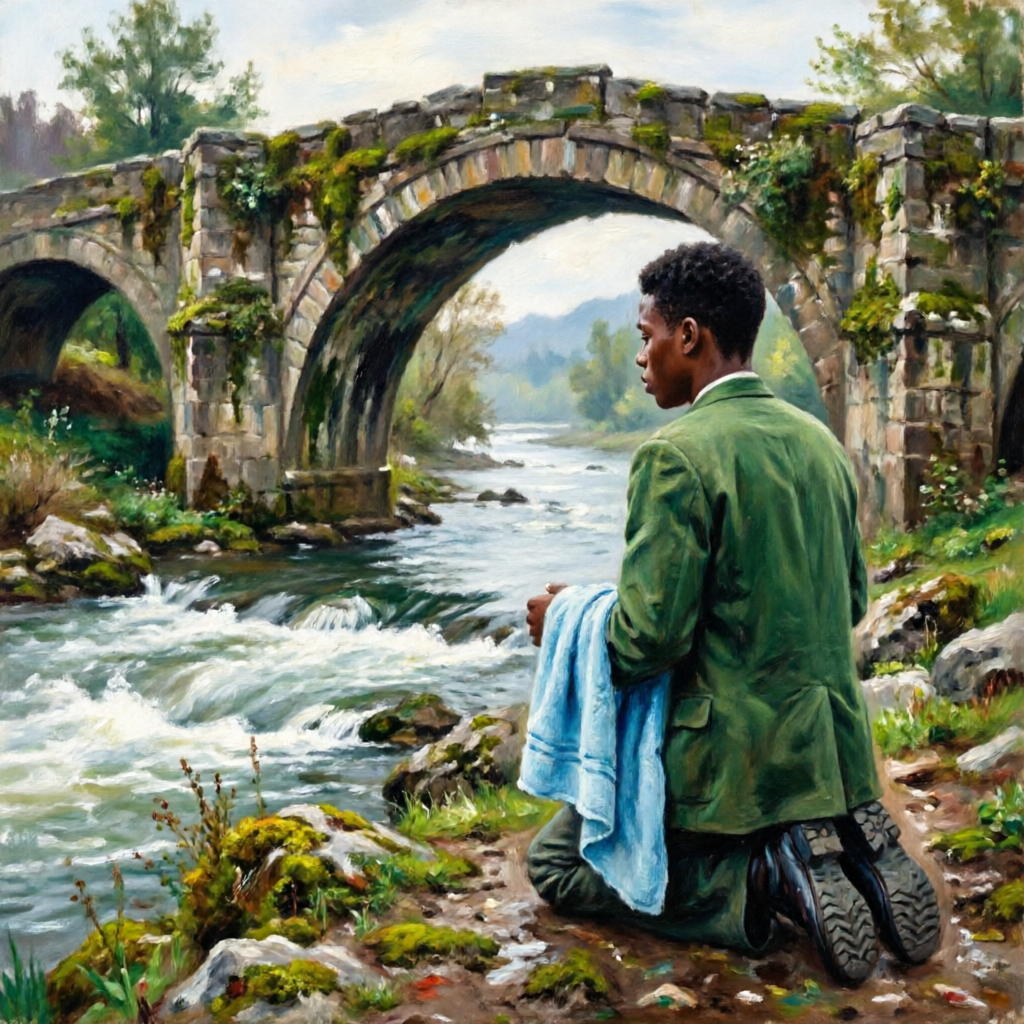}};
\node at (429.0,-110) {\includegraphics[width=68pt,height=68pt,keepaspectratio]{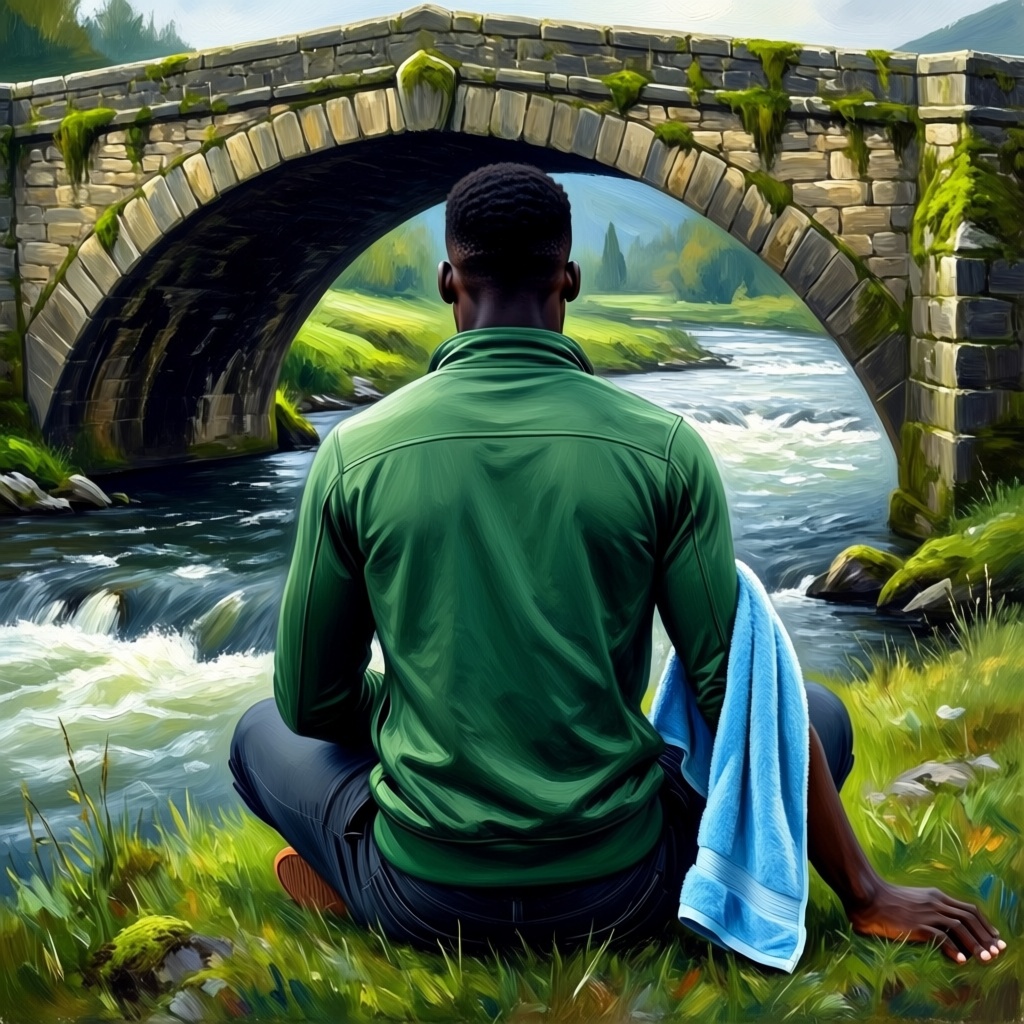}};
\node[text width=497pt,align=left] at (0,-188) {\textbf{(c) Two people.} Oil painting. \textcolor{sfGray}{Front-facing} fisherman at \textcolor{sfOrange}{image-left}: glove on his \textcolor{sfOrange}{left wrist}; soldier at \textcolor{sfOrange}{image-right}: parrot on his \textcolor{sfOrange}{right arm}.};
\node at (0.0,-204) {\includegraphics[width=68pt,height=68pt,keepaspectratio]{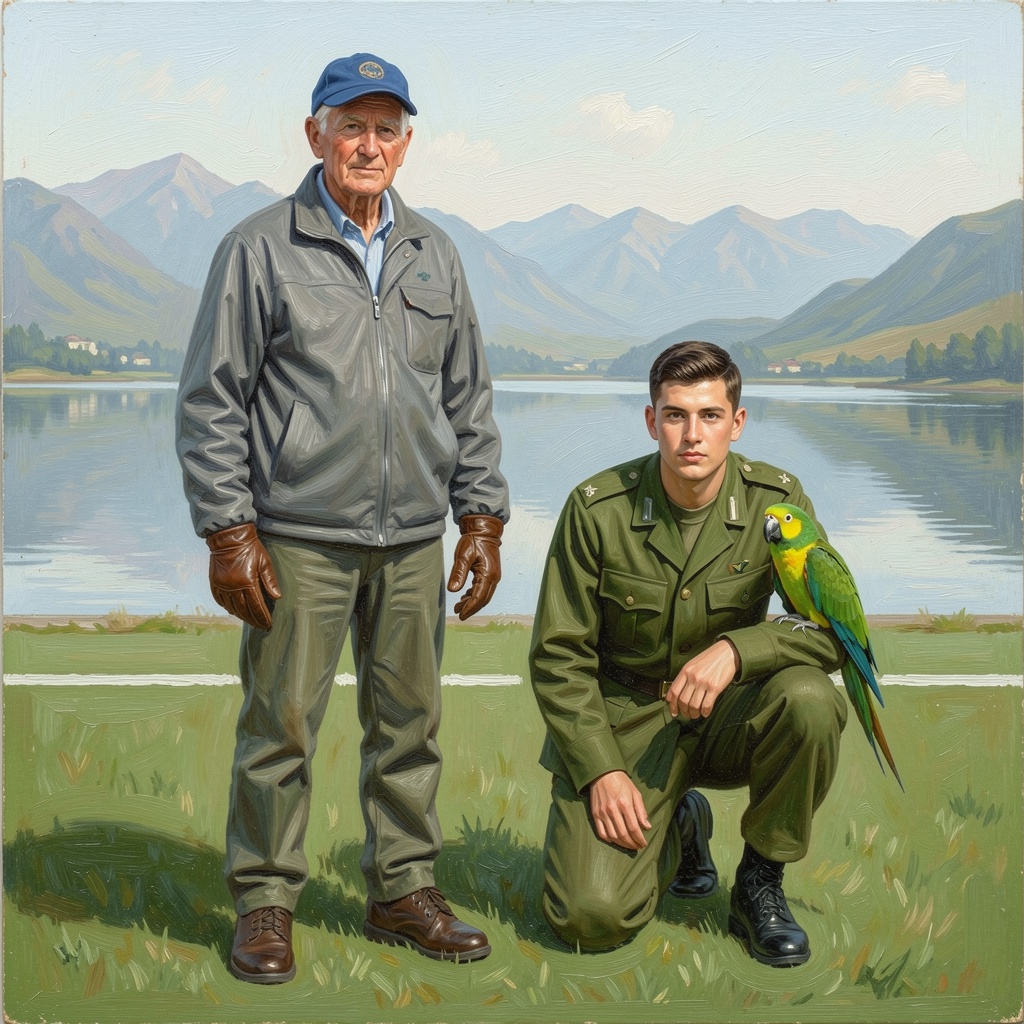}};
\node at (71.5,-204) {\includegraphics[width=68pt,height=68pt,keepaspectratio]{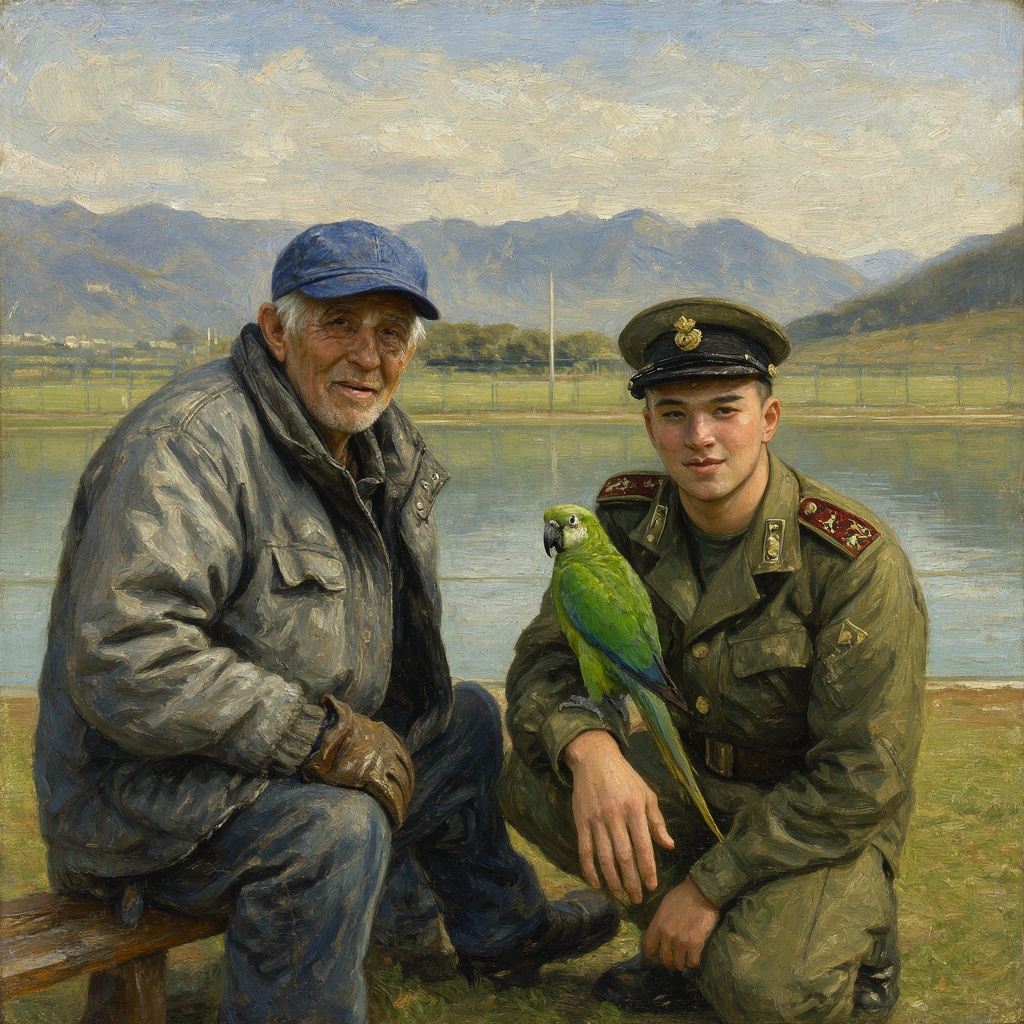}};
\node at (143.0,-204) {\includegraphics[width=68pt,height=68pt,keepaspectratio]{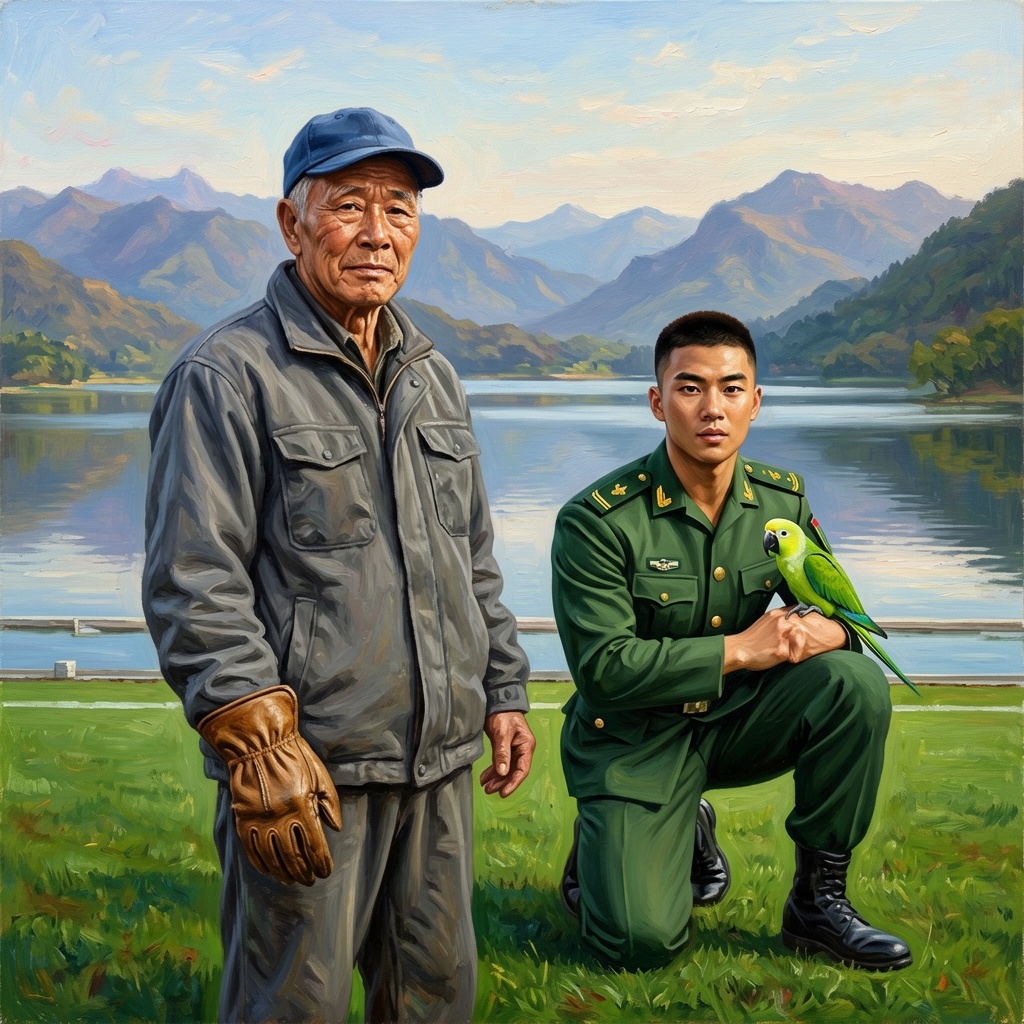}};
\node at (214.5,-204) {\includegraphics[width=68pt,height=68pt,keepaspectratio]{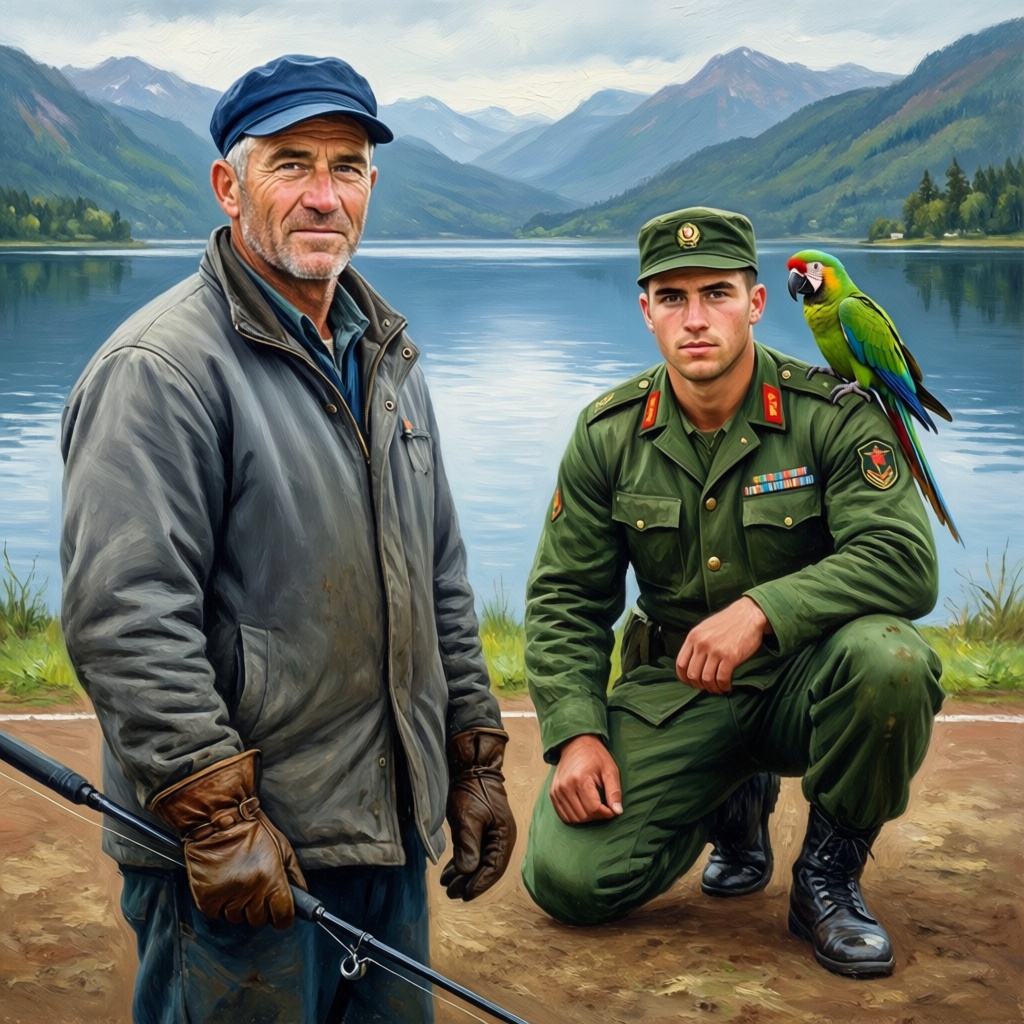}};
\node at (286.0,-204) {\includegraphics[width=68pt,height=68pt,keepaspectratio]{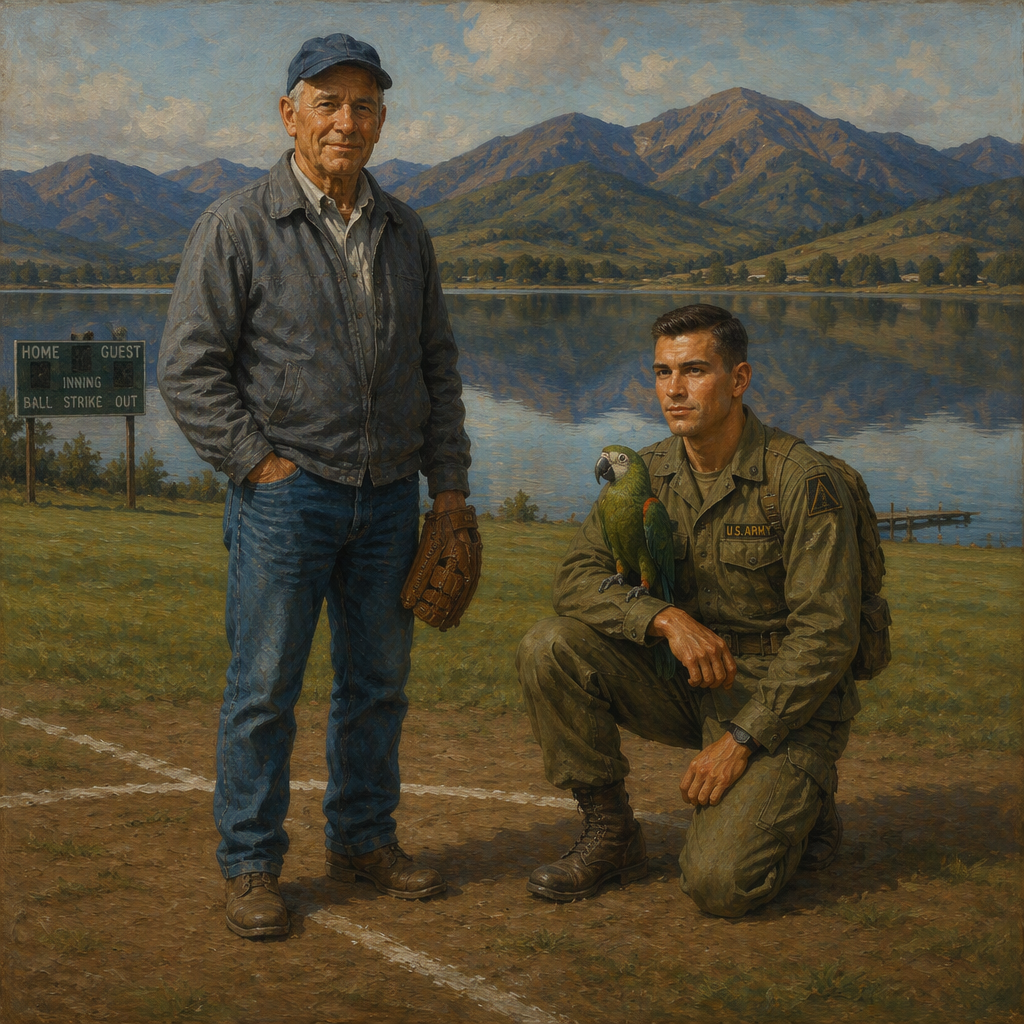}};
\node at (357.5,-204) {\includegraphics[width=68pt,height=68pt,keepaspectratio]{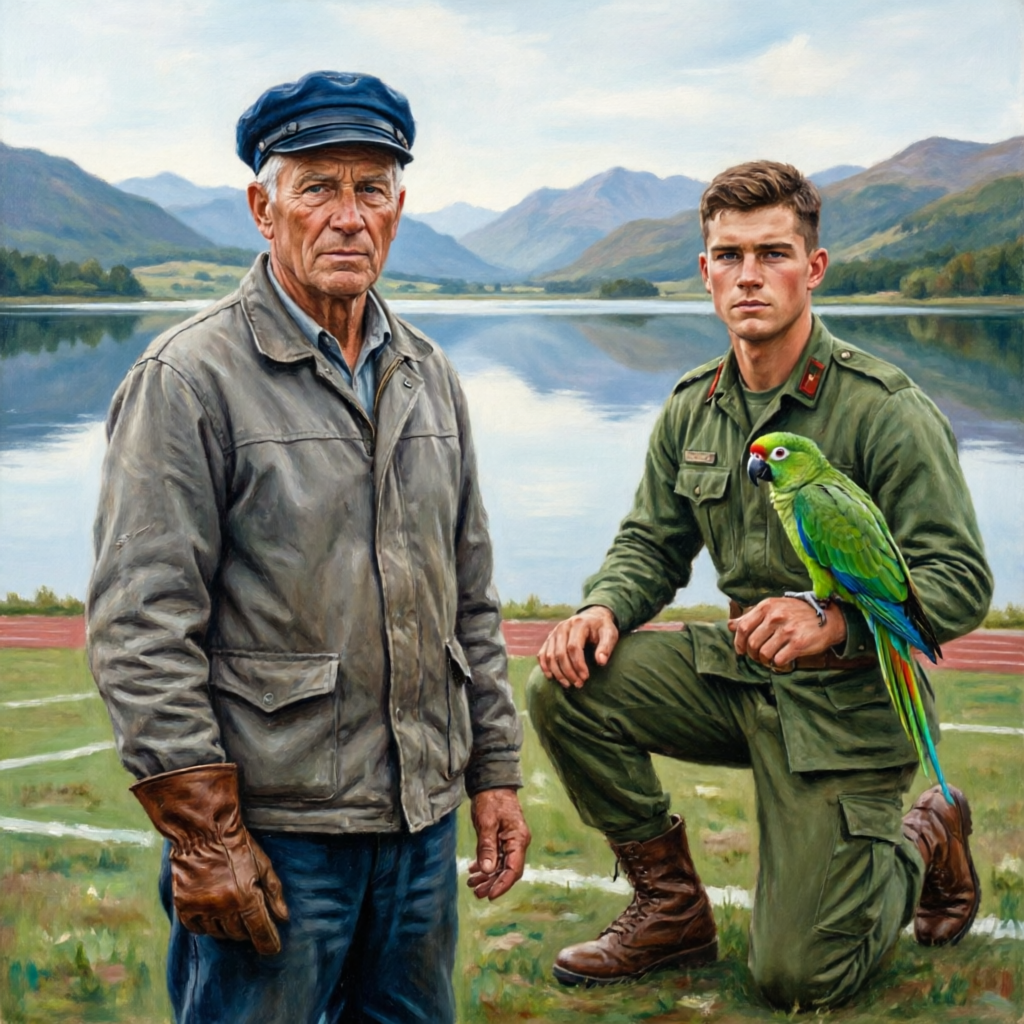}};
\node at (429.0,-204) {\includegraphics[width=68pt,height=68pt,keepaspectratio]{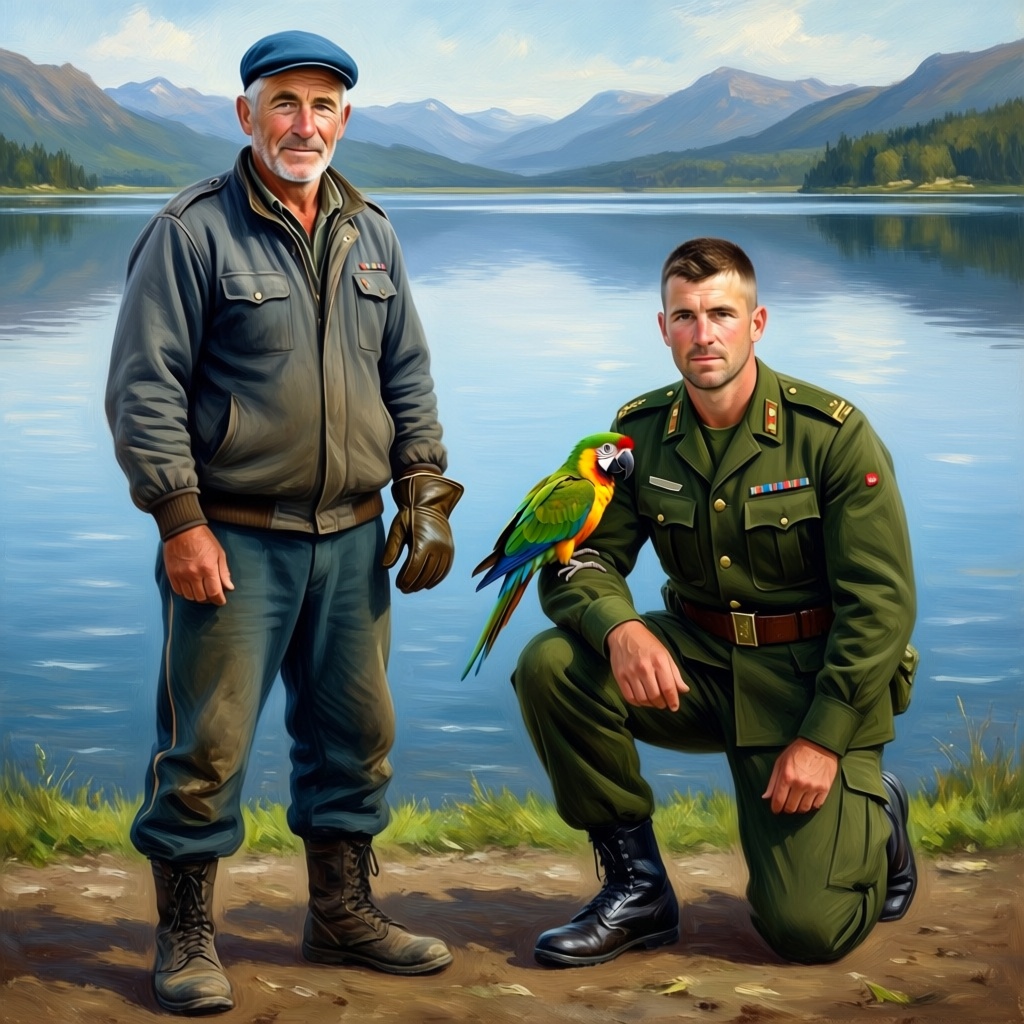}};
\node[text width=497pt,align=left] at (0,-282) {\textbf{(d) Spatial relations.} Candid photo. A \textcolor{sfGray}{front-facing} bear with a pumpkin on its \textcolor{sfOrange}{own left}.};
\node at (0.0,-298) {\includegraphics[width=68pt,height=68pt,keepaspectratio]{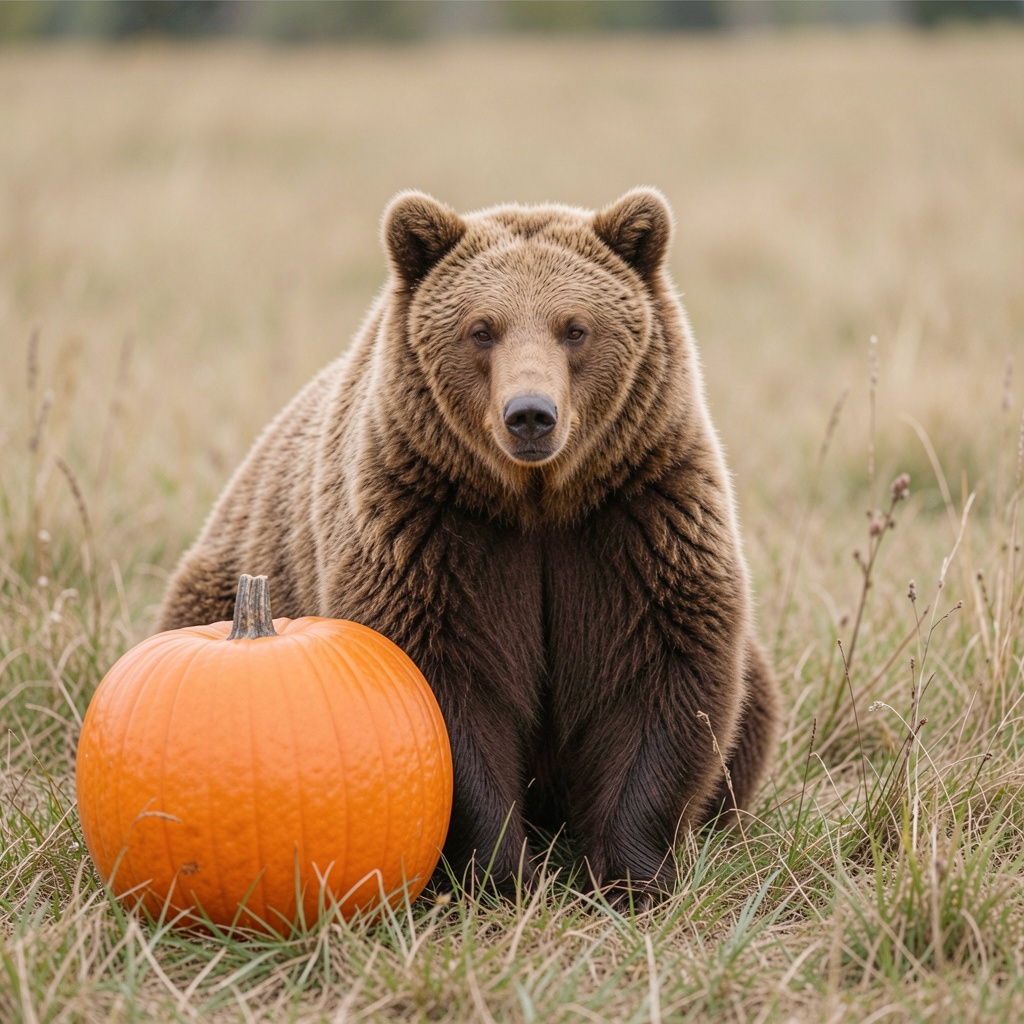}};
\node at (71.5,-298) {\includegraphics[width=68pt,height=68pt,keepaspectratio]{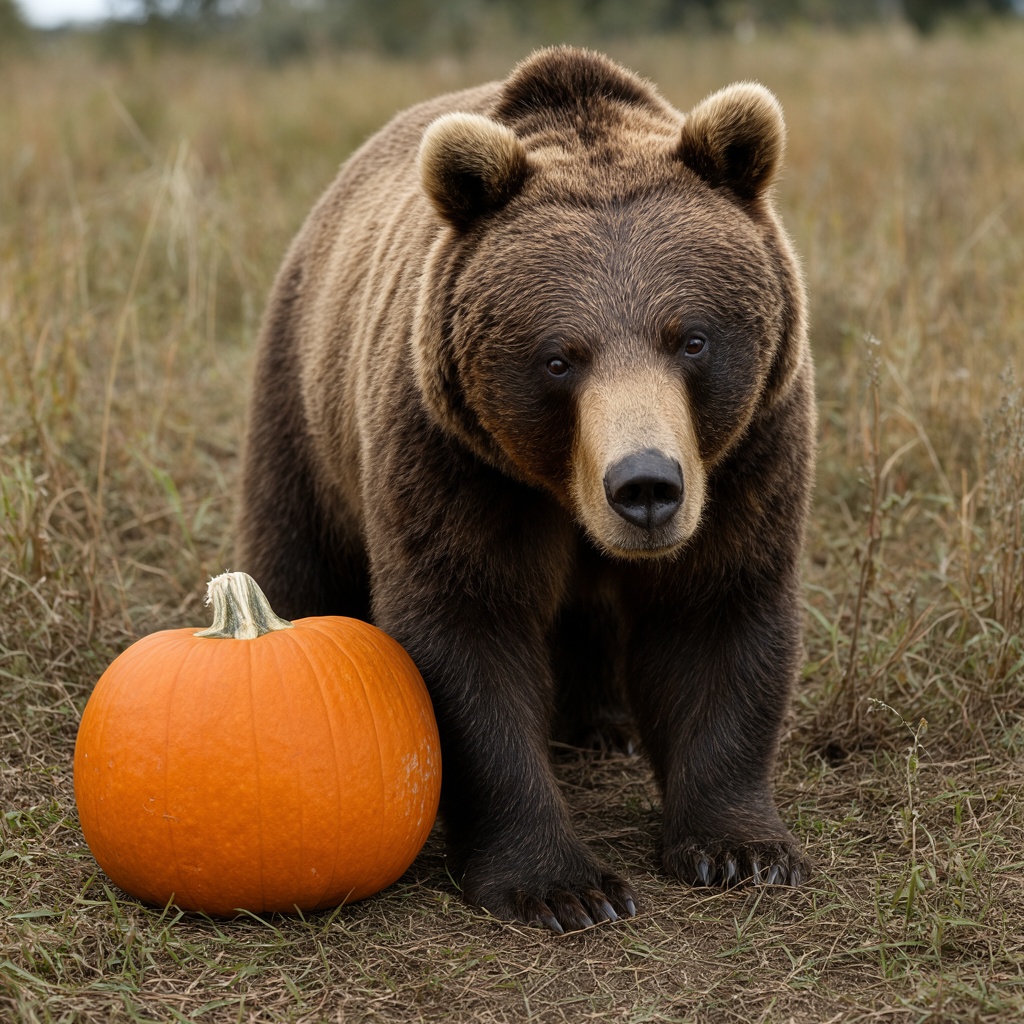}};
\node at (143.0,-298) {\includegraphics[width=68pt,height=68pt,keepaspectratio]{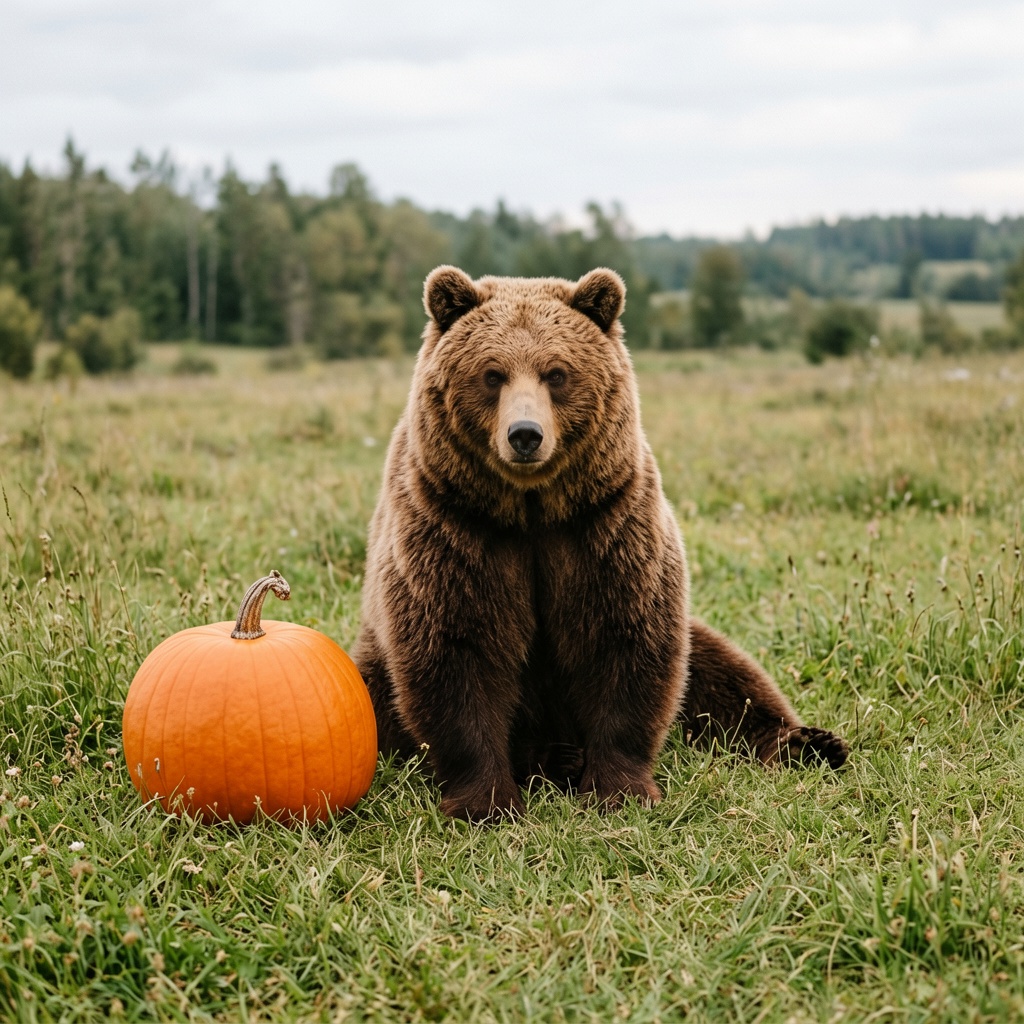}};
\node at (214.5,-298) {\includegraphics[width=68pt,height=68pt,keepaspectratio]{examples/bear_base.jpg}};
\node at (286.0,-298) {\includegraphics[viewport=625.5 24 776.25 174.75,clip,width=68pt]{figures/comparison.pdf}};
\node at (357.5,-298) {\includegraphics[viewport=782.25 24 932.25 174.75,clip,width=68pt]{figures/comparison.pdf}};
\node at (429.0,-298) {\includegraphics[width=68pt,height=68pt,keepaspectratio]{examples/bear_ours.jpg}};
\node[text width=497pt,align=left] at (0,-376) {\textbf{(e) Humanoid anchor.} Watercolor. A \textcolor{sfGray}{front-facing} robot with a pumpkin on its \textcolor{sfOrange}{own left}.};
\node at (0.0,-392) {\includegraphics[width=68pt,height=68pt,keepaspectratio]{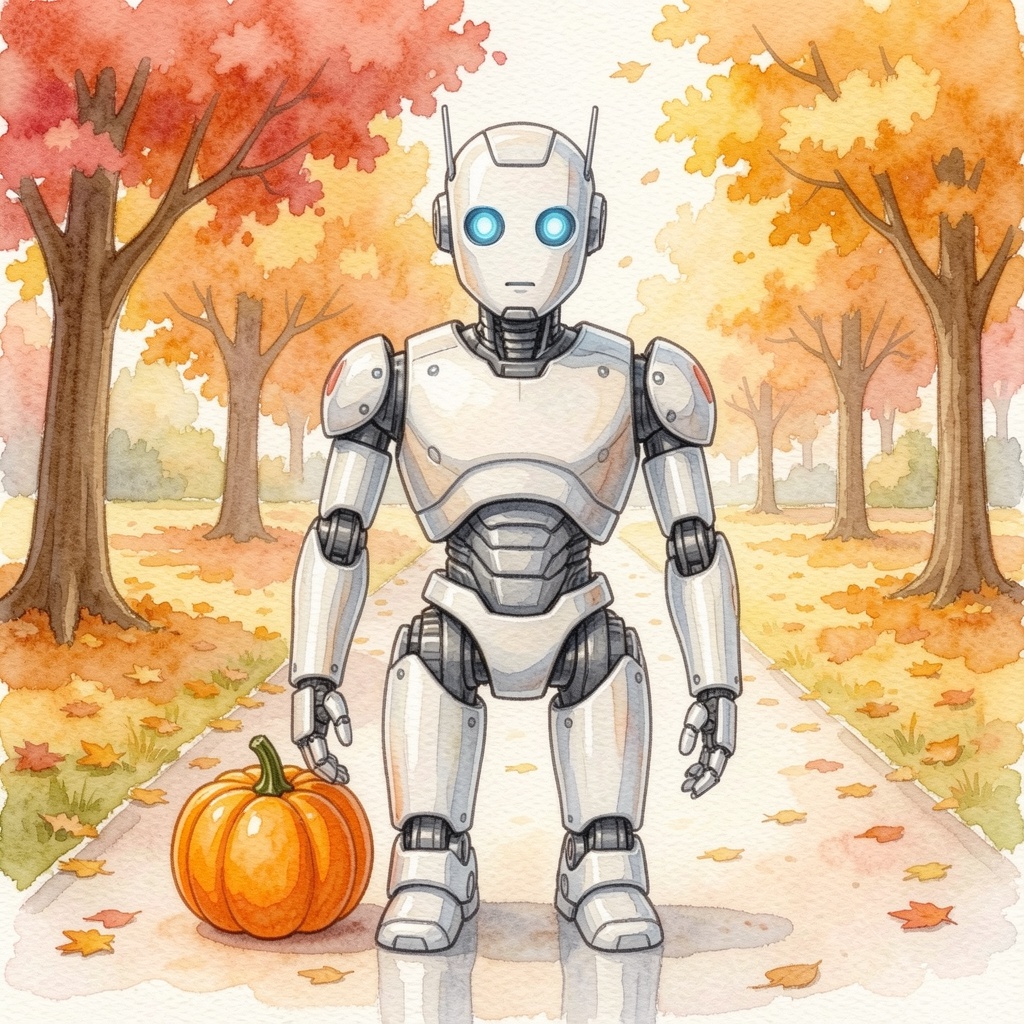}};
\node at (71.5,-392) {\includegraphics[width=68pt,height=68pt,keepaspectratio]{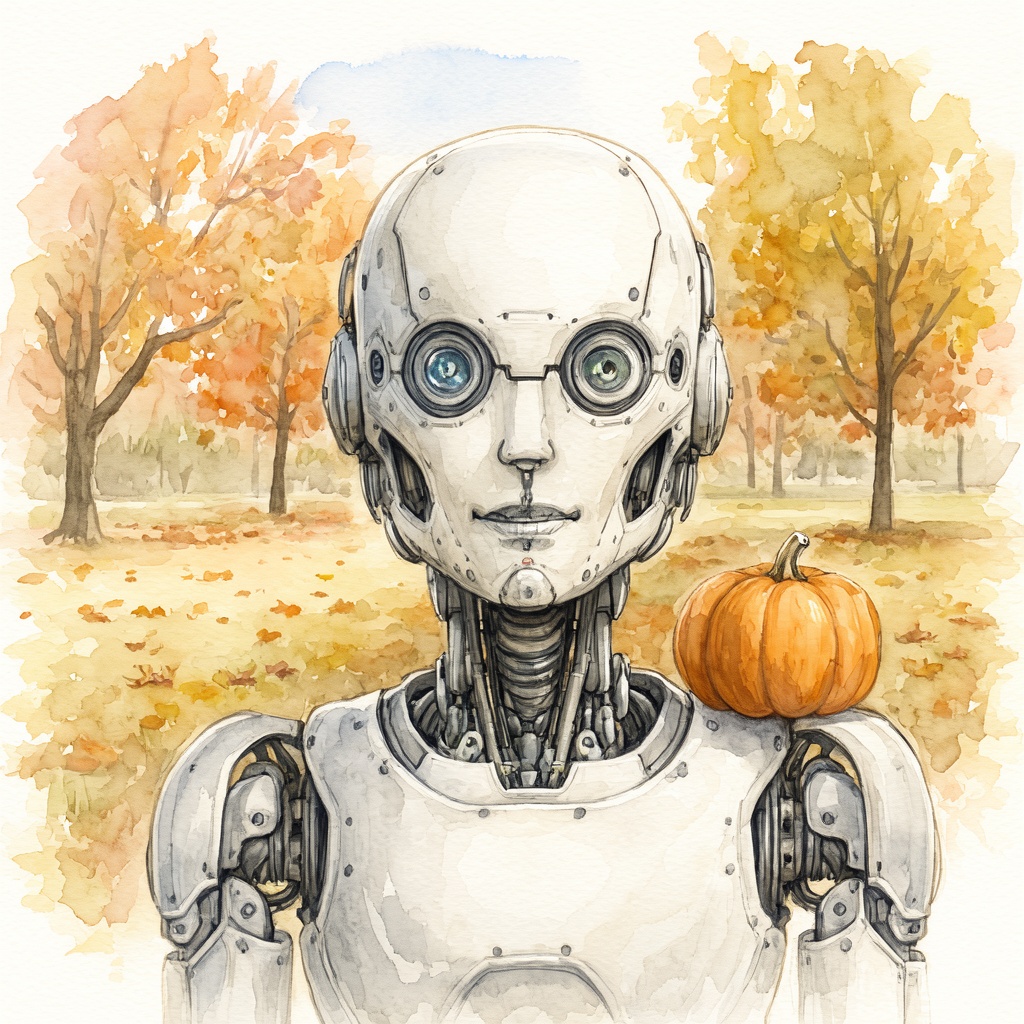}};
\node at (143.0,-392) {\includegraphics[width=68pt,height=68pt,keepaspectratio]{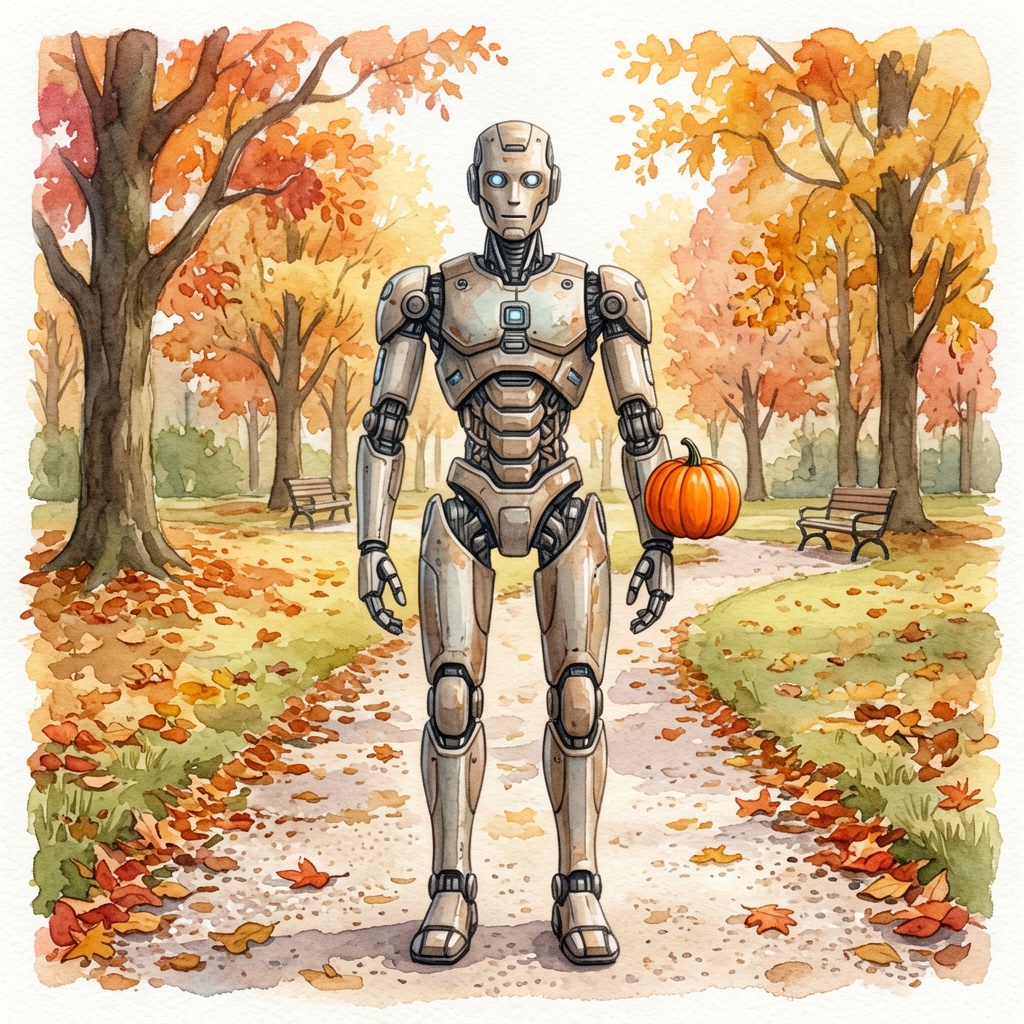}};
\node at (214.5,-392) {\includegraphics[width=68pt,height=68pt,keepaspectratio]{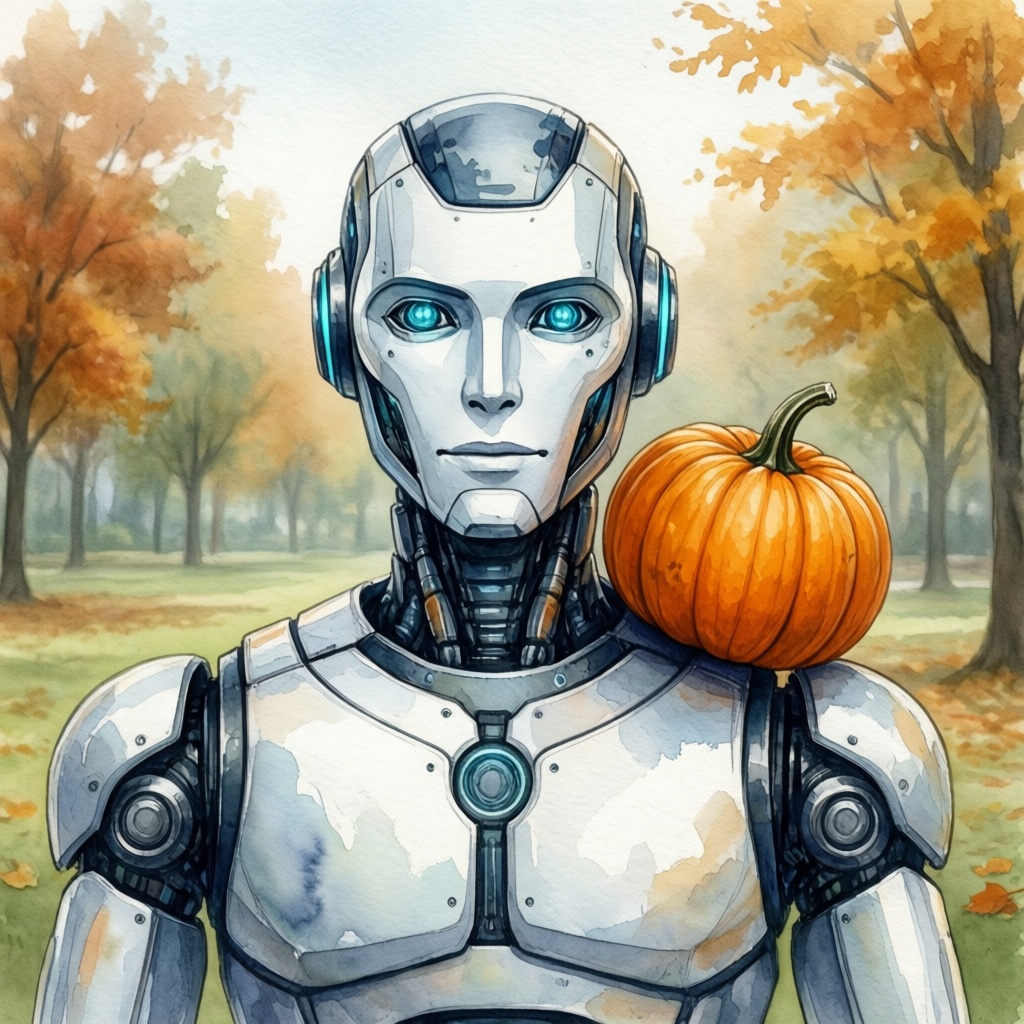}};
\node at (286.0,-392) {\includegraphics[width=68pt,height=68pt,keepaspectratio]{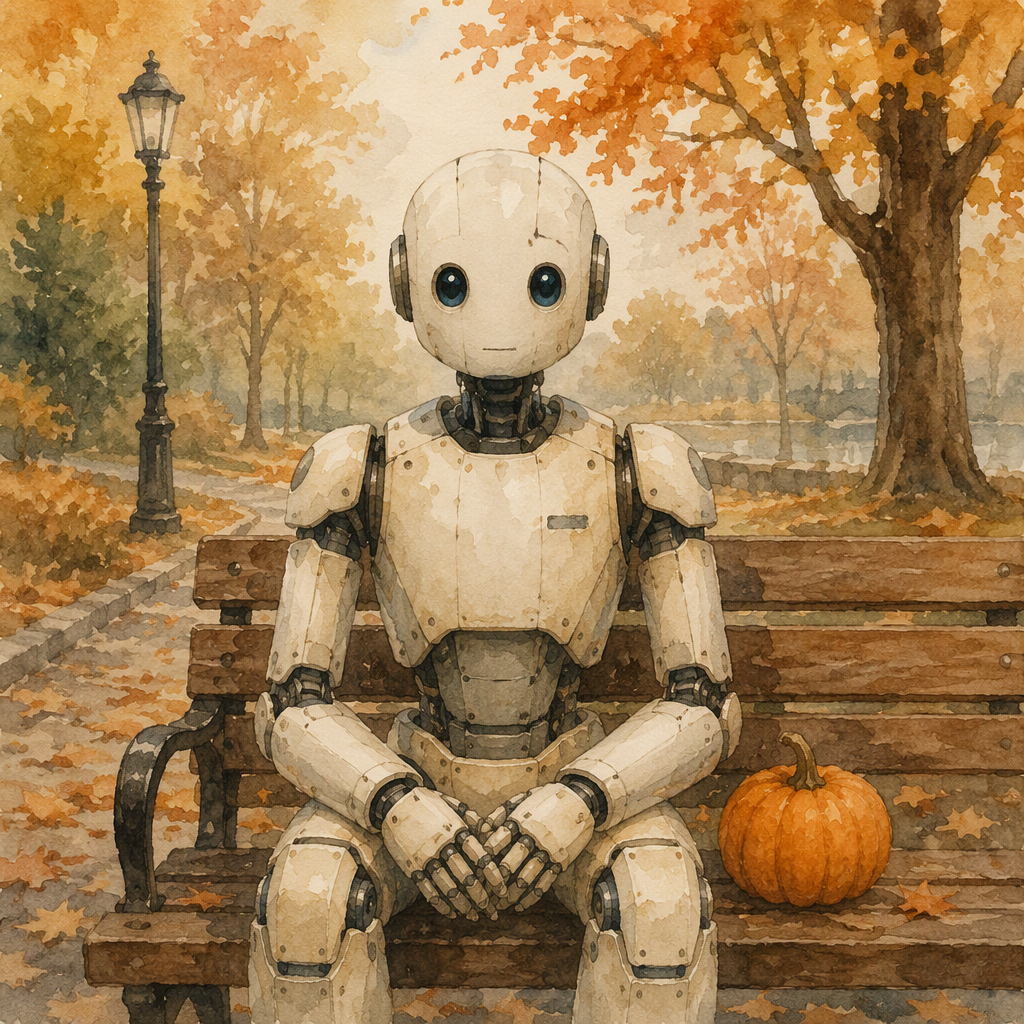}};
\node at (357.5,-392) {\includegraphics[width=68pt,height=68pt,keepaspectratio]{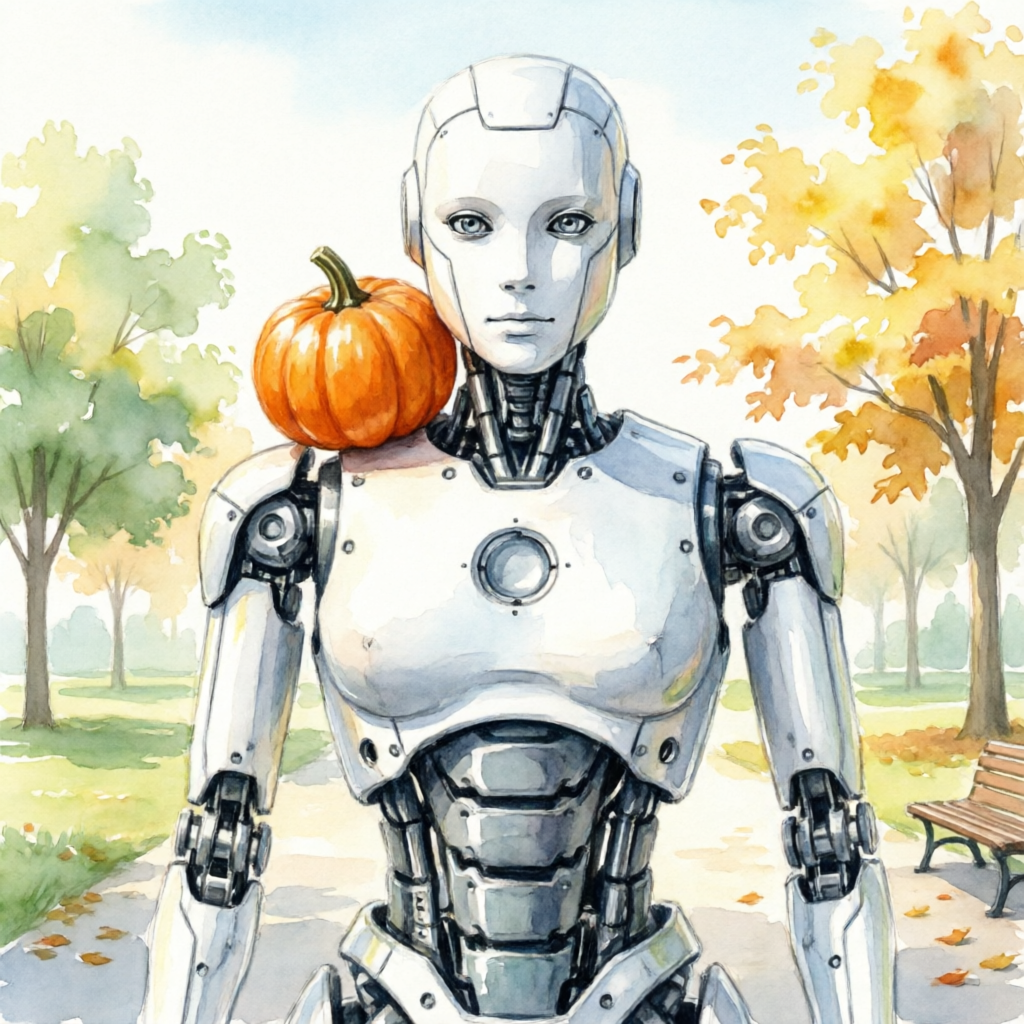}};
\node at (429.0,-392) {\includegraphics[width=68pt,height=68pt,keepaspectratio]{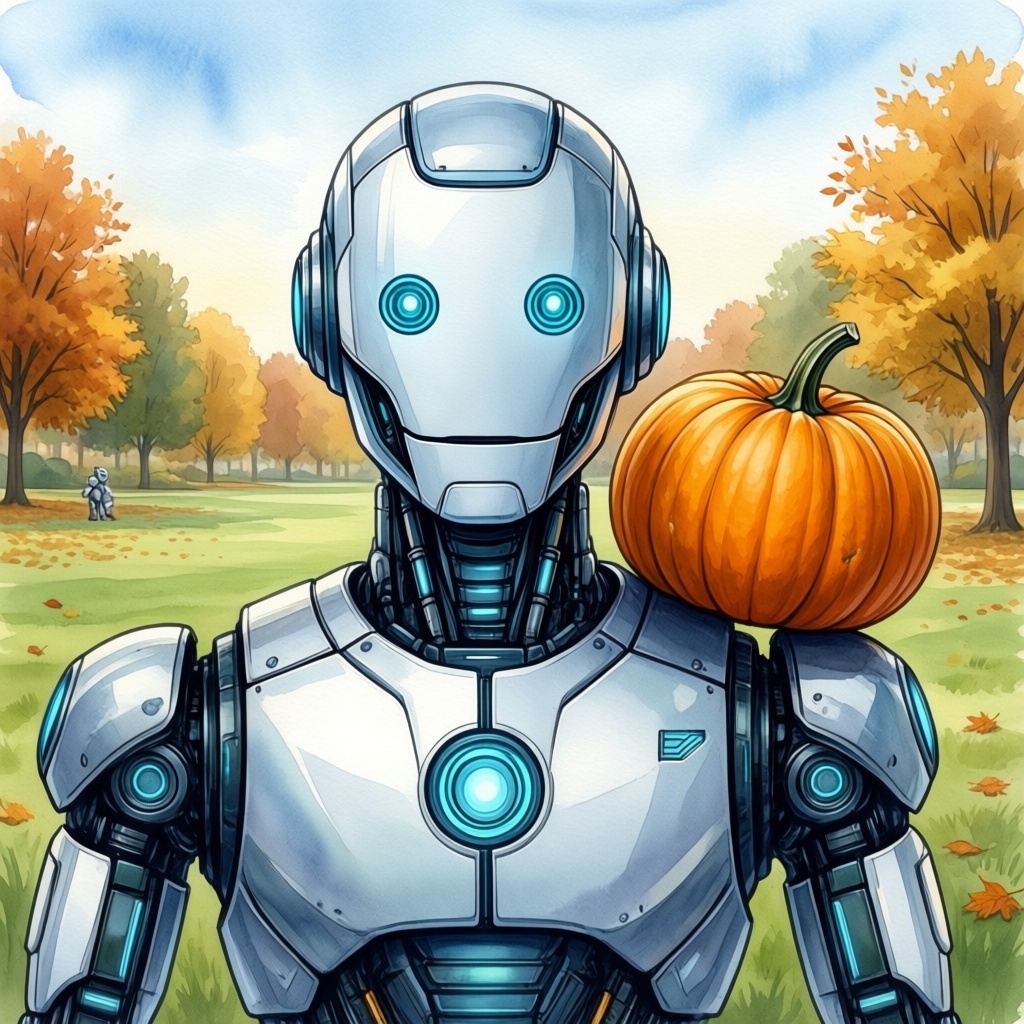}};
\node[text width=497pt,align=left] at (0,-470) {\textbf{(f) Failure case.} 3D render. A \textcolor{sfGray}{front-facing} pig with a black car tire on its \textcolor{sfOrange}{own right}.};
\node at (0.0,-486) {\includegraphics[width=68pt,height=68pt,keepaspectratio]{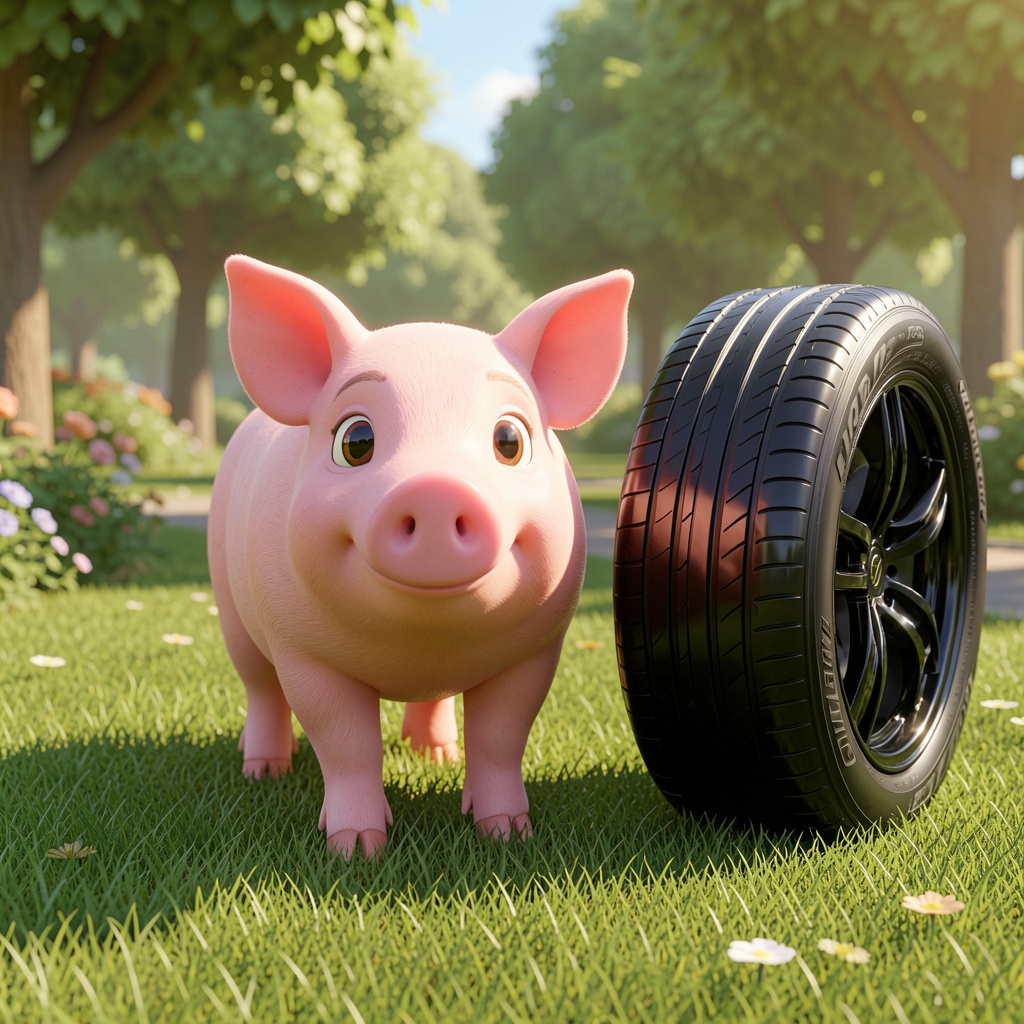}};
\node at (71.5,-486) {\includegraphics[width=68pt,height=68pt,keepaspectratio]{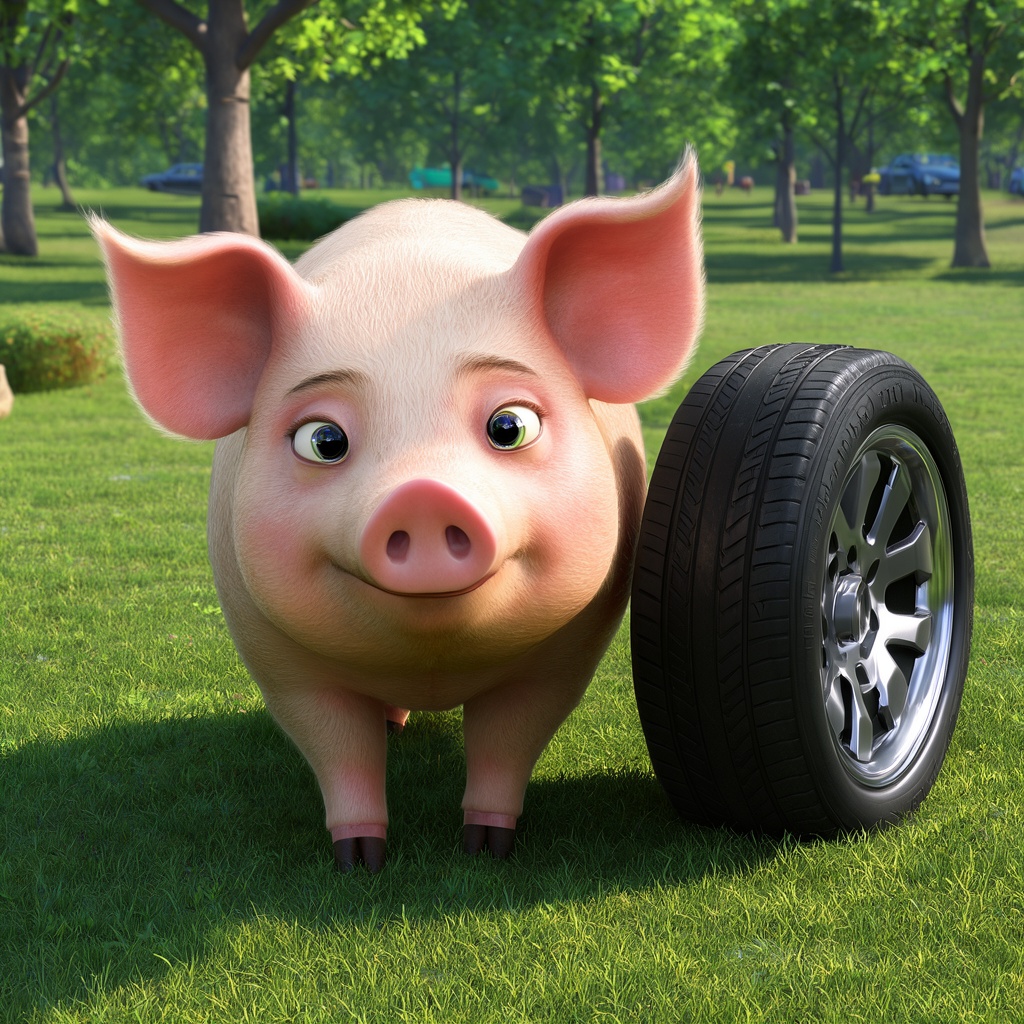}};
\node at (143.0,-486) {\includegraphics[width=68pt,height=68pt,keepaspectratio]{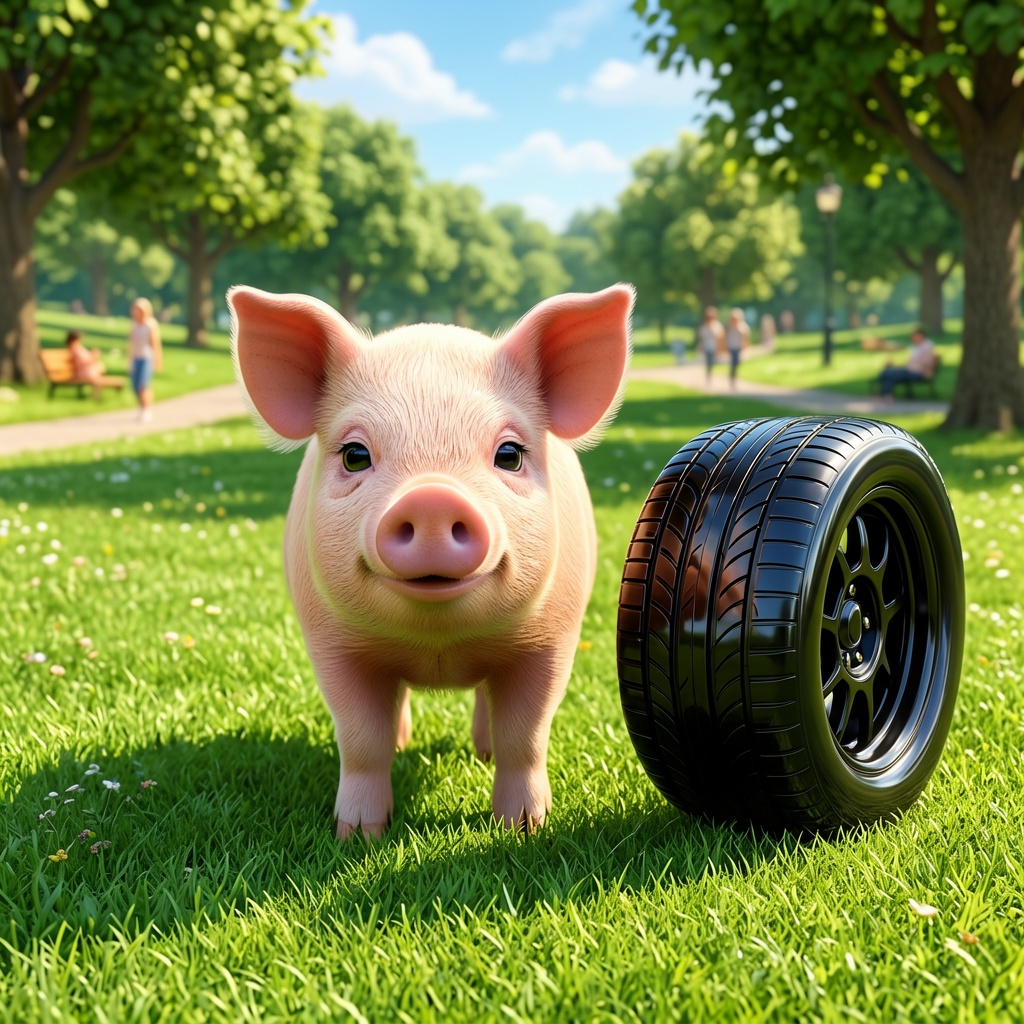}};
\node at (214.5,-486) {\includegraphics[width=68pt,height=68pt,keepaspectratio]{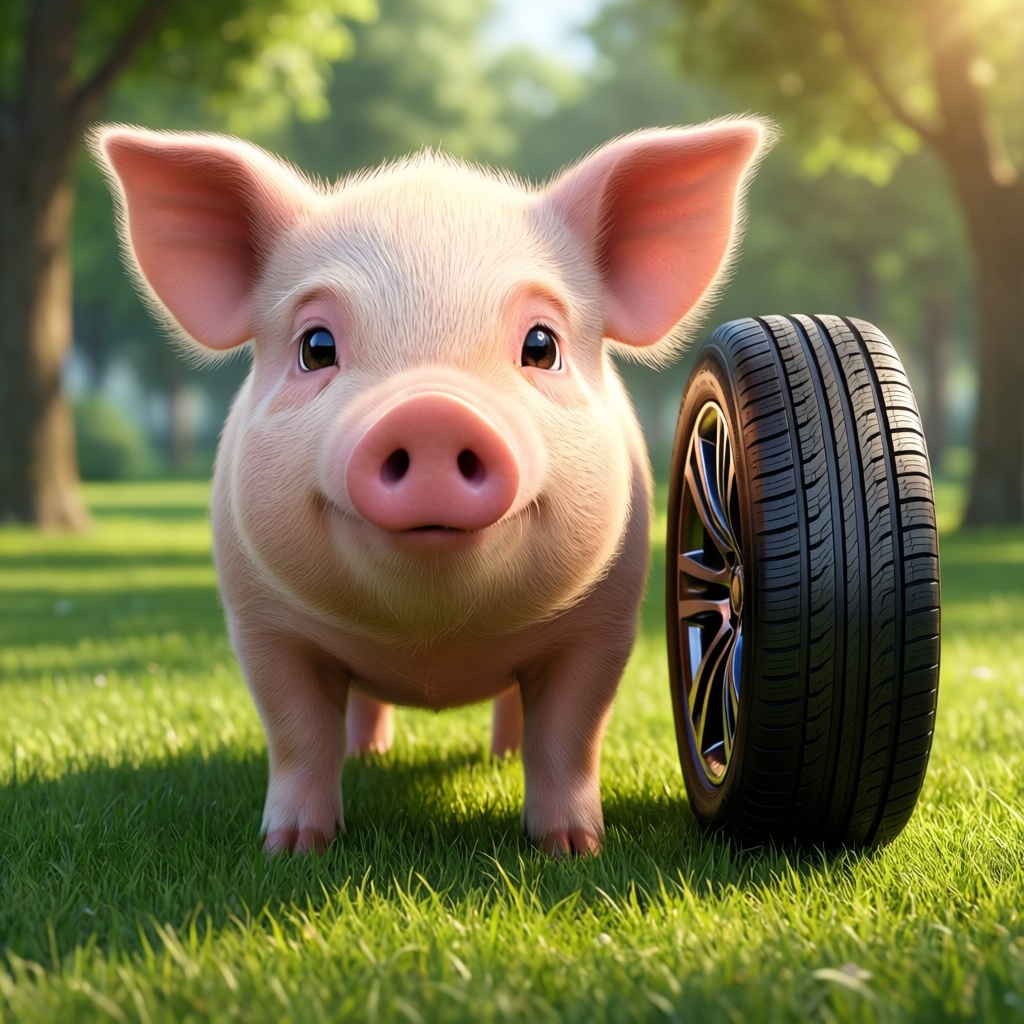}};
\node at (286.0,-486) {\includegraphics[width=68pt,height=68pt,keepaspectratio]{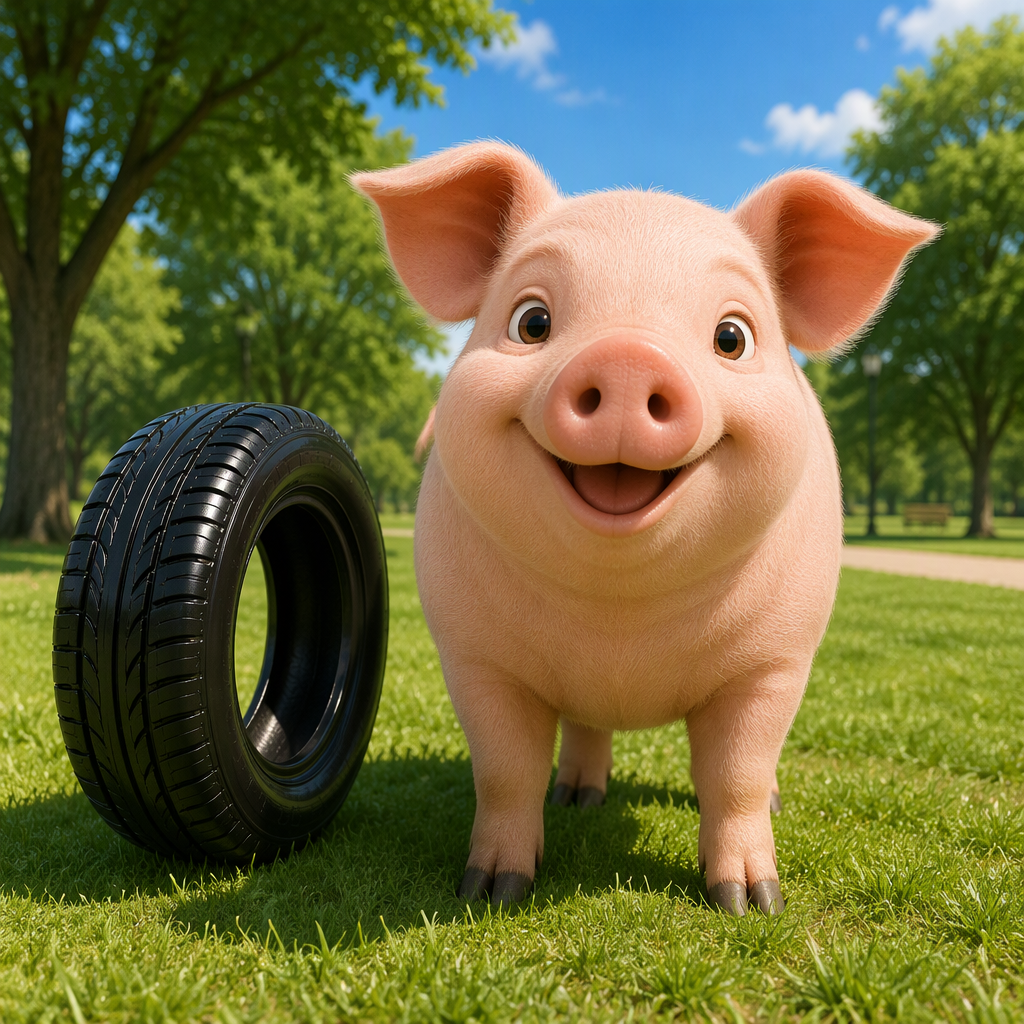}};
\node at (357.5,-486) {\includegraphics[width=68pt,height=68pt,keepaspectratio]{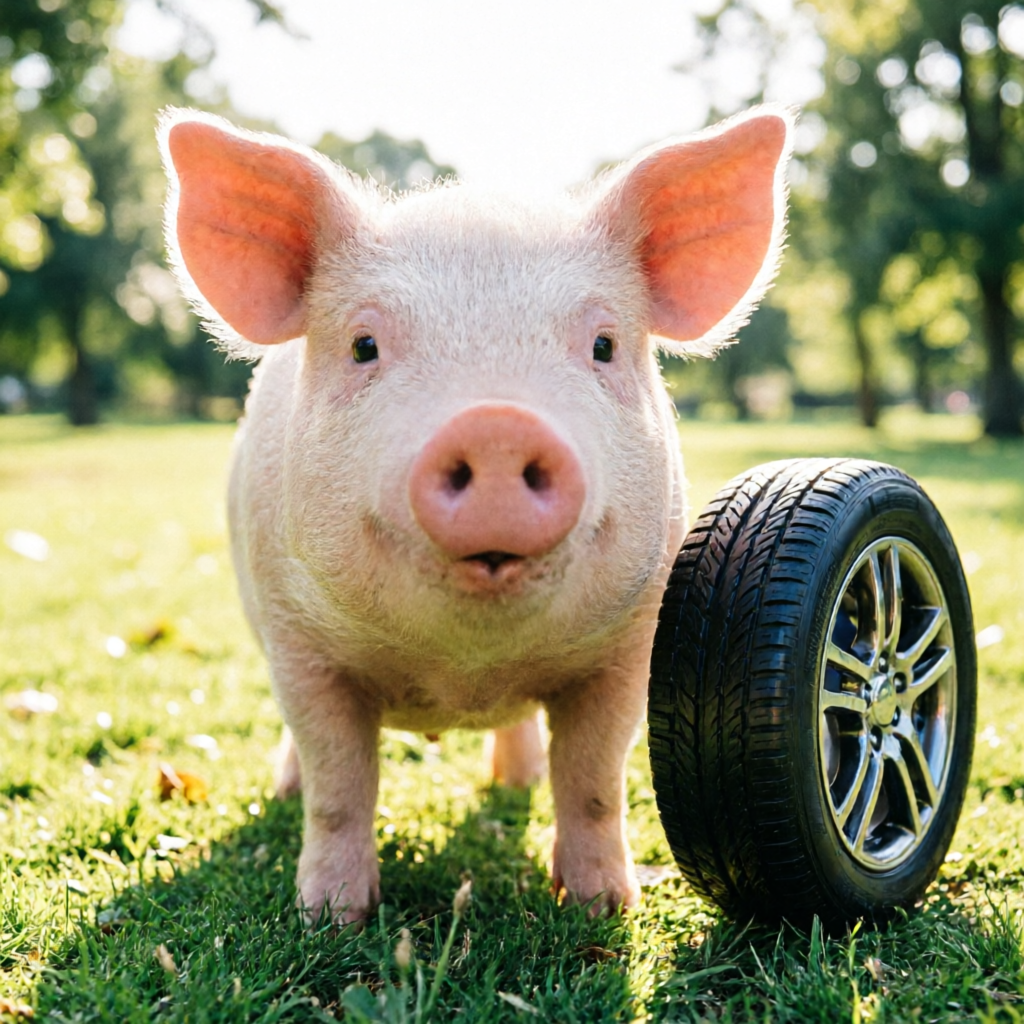}};
\node at (429.0,-486) {\includegraphics[width=68pt,height=68pt,keepaspectratio]{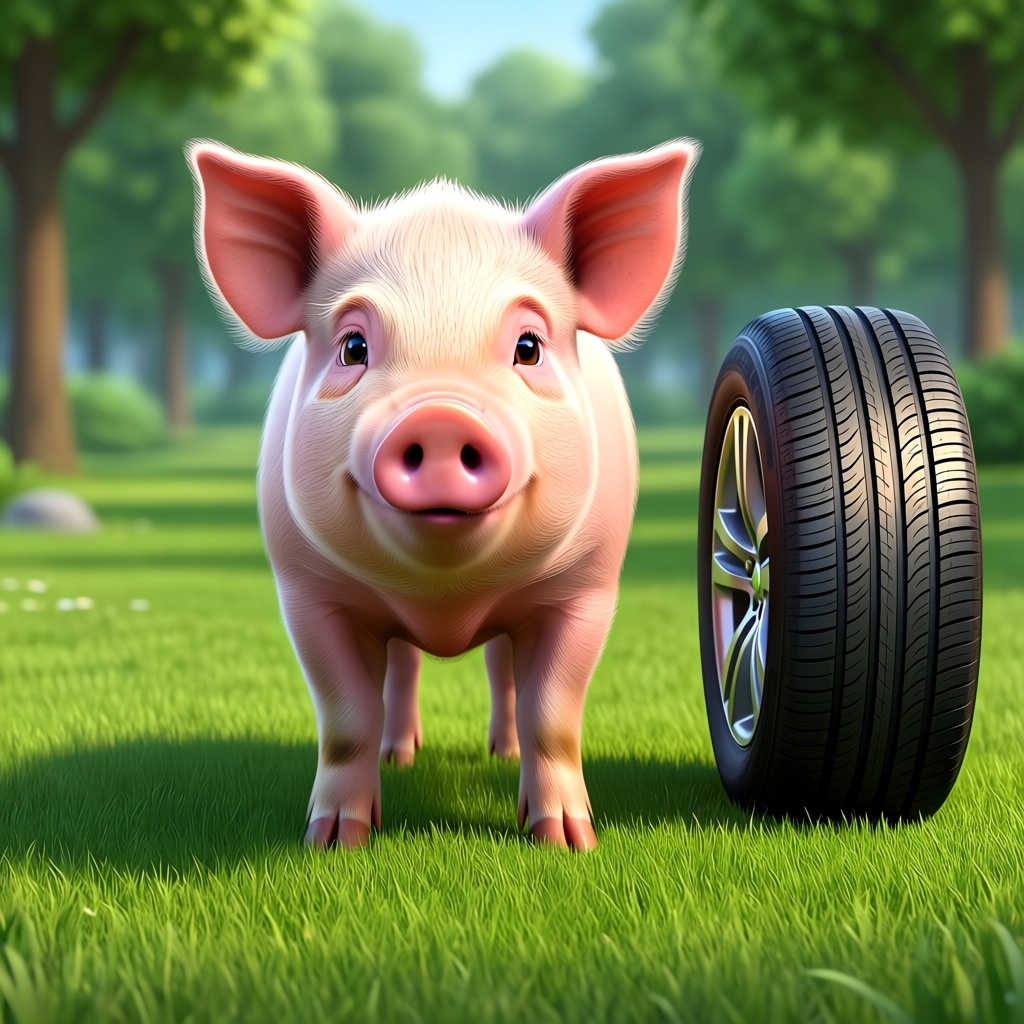}};
\node[anchor=north,font=\sffamily\fontsize{6.1}{7.5}\selectfont] at (34.0,-560) {FLUX.2-klein-9B};
\node[anchor=north,font=\sffamily\fontsize{6.1}{7.5}\selectfont] at (105.5,-560) {FLUX.3-klein-Base};
\node[anchor=north,font=\sffamily\fontsize{6.1}{7.5}\selectfont] at (177.0,-560) {ERNIE-Image};
\node[anchor=north,font=\sffamily\fontsize{6.1}{7.5}\selectfont] at (248.5,-560) {Qwen-Image-2512};
\node[anchor=north,font=\sffamily\fontsize{6.1}{7.5}\selectfont] at (320.0,-560) {GPT-Image-2 (low)};
\node[anchor=north,font=\sffamily\fontsize{6.1}{7.5}\selectfont] at (391.5,-560) {Qwen-Image-2.0};
\node[anchor=north,font=\sffamily\fontsize{6.1}{7.5}\selectfont] at (463.0,-560) {\textcolor{sfBlue}{Ours}};
\end{tikzpicture}
\endgroup